\documentclass[letterpaper]{article}
\PassOptionsToPackage{table}{xcolor}  
\usepackage{aaai2027}  
\usepackage[hyphens]{url}
\usepackage{graphicx} 
\usepackage{natbib}  
\usepackage{caption} 
\usepackage{algorithm}
\usepackage{algorithmic}
\usepackage{bibentry}

\usepackage{newfloat}
\usepackage{listings}
\DeclareCaptionStyle{ruled}{labelfont=normalfont,labelsep=colon,strut=off}
\floatstyle{ruled}
\newfloat{listing}{tb}{lst}{}
\floatname{listing}{Listing}

\usepackage{amsmath}
\usepackage{amssymb}
\usepackage{amsfonts}
\usepackage{amsthm}

\usepackage{multirow}
\usepackage{tabularx}
\usepackage{booktabs}
\usepackage{subcaption}
\usepackage{enumitem}

\usepackage{soul}
\usepackage[switch]{lineno}
\usepackage[utf8]{inputenc}

\makeatletter
\@ifundefined{isChecklistMainFile}{
  \newif\ifreproStandalone
  \reproStandalonetrue
}{
  \newif\ifreproStandalone
  \reproStandalonefalse
}
\makeatother
\ifreproStandalone
\fi

\title{DAPC: Efficient Prompt Compression with Debiased Attention for Long-Context Transformer Inference}

\author{
    Xiaolong Meng\textsuperscript{\rm 1},
    Junping Du\textsuperscript{\rm 1},
    Zhe Xue\textsuperscript{\rm 1},
    Yingxia Shao\textsuperscript{\rm 1},\\
    Zeli Guan\textsuperscript{\rm 1},
    Tong Zhao\textsuperscript{\rm 1},
    Di Wang\textsuperscript{\rm 1},
    Ming Weng\textsuperscript{\rm 2}
}
\affiliations{
    \textsuperscript{\rm 1}Beijing University of Posts and Telecommunications\\
    \textsuperscript{\rm 2}Faculty of Big Data and Artificial Intelligence, Guangxi University of Finance and Economics
}

\definecolor{lightblue}{rgb}{0.8, 0.9, 1}
\definecolor{lighterblue}{rgb}{0.9, 0.95, 1}
\definecolor{lightestblue}{rgb}{0.95, 0.975, 1}

\begin{document}
\maketitle

\begin{abstract}
Long-context inference with large language models (LLMs) incurs substantial latency and memory costs. Attention-based prompt compression offers a training-free solution by retaining tokens with high attention scores. However, it implicitly assumes that attention scores faithfully reflect token importance. Through controlled experiments, we identify two failure modes that violate this assumption. First, attention scores are strongly biased toward tokens favored by position or local structure. Second, tokens in the same phrase are not treated equally, which causes phrase fragmentation. Further analysis reveals substantial query-agnostic attention variation associated with position and intrinsic token properties. Based on these observations, we propose \textbf{D}ebiased \textbf{A}ttention-based \textbf{P}rompt \textbf{C}ompression (\textbf{DAPC}), a training-free framework that addresses both failure modes. The first component, Contrast-based Attention Debiasing (CAD), constructs a task-agnostic negative query to suppress shared background attention and emphasize task-relevant signal. The second component, Anchor2Span (A2S), treats high-scoring tokens as approximate phrase boundaries and expands them into candidate spans, lifting the extraction granularity from individual tokens to coherent phrases. Together, CAD and A2S mitigate attention bias and the associated phrase fragmentation. Experiments on LongBench, InfiniteBench, and DenseNeedle demonstrate consistent improvements over attention-based compression. Further analyses and ablations validate our bias diagnosis and both design choices. Our code and appendix are available at \url{https://github.com/xiaoloongmeng/DAPC}.
\end{abstract}

\section{Introduction}
\label{sec:intro}
Large language models (LLMs) have demonstrated remarkable capabilities across tasks~\cite{STVLM,HFRMKGC,HyperEdit}.
As these applications increasingly demand extended contexts~\cite{longbench,InfiniteBench,GraphLAMA},
the quadratic complexity of Transformer attention incurs prohibitive latency and memory overheads.
Prompt compression has therefore become a practical way to shorten inputs 
while preserving the information needed for downstream inference.
Attention-based methods such as DAC~\cite{DAC} and EHPC~\cite{EHPC} are particularly appealing, 
as they use internal attention scores as a training-free proxy for token selection.
This raises a fundamental question:

{\centering\textit{
    Do attention scores faithfully reflect token importance?
}\par}

Prior works on attention mechanisms 
show that LLMs over-attend to tokens at particular positions, 
such as initial and recent tokens~\cite{StreamingLLM,AttentionSink,Found-in-the-middle},
and to structurally favored or content-independent tokens, 
such as punctuation, delimiters, or massive-activation tokens~\cite{BertLookAt,MassiveActivations,SinkCompressionValley}.
However, their practical effect on token selection in prompt compression remains under-examined.

Through controlled experiments on our synthetic dataset DenseNeedle, 
we identify two failure modes. 
Relocating the same answer produces a pronounced U-shaped accuracy curve 
that the uncompressed setting does not exhibit.
LLMs fail primarily because of phrase fragmentation:
the relevant phrase is located but only partially retained,
rather than being missed entirely.
We further investigate the mechanisms underlying these failure modes.
\textbf{First}, 
we hypothesize that attention can be decomposed into three components:
position bias, which is determined solely by token position;
intrinsic bias, which is associated with token identity and local structural roles;
and query-context relevance.  
A three-factor variance analysis on LongBench shows that 
position- and token-associated components together explain approximately 80\% of attention variation,
although shared variation is not necessarily harmful bias.
\textbf{Second}, 
phrase fragmentation arises because tokens within the same phrase are not treated equally.
Moreover, high-scoring positions largely align with vertical attention stripes,
which occur primarily at phrase boundaries and punctuation.

To solve these problems, 
we propose \textbf{D}ebiased \textbf{A}ttention-based \textbf{P}rompt \textbf{C}ompression (\textbf{DAPC}), 
a training-free compression framework with two main components.
\textbf{First},
based on the hypothesis that the dominant components of attention bias are query-agnostic,
we propose Contrast-based Attention Debiasing (CAD), which constructs a task-agnostic negative query to suppress shared background attention and emphasize query-relevant signal.
\textbf{Second},
based on the observed correspondence between high-scoring tokens and phrase boundaries,
we propose Anchor2Span (A2S) to address phrase fragmentation
from the perspective of compression granularity.
A2S designates a subset of high-scoring tokens as score-induced anchors
and uses these anchors as approximate right boundaries for constructing candidate spans.
Span-level selection provides a lightweight mechanism for 
balancing phrase integrity and downstream performance.
We evaluate DAPC on LongBench, InfiniteBench, and synthetic DenseNeedle benchmarks
and demonstrate the effectiveness of our debiasing strategy under the proposed hypothesis.
In summary, our contributions are as follows:
\begin{itemize}
    \item We provide a diagnostic view of 
    position bias and intrinsic bias in prompt compression, 
    characterize their empirical signatures and compression effects, 
    and formulate a practical working hypothesis for correcting them.
    \item We propose DAPC, a training-free compression framework,
    which combines CAD for reducing shared attention bias 
    and A2S for reducing phrase fragmentation.
    \item We conduct experiments on LongBench, InfiniteBench, and DenseNeedle,
    demonstrating the effectiveness of DAPC.
    Ablations on negative query construction and span construction validate the role of each component.
\end{itemize}

\section{Related Work}

\paragraph{Long-Context Optimization.}
The increasing input length of LLMs has motivated diverse efficiency techniques,
including architectural modifications such as sparse attention~\cite{deepseek-sparse-attention},
inference-time KV-cache optimization through quantization~\cite{KVQuant}
and eviction~\cite{KVzip,Compactor,ExpectedAttention,PyramidKV},
and prefill-time prompt compression~\cite{EHPC,DAC}.
Architectural and KV-level methods 
typically rely on model design, specialized implementations, or hardware-specific support, 
which limits their applicability to black-box LLMs.
Prompt compression instead operates directly on the input context,
making it a flexible and model-agnostic approach for reducing long-context overhead
while preserving task-relevant information.

\paragraph{Prompt Compression.}
Prompt compression methods can be broadly divided into 
generative~\cite{CompACT,Nano-Capsulator} and extractive approaches.
Generative methods produce concise summaries of the input context,
but may introduce hallucinations or alter task-critical formatting~\cite{AgentHarnessSurvey,TAIRA}.
Extractive methods retain original tokens or spans,
thereby better preserving faithfulness and input structure~\cite{CharacterizingPC,AdaComp}.
Existing extractive methods operate at different granularities.
Segment-level approaches train retrieval~\cite{CPC} or re-ranking models to select sentences or passages,
whereas token-level methods such as LLMLingua~\cite{LLMLingua,LLMLingua-2, LongLLMLingua}
formulate compression as sequence labeling or token classification with auxiliary models.
To avoid additional training cost, recent methods exploit intrinsic LLM signals,
including perplexity and attention.
SelectToken~\cite{Selective-Context} ranks tokens by attention,
DAC~\cite{DAC} combines perplexity and attention,
and EHPC~\cite{EHPC} selects context-critical attention heads for compression.
However, these methods treat raw attention as a direct proxy for token importance but do not explicitly account for the biases studied in this work.

\section{Preliminaries and Problem Formulation}
\label{sec:prelim}

\paragraph{Notation and task.}
Given a context $C=(x_1,\dots,x_N)$ with length $N = |C|$, a user query $q$ with length $n_q$, and a token budget $B\!\le\! N$, 
prompt compression seeks a subsequence $\hat C\subseteq C$ 
that preserves downstream task performance,
which can be formulated as
\begin{equation}
\min_{\hat{C}\subseteq C}
\mathcal{D}\bigl(f(\cdot \mid C), f(\cdot \mid \hat{C})\bigr),
\quad \text{s.t. }|\hat{C}| \leq B,
\label{eq:compression_objective}
\end{equation}
where $f(\cdot \mid \hat{C})$ is the model output distribution conditioned on
the compressed prompt, and $\mathcal{D}$ measures the difference between
distributions.
In this work, we write the attention matrix 
$A^{lh}(C,q)\in \mathbb{R}^{n_q \times N}$ for layer $l$ and head $h$. 
After aggregating over query tokens, layers, and heads, 
we denote the normalized attention score of context token $x_k$ by
$A_k(C,q)=A(x_k \mid C,q)\in[0,1]$, with $\sum_k A_k(C,q)=1$.
Following prior extractive compression methods~\cite{DAC,EHPC}, we retain top-$B$ tokens according to score $s_k=A_k(C,q)$ rather than synthesizing new context by summarization.

\section{Observation} 
\label{sec:observation}

Here we identify two failure modes 
and analyze the attention bias associated with them.
More mechanisms underlying these phenomena are discussed separately in Appendix C.

\begin{figure*}[t]
    \centering
    \subcaptionbox{U-shaped failure}{
        \includegraphics[width=0.21\textwidth]{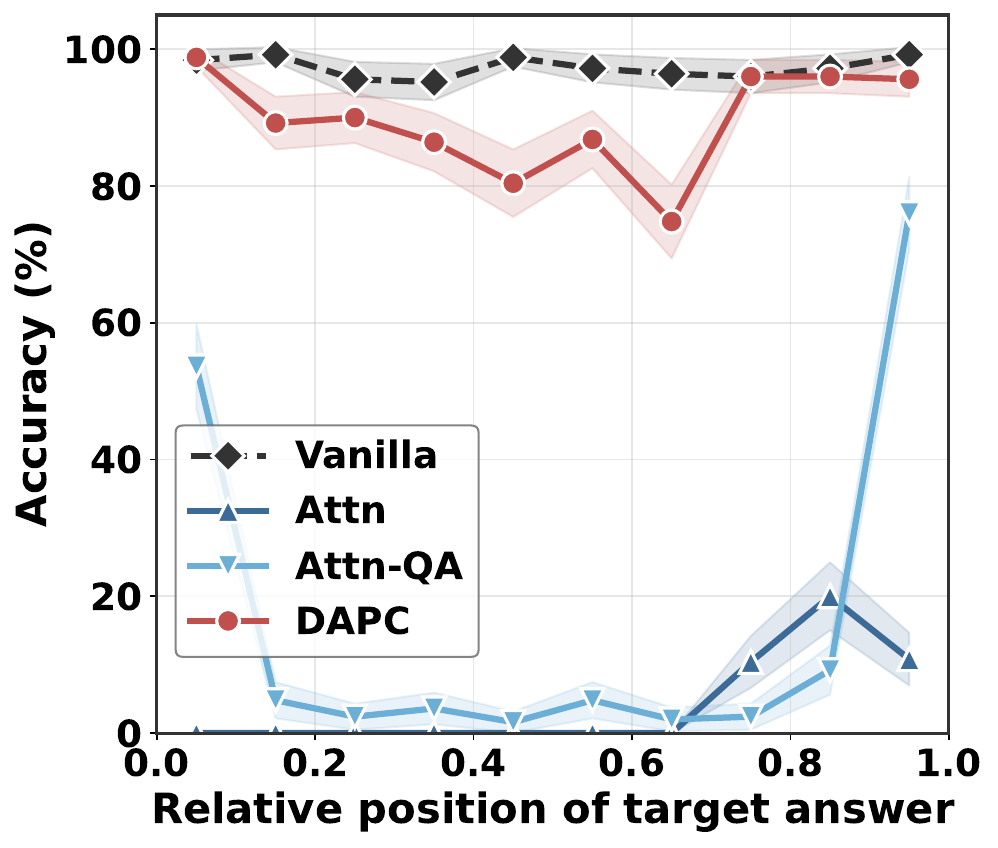}
    }
    \hfill
    \subcaptionbox{Phrase fragmentation}{
        \includegraphics[width=0.21\textwidth]{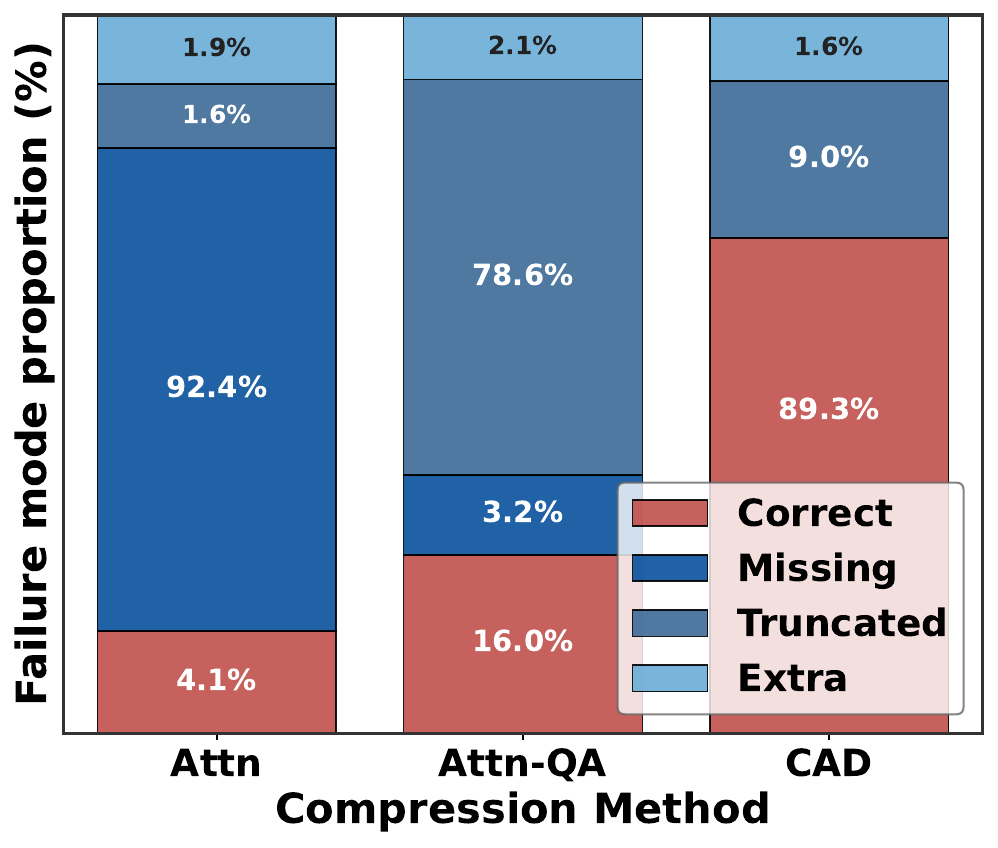}
    }
    \hfill
    \subcaptionbox{Attention decomposition}{
        \includegraphics[width=0.21\textwidth]{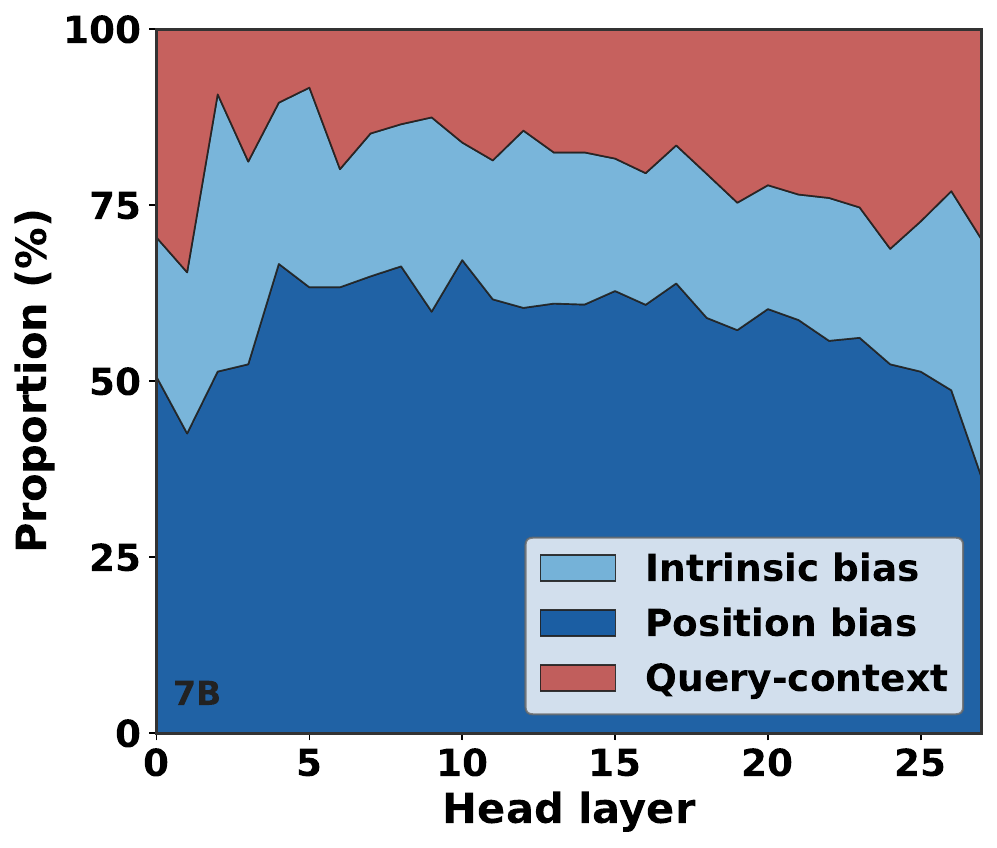}
    }
    \hfill
    \subcaptionbox{Relation between local and vertical pattern}{
        \includegraphics[width=0.31\textwidth]{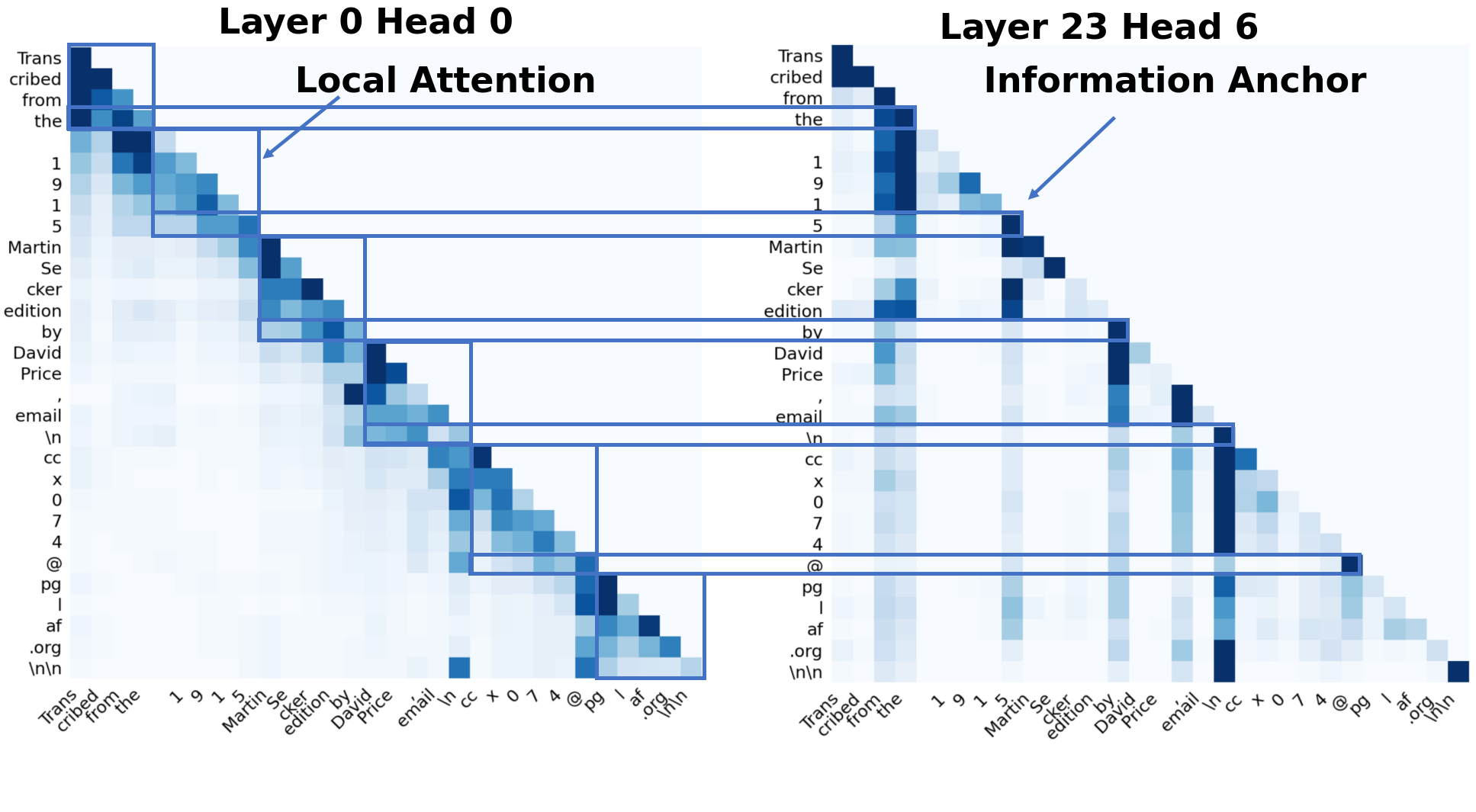}
    }
    \caption{
    Failure modes and bias analysis of attention-based compression.
    (a)~Moving the same target answer across the context produces 
    a U-shaped performance curve after attention-based compression.
    (b)~Query-aware attention substantially reduces the missing-answer rate, 
    while the remaining failures are dominated by phrase fragmentation.
    (c)~Controlled perturbations attribute attention variation to 
    position-bias, intrinsic-bias, and query-context components.
    (d)~Illustration of local attention patterns in low layers
    and vertical attention patterns in high layers, 
    computed on the first NarrativeQA sample with Qwen2.5-0.5B-Instruct.
    }
    \label{fig:observation-analysis}
\end{figure*}

\subsection{Failure Modes}
\label{sec:failure-mode}
We construct the synthetic benchmark DenseNeedle, in which each sample consists of concatenated key--value pairs and the query is a randomly selected key. Both keys and values are randomly generated strings with controlled lengths, minimizing interference from the model's parametric knowledge and ensuring that the answer must be retrieved from the provided context. For the position-bias diagnostic, we relocate this target pair across the context while keeping the query and extra context fixed.
As shown in Figure~\ref{fig:observation-analysis} (a), 
the full-context setting maintains stable performance across all target positions, 
whereas attention-based compression exhibits a U-shaped accuracy pattern.
This indicates that position bias distorts attention-based token selection.
We further quantify phrase fragmentation after compression.
Phrase fragmentation refers to cases in which the relevant region is identified 
but only part of a multi-token phrase is retained.
Figure~\ref{fig:observation-analysis} (b)
shows the proportions of different failure modes under Attn, Attn-QA, and CAD.
Here, Attn-QA denotes query-conditioned raw-attention token selection.
This result shows that query awareness can reduce the missing-answer cases, 
while phrase fragmentation remains the main failure mode.

\subsection{Attention Analysis}
\label{sec:attention-analysis}
To further analyze the attention bias underlying the failure modes,
we propose the hypothesis that attention consists of three components:
\begin{equation}
    A_k(C,q)
    \approx
    A_k^{\mathrm{pos}}(C) + A_k^{\mathrm{int}}(C) + A_k^{\mathrm{rel}}(C,q),
    \label{eq:attention_decomposition}
\end{equation}
where attention bias is
$A_k^{\mathrm{bias}}(C) = A_k^{\mathrm{pos}}(C) + A_k^{\mathrm{int}}(C)$.
$A_k^{\mathrm{pos}}$ denotes position bias, 
namely an attention preference associated with the position of token $x_k$ in the context.
$A_k^{\mathrm{int}}$ denotes intrinsic bias, 
namely a stable attention preference associated with the token and its local structural role.
$A_k^{\mathrm{rel}}$ denotes query-context relevance, 
which captures the semantic relation between the current query and context content.

To analyze the above hypothesis,
we conduct a three-factor variance decomposition aligned with
Eq.~\ref{eq:attention_decomposition}.
First, we vary the query while holding the context and sentence order fixed. Variation across queries is attributed to the query-aware component, while the shared component is treated as query-agnostic. Second, we permute sentences while preserving sentence-internal order. Variation across sentence positions is attributed to position bias. The component invariant to both query and position perturbations is attributed to intrinsic bias.
The results in Figure~\ref{fig:observation-analysis} (c)
show that position-bias and intrinsic-bias components account for a substantial part of attention variation.
These variations motivate attention calibration, but shared variation is not necessarily harmful bias, and permutation also changes context. More details are provided in Appendix B.2.

As shown in Figure~\ref{fig:observation-analysis} (d), 
we observe that low-layer attention often appears as triangular patterns, and their boundaries frequently align with higher-layer vertical stripes. 
For example, when the phrase ``1905'' is tokenized into four tokens, 
vertical attention may place most of the score on the final token ``5'', 
which can cause the phrase fragmentation observed in Figure~\ref{fig:observation-analysis} (b). 
Prior work links vertical attention patterns to both head-specific preferences and cross-layer information aggregation~\cite{SpecializedHeads,PunctuationPredicates}.

\begin{figure}[htp]
    \centering
    \includegraphics[width=1.0\columnwidth]{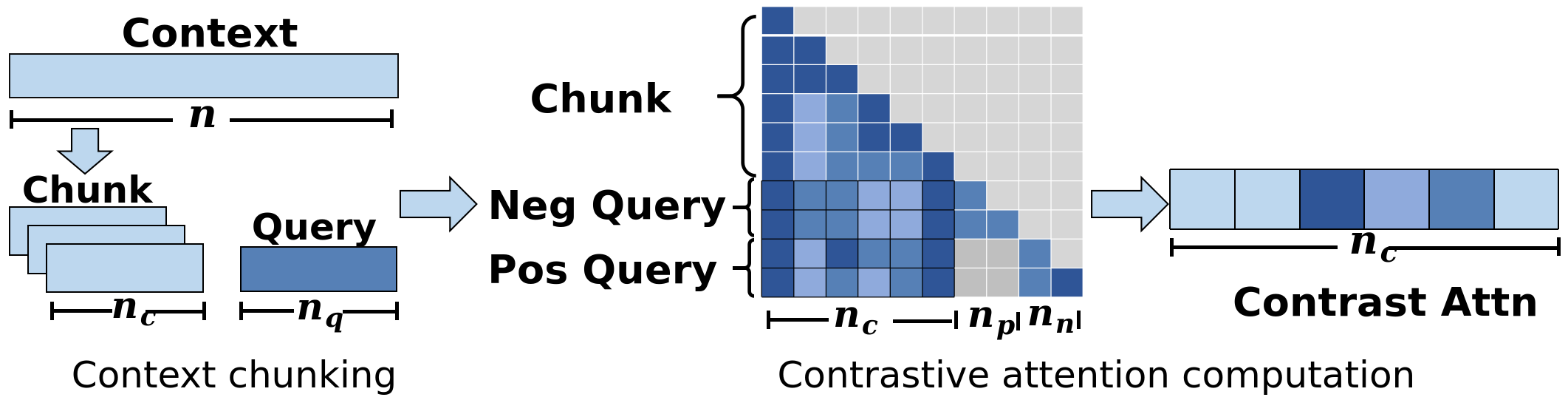}
    \caption{
   Illustration of CAD computation. 
   Both queries reuse the shared context KV cache.
    }
    \label{fig:optimization}
\end{figure}

\section{Methodology}
\label{sec:method}

To address the failure modes identified above, 
we propose DAPC, a two-stage prompt compression method. 
DAPC first applies contrast-based attention debiasing to suppress the attention bias, 
and then applies Anchor2Span compensation 
to convert token-level salience into span-level extraction, 
thereby reducing phrase fragmentation.

\subsection{Contrast-Based Attention Debiasing}
\label{sec:contrast-attention}

For query-aware prompt compression,
a useful selection score should primarily reflect the relevance between the query and context.
Directly estimating the attention bias for every context is expensive.
However, the analysis above suggests that a substantial part of position bias
and intrinsic bias is query-agnostic.
Thus, for different queries over the same context $C$, 
$A_k^{\mathrm{bias}}(C)$ can be approximated as shared.
CAD therefore constructs two query-induced attention profiles
and subtracts them to suppress the shared component.

For each chunk, 
CAD constructs two queries:
a positive query $q^{+}$ that contains the task query, 
using the default template
$q^{+}$: ``Pay attention to key information about: \{query\}.'',
and a task-agnostic negative query $q^{-}$ such as
$q^{-}$: ``Pay attention to redundant information.''. 
The final score $s_k$ is calculated as:
\begin{equation}
    \begin{aligned}
        s_k
        &=
        A_k(C,q^{+})-\alpha A_k(C,q^{-}) \\
        &\approx
        A_k^{\mathrm{rel}}(C,q^{+})
        -\alpha A_k^{\mathrm{rel}}(C,q^{-})
        +(1-\alpha)A_k^{\mathrm{bias}}(C).
    \end{aligned}
    \label{eq:contrast_score}
\end{equation}
where $\alpha\ge0$ controls the subtraction strength.
An ideal negative query would approximately cancel the shared bias when $\alpha=1$, 
while $\alpha>1$ applies a stronger penalty to tokens with high background attention.
In practice, 
task-agnostic means that
$q^{-}$ should avoid strong affinity to any specific content region, 
so that its attention mainly reflects background intrinsic patterns
rather than task-specific retrieval.
We analyze ablations on negative-query design in RQ2.

\subsection{Anchor2Span Compensation}
\label{sec:anchor2span}

Based on the above observations, 
we hypothesize that the vertical attention patterns are closely associated with local phrase structure.
Due to information aggregation, 
even after suppressing the two major types of attention bias, 
query-induced attention may still concentrate on a small number of information anchors.
Score-level debiasing alone therefore cannot fully resolve the resulting phrase fragmentation.
To address this issue, 
we further improve the extraction granularity by moving from individual tokens to spans.

A direct solution would be to explicitly identify phrase boundaries using syntactic tools such as spaCy,
or to train an additional classifier to recognize structural patterns from attention maps.
However, both approaches introduce additional computational or modeling overhead.
Given the pronounced score peaks induced by vertical attention patterns,
we instead assume that a subset of high-scoring tokens is enriched for phrase
boundaries and can serve as approximate right boundaries of phrases.
Let $\mathcal{B}(C)$ denote the token indices of phrase boundaries in context $C$, 
and let $\mathcal{T}_{\rho}(C)$ denote the top-$\rho$ fraction of tokens 
ranked by score $s_k$.
We hypothesize that there exists an anchor ratio $\rho$ such that:
\begin{equation}
    \frac{|\mathcal{T}_{\rho}(C)\cap\mathcal{B}(C)|}{|\mathcal{T}_{\rho}(C)|}
    >
    \frac{|\mathcal{B}(C)|}{N},
\end{equation}
which indicates that phrase boundaries are enriched among high-attention tokens 
compared with raw context.
Accordingly, 
we treat tokens in $\mathcal{T}_{\rho}(C)$ as candidate information anchors 
and use them as right boundaries to construct spans, 
without assuming that every selected anchor is an exact linguistic boundary.
We validate this assumption empirically in the RQ3 Anchor2Span analysis.
Once these candidate right boundaries are obtained,
we form right-anchored candidate spans ending at the selected anchors,
thereby changing the basic extraction unit from individual tokens to spans.
Tokens to the right of the last selected anchor are not included in an
additional tail span, since the selected tokens are defined as right boundaries.
We next rank the resulting candidate spans.
To better reflect the importance of the entire span
and reduce the influence of an erroneously selected high-scoring token,
we use the mean token score within each span as its salience score.
Finally, 
we rank candidate spans within each chunk by their salience scores
and retain high-scoring spans under the per-chunk token-budget constraint.

\subsection{Overall Algorithm Pipeline}
\label{sec:pipeline}
Given a context $C$, query $q$ and budget $B$, we first split the context into $m=\lceil N/n_c\rceil$ chunks of length $n_c$ (1,024 by default) to reduce prefill cost and enable parallelization,
\textbf{Score calculation.}
Each chunk $C_i$ is prefilled once to build the KV cache. 
The positive query $q^{+}$ and negative query $q^{-}$ are forwarded over the shared cache, 
from which we collect $A_k(C_i,q^{+})$ and $A_k(C_i,q^{-})$,
and the contrast score is then calculated according to Eq.~\ref{eq:contrast_score}.
The total budget $B$ is allocated uniformly across chunks, with each chunk
receiving a per-chunk budget of approximately $B/m$.
Anchor2Span is controlled by two independent hyperparameters: 
the anchor ratio $\rho$ fixes the density of right-boundary candidates, 
while the per-chunk token budget enforces the final selection.
\textbf{Span partition.} 
Within chunk $C_i$, let $\rho\in(0,1]$ denote the anchor ratio (AR). 
DAPC takes the $K_i=\lceil \rho |C_i| \rceil$ tokens with the largest
scores $s_k$ as candidate anchors. 
After sorting them as $a_1 < \cdots < a_{K_i}$ and using
$a_0$ to denote the chunk start for notation,
each candidate anchor serves as the right boundary of a span
$\mathrm{span}(a_j) := (a_{j-1}, a_j]$.
The region to the right of $a_{K_i}$ is not assigned a separate candidate span
unless one of its tokens is selected as an anchor.
AR controls the density of right-boundary candidates, not how much of the chunk is retained. 
Larger AR yields more candidate anchors and shorter average spans,
while smaller AR produces coarser spans.
\textbf{Span selection.} Each candidate span is scored by mean salience,
$S(\mathrm{span}(a_j)) := |\mathrm{span}(a_j)|^{-1}
\sum_{k \in \mathrm{span}(a_j)} s_k$, rather than by the endpoint anchor alone,
which reduces the effect of a single spurious peak inside a long span. 
DAPC then ranks candidate spans by $S(\mathrm{span})$ 
and greedily retains them until the budget is exhausted, 
so that selection operates on spans.
Finally,
the selected spans are restored to their original context order
and concatenated to form the compressed context $\hat C$,
which is passed to the downstream language model together with
the original task query $q$.

\subsection{Complexity and Beneficial Regime}
\label{sec:complexity}

For a fixed decoder-only backbone, we omit model-dependent constant factors in the asymptotic analysis. With input length $N$, chunk length $n_c$, maximum query length $n_{\max}=\max(n_{q^{+}},n_{q^{-}})$, compression budget $B$, and output length $t$, the full-context inference cost is $T_{\mathrm{full}}=O(N^2+Nt+t^2)$, while the cost of DAPC is
\begin{equation}
  T_{\mathrm{DAPC}} =
    \underbrace{O(N n_c)}_{\text{chunk prefill}}
    + \underbrace{O(N n_{\max})}_{\text{two query passes}}
    + \underbrace{O\!\big((B^2 + Bt + t^2)\big)}_{\text{downstream inference}}.
  \label{eq:complexity}
\end{equation}
The query-pass overhead $O(N n_{\max})$ is negligible in practice since $n_{\max} \ll n_c$. Ignoring this lower-order term, DAPC reduces the total inference cost whenever $N(N-n_c)+t(N-B)>B^2$. Given a fixed chunk size $n_c=1024$ and budget $B=0.2N$, this condition becomes $t>1280-1.2N$, indicating that the compression overhead can be amortized when either the input context or the generation is sufficiently long. Conversely, for a fixed context length and $t=0$, the retention rate satisfies $B/N<\sqrt{1-n_c/N}$. For $N=10K$, compressing only about 5\% of the input tokens is already sufficient to offset the compression overhead.

\begin{table*}[t]
    \centering
    \resizebox{\textwidth}{!}{
    \begin{tabular}{lccccccccccccccccc}
    \toprule
    \multicolumn{1}{c}{Method}
        & \multicolumn{3}{c}{Single-Document QA}
        & \multicolumn{3}{c}{Multi-Document QA}
        & \multicolumn{3}{c}{Summarization}
        & \multicolumn{3}{c}{Few-shot Learning}
        & \multicolumn{2}{c}{Synthetic}
        & \multicolumn{2}{c}{Code}
        & \multicolumn{1}{c}{Avg}
    \\
    \cmidrule(lr){2-4}\cmidrule(lr){5-7}\cmidrule(lr){8-10}\cmidrule(lr){11-13}\cmidrule(lr){14-15}\cmidrule(lr){16-17}
        & Nar.QA & Qasper & MF-en
        & Hot.QA & 2Wi.QA & Musi.
        & GovRe. & QMSum & M.News
        & TREC & Tri.QA & SAMSum
        & PassCnt & PassRet
        & RepoB & LCC \\
    \midrule
    Original Prompt 
        & 27.22 & 44.14 & 50.95 
        & 59.61 & 45.51 & 30.58 
        & 31.91 & 23.54 & 23.31 
        & 42.00 & 88.14 & 39.93 
        & 8.50  & 100.00 & 18.88 & 20.78 & 40.94 \\
    Zero-Shot 
        & 7.38  & 11.00 & 14.59 
        & 27.79 & 26.47 & 11.03 
        & 10.61 & 15.12 & 8.28  
        & 8.00  & 84.31 & 34.85 
        & 4.00  & 4.50 & 5.76 & 19.76 & 18.34 \\
    \midrule
    \multicolumn{18}{l}{\textit{Query-agnostic prompt compression}} \\
    Attn 
        & 13.65 & 33.75 & 32.77 
        & 38.87 & 30.43 & 21.08 
        & 26.00 & 21.08 & 23.25 
        & 44.50 & 86.86 & 32.25 
        & 4.50 & 10.00 & 25.62 & 19.36 & 29.00 \\
    PPL 
        & 11.55 & 29.82 & 27.80 
        & 29.74 & 29.10 & 8.68 
        & 24.47 & 19.71 & 23.11 
        & 38.00 & 88.26 & 30.17 
        & 3.00 & 13.00 & 25.94 & 18.27 & 26.29 \\
    DAC 
        & 12.15 & 34.60 & 34.05 
        & 34.00 & 30.09 & 15.62 
        & 19.75 & 20.68 & 23.02 
        & 52.50 & 87.67 & 36.79 
        & 3.50 & 10.00 & 9.18 & 6.38 & 26.87 \\
    EHPC 
        & 12.22 & 28.17 & 31.14 
        & 30.68 & 32.01 & 14.07 
        & 26.56 & 19.79 & 23.20 
        & 37.75 & 88.38 & 23.86 
        & 2.50 & 16.50 & 9.11 & 11.60 & 25.47 \\
    KVzip-PC 
        & 10.07 & 28.14 & 31.85 
        & 30.52 & 33.19 & 9.64 
        & 21.43 & 19.89 & 23.00 
        & 55.75 & 84.72 & 33.13 
        & 5.00 & 2.50 & 23.46 & 19.16 & 26.97 \\
    LLMLingua 
        & 9.38 & 20.58 & 21.43 
        & 24.56 & 28.87 & 9.84 
        & 23.58 & 18.66 & 22.16 
        & 34.00 & 86.48 & 36.21 
        & 5.00 & 8.00 & 7.70 & 10.61 & 22.94 \\
    LLMLingua-2
        & 16.50 & 41.28 & 37.50
        & 41.46 & 37.91 & 18.84
        & 28.19 & 21.44 & 23.09
        & 18.75 & 86.70 & 35.50
        & 5.00 & 10.50 & 14.01 & 11.77 & 28.03 \\
    PartPrompt
        & 10.28 & 26.85 & 25.88
        & 32.34 & 29.62 & 12.11
        & 22.22 & 20.11 & 21.84
        & 8.59 & 87.83 & 35.33
        & \textbf{7.50} & 9.50 & \textbf{31.60} & 10.86 & 24.53 \\
    \midrule
    \multicolumn{18}{l}{\textit{Query-aware prompt compression}} \\
    Attn-QA 
        & 18.73 & 35.63 & 45.03
        & 49.10 & 40.98 & 26.25 
        & 24.94 & 20.99 & 23.94 
        & 57.85 & 87.94 & 34.41
        &  3.50 & 72.00 
        & 24.85 & 18.09 
        & 36.51 \\
    LongLLMLingua 
        & 12.36 & 28.74 & 31.10 
        & 32.90 & 28.18 & 13.01 
        & 24.47 & 19.80 & 22.39 
        & 42.75 & 86.78 & 37.21 
        & 4.00 & 17.50 & 8.28 & 4.75 & 25.89 \\
    LRP-QA 
        & 15.76 & 31.30 & 31.86 
        & 42.37 & 35.22 & 21.24 
        & 25.45 & 19.91 & 22.92 
        & 51.50 & 87.78 & 32.37 
        & 4.00 & 19.00 & 8.90 & 7.81 & 28.59 \\
    EHPC-QA
        & 20.51 & 37.43 & 41.83
        & 45.82 & 40.56 & 23.74
        & 24.04 & 21.25 & 24.22
        & 63.50 & 87.90 & 36.70
        & 6.00 & 59.00
        & 26.17 & 22.11
        & 36.30 \\
    Compact
        & 13.93 & 37.45 & 40.05
        & 50.30 & 41.54 & 20.21
        & 24.58 & 17.94 & 23.04
        & 54.00 & 86.18 & 33.68
        & 4.50 & 30.00
        & 25.71 & 13.50
        & 32.29 \\
    \midrule
    \rowcolor{lighterblue}
    DAPC w/o A2S
        & 22.96 & 37.79 & 47.60
        & 51.48 & 44.09 & 32.89 
        & 27.10 & 21.20 & 23.96 
        & 68.50 & 87.89 & 35.85 
        & 5.00 & 76.00 
        & 25.68 & 18.51 
        & 39.16 \\
    \rowcolor{lighterblue}
    DAPC w/o CAD
        &   19.63   &  35.90     &  45.67
        &   54.12   &   39.37    & 27.80
        &   25.14   &   21.25    &  \textbf{24.25}
        &   \textbf{71.14}   &    87.78  &  36.52
        &   4.50    &  \textbf{98.00}
        &   27.29   & \textbf{24.33} 
        &   40.17   \\
    \rowcolor{lightblue}
    DAPC
        & \textbf{23.08} & \textbf{41.70} & \textbf{49.32}
        & \textbf{55.88} & \textbf{46.19} & \textbf{32.98}
        & \textbf{28.45} & \textbf{21.93} & 24.14
        & 70.25 & \textbf{88.47} & \textbf{38.01}
        & 7.28  & 96.00
        & 26.12 & 23.69
        & \textbf{42.09} \\
    \bottomrule
    \end{tabular}
    }
    \caption{
        Performance of different methods on LongBench under a 2{,}000-token budget 
        with Qwen2.5-7B-Instruct backbone.
        \textsc{DAPC w/o A2S} uses CAD without Anchor2Span;
        \textsc{DAPC w/o CAD} uses Anchor2Span without CAD;
        \textsc{DAPC} adds Anchor2Span compensation.
        Higher values indicate better performance. 
        The best scores among the compression methods are boldfaced.
    }
    \label{tab:main_table}
\end{table*}

\section{Experiments}
\label{sec:experiments}
We evaluate DAPC from three perspectives: 
\textbf{RQ1}: overall effectiveness across tasks, models, budgets, and context lengths; 
\textbf{RQ2}: sensitivity to contrastive mechanism design choices; 
\textbf{RQ3}: span construction and anchor ratio analysis.
Dataset and implementation details are provided in Appendices D and E, and
case studies in Appendix F.

\paragraph{Datasets.}
LongBench~\cite{longbench} covers moderate lengths ($\approx$1K--15K tokens) 
across six categories: 
single-document QA, multi-document QA, summarization, 
few-shot learning, synthetic tasks, and code. 
InfiniteBench~\cite{InfiniteBench} provides extreme-length inputs ($\approx$100K tokens). 
All prompt construction and metric computation follow the official implementations.

\paragraph{Baselines and Implementation.}
We organize baselines in three groups.
Original Prompt evaluates the full uncompressed context, while Zero-Shot keeps only the task query or instruction.
First, query-agnostic prompt compressors score context without conditioning on the task query, 
including LLMLingua~\cite{LLMLingua}, LLMLingua-2~\cite{LLMLingua-2}, 
PartPrompt~\cite{PartPrompt}, DAC~\cite{DAC}, EHPC~\cite{EHPC},
Attn, PPL, and the prompt-compression adaptation KVzip-PC~\cite{KVzip}.
Second, query-aware prompt compressors use the task query during compression,
including LongLLMLingua~\cite{LongLLMLingua},
LRP-QA~\cite{AttnLRP}, Attn-QA, EHPC-QA, Compact~\cite{CompACT}, and our DAPC.
Attn-QA denotes query-conditioned raw-attention token selection.
Third, KV-cache eviction baselines include
Compactor~\cite{Compactor}, ExpectedAttn~\cite{ExpectedAttention}, 
and PyramidKV~\cite{PyramidKV}, which are compared in Figure~\ref{fig:different_ratio}.
Unless otherwise stated, we use Qwen2.5-7B-Instruct as the compressor with
chunk size $n_c{=}1024$, a total budget $B{=}2000$ allocated uniformly across
all chunks, $\alpha{=}1.0$, and anchor ratio $\rho=0.2$.
Prompt-compression baselines are implemented with the LLMLingua framework
and KV-cache baselines use the Microsoft KVPress framework. 
All experiments run on two NVIDIA RTX A6000 48-GB GPUs.

\subsection{RQ1: Overall Effectiveness}
\label{subsec:rq1}

\paragraph{Overall Comparison on LongBench.}
Starting from the query-aware Attn-QA baseline, DAPC w/o A2S and DAPC w/o CAD each ablate one component, and full DAPC combines both.
As shown in Table~\ref{tab:main_table}, DAPC improves over the strongest query-agnostic prompt baseline by 13.09 points
on average, and over query-aware attention baselines such as Attn-QA and
EHPC-QA by 5.58 and 5.79 points, respectively.
It also slightly exceeds the uncompressed Original Prompt on the overall average
despite the aggressive budget.
This suggests that compression can both retain task-critical evidence and
remove distracting context noise that hurts the reader model.
Both components contribute: starting from Attn-QA's 36.51 average,
CAD alone reaches 39.16, Anchor2Span alone reaches 40.17, and combining them reaches 42.09.
These gains also vary across tasks: compared with Attn-QA, CAD alone improves NarrativeQA from 18.73 to 22.96, while Anchor2Span alone improves PassageRetrieval from 72.00 to 98.00. These examples illustrate how the two components contribute to different tasks under the same budget.

\begin{figure}[h]
    \centering
    \includegraphics[width=0.46\textwidth]{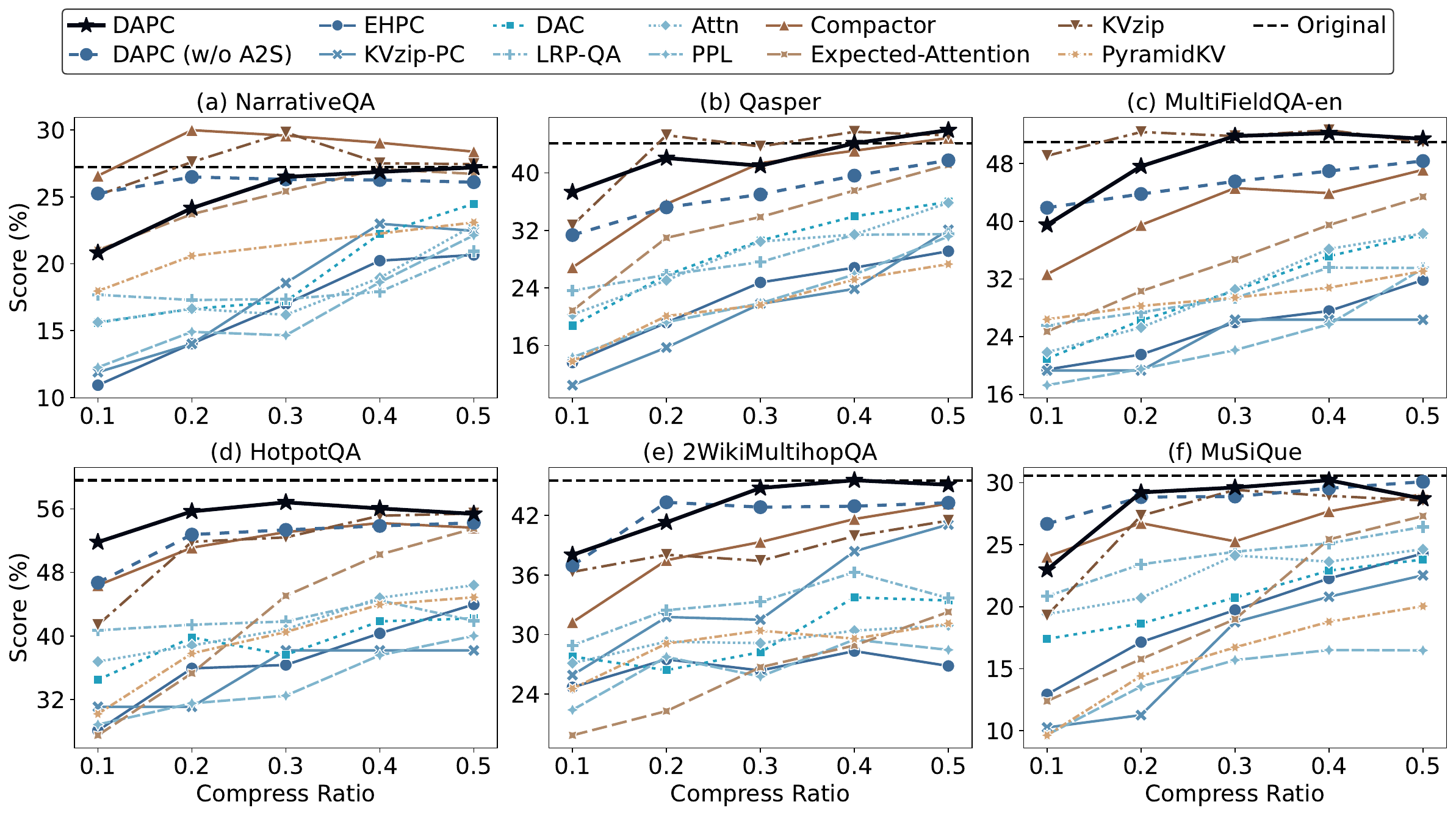}
    \caption{
        Performance under varying retention rates with Qwen2.5-7B-Instruct.
        The horizontal axis (labeled Compress Ratio) denotes the retained fraction.
        }
    \label{fig:different_ratio}
\end{figure}

\paragraph{Varying Compression Budgets.}
\label{subsec:ratio}
Figure~\ref{fig:different_ratio} shows 
DAPC matches or surpasses strong KV-cache methods across the full retention-rate sweep. 
This is the only experiment where KV-cache baselines are compared directly.
The two approaches target different stages: 
prompt compression reduces prefill cost by shortening input, 
while KV-cache eviction reduces decoding-time cost, the two approaches can be combined in a deployed system.

\begin{table}[h]
    \centering
    \setlength{\tabcolsep}{3pt}
    \resizebox{\columnwidth}{!}{
    \begin{tabular}{lcccccc}
        \toprule
        Method & En.Dia & En.Sum & En.MC & En.QA & Zh.QA & Avg \\
        \midrule
        GPT-4 
            &  8.50 & 14.73 & 67.25 & 22.44 & 25.96 & 27.78 \\ 
        Kimi-Chat 
            & 11.50 & 17.96 & 72.49 & 16.52 & 17.93 & 27.28 \\
        \midrule
        Attn 
            & 10.50 & 11.76 & 21.62 &  3.56 & 17.98 & 13.08 \\
        Attn-QA 
            & 11.67 & 11.45 & 41.92 &  6.27 & 19.05 & 18.07 \\
        DAC 
            &  9.50 & 10.66 & 22.59 &  3.29 & 18.35 & 12.88 \\
        \rowcolor{lightblue}
        DAPC 
            & \textbf{14.00} & \textbf{13.23} & \textbf{45.85} 
            & \textbf{9.33} & \textbf{27.84} & \textbf{22.05} \\
        \bottomrule
    \end{tabular}
    }
    \caption{ 
        Performance of different methods on InfiniteBench at a 20\% retention rate. 
        }
    \label{tab:infinitebench}
\end{table}

\paragraph{Robustness to Longer Contexts.}
Table~\ref{tab:infinitebench} 
shows that our method achieves consistent improvements 
over compressed-context baselines on InfiniteBench.
The GPT-4 and Kimi-Chat rows are full-context proprietary-model references
reported by InfiniteBench.
Compared with these full-context references, DAPC retains 79.4\% of the GPT-4
average and 80.8\% of the Kimi-Chat average at this retention rate.
These references use different readers and do not measure the effect of
compression relative to the same reader on the full context.

\begin{figure}[ht]
    \centering
    \subcaptionbox{Compressor efficiency}{
        \includegraphics[width=0.22\textwidth]{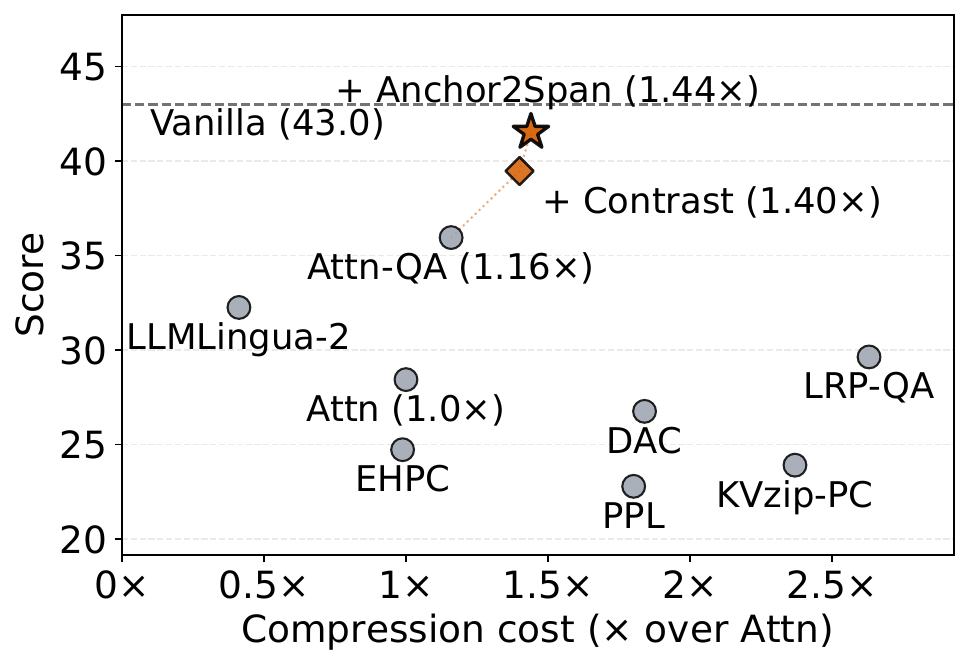}
    }
    \hfill
    \subcaptionbox{Compressor size scaling}{
        \includegraphics[width=0.22\textwidth]{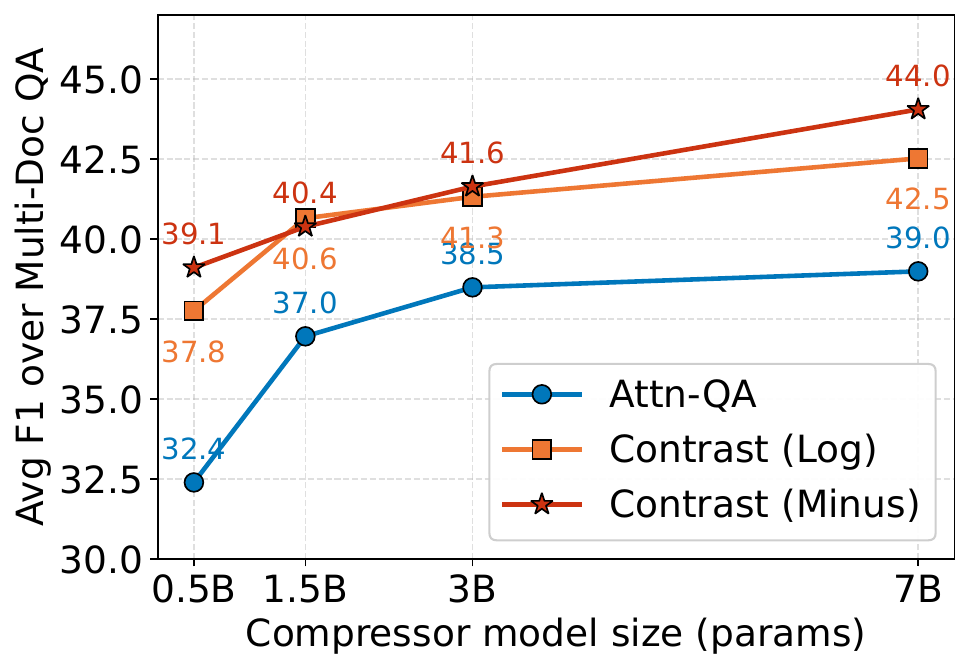}
    }
    \caption{
        Comparing compression cost 
        and compressor size scaling on LongBench.
    }
    \label{fig:efficiency}
\end{figure}

\paragraph{Compression Efficiency.}
To avoid hardware and implementation differences, we report compression cost relative to single-pass attention (Attn~$=1\times$). As shown in Figure~\ref{fig:efficiency}(a),
DAPC costs $1.44\times$, 
slightly higher than attention-based compressors, 
yet delivers the best performance at the same compression budget.
Appendix B.7 reports a complementary end-to-end latency estimate.
LLMLingua-2 is faster, as it relies on a small model trained for compression, 
but this supervision ties it to the training distribution; 
DAPC requires no compression-specific training.
In Figure~\ref{fig:efficiency}(b), 
we sweep four Qwen2.5 compressors ($0.5$B--$7$B) 
while using the same Qwen2.5-7B-Instruct reader under a 2K-token budget.
Across all sizes, contrastive scoring consistently improves over Attn-QA 
by roughly $2$--$3$ F1 on average.
DAPC therefore retains its advantage even with a small scoring model, 
and unlike supervised compressors such as LLMLingua-2 
it requires no compression-specific training, 
supporting its use across the tested Qwen2.5 compressor sizes.

\subsection{RQ2: Contrastive Mechanism Analysis} 
\label{subsec:rq2}

\paragraph{Contrast Operators.}
Let $a_k^{+}=A_k(C,q^{+})$ and $a_k^{-}=A_k(C,q^{-})$ denote
the positive and negative attention scores.
We compare three contrast operators:
Minus ($a_k^{+} - \alpha a_k^{-}$),
Div ($a_k^{+}/(a_k^{-}+\varepsilon)$), and
Log contrast ($\log(a_k^{+}+\varepsilon) - \alpha\log(a_k^{-}+\varepsilon)$),
with $\alpha{=}1$ and $\varepsilon{=}10^{-10}$, 
where $\varepsilon$ prevents instability from near-zero scores.
Minus directly matches CAD's subtraction view, Div performs similar in this comparison, Log contrast gives comparable gains while improving numerical stability.

\begin{figure}[t]
    \centering
    \subcaptionbox{Contrast operators\label{fig:different_contrast}}{
        \includegraphics[width=0.222\textwidth]{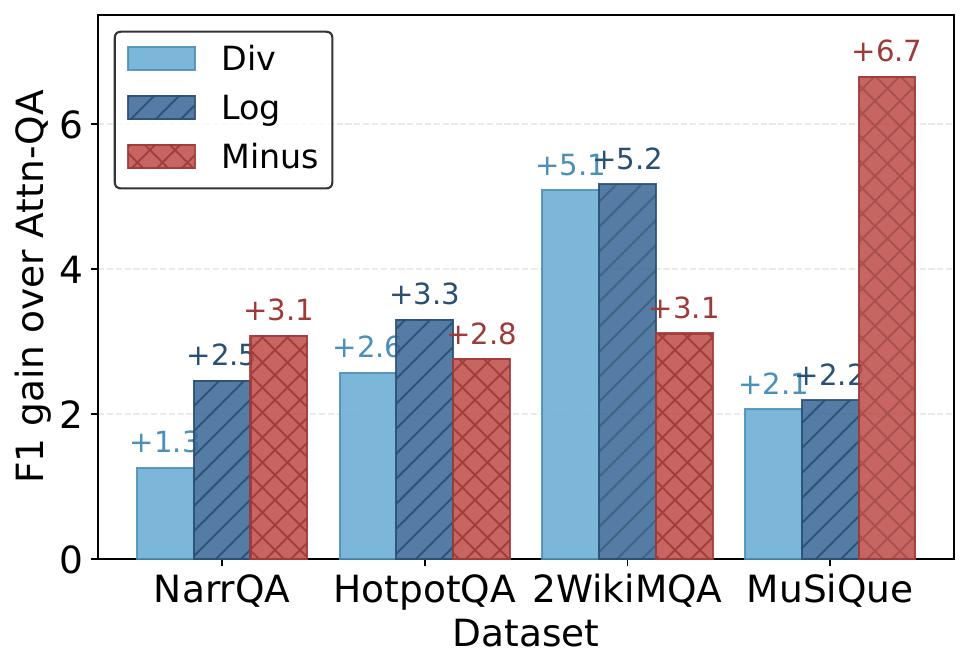}
    }
    \hfill
    \subcaptionbox{Attention decomposition\label{fig:additive_advantage}}{
        \includegraphics[width=0.222\textwidth]{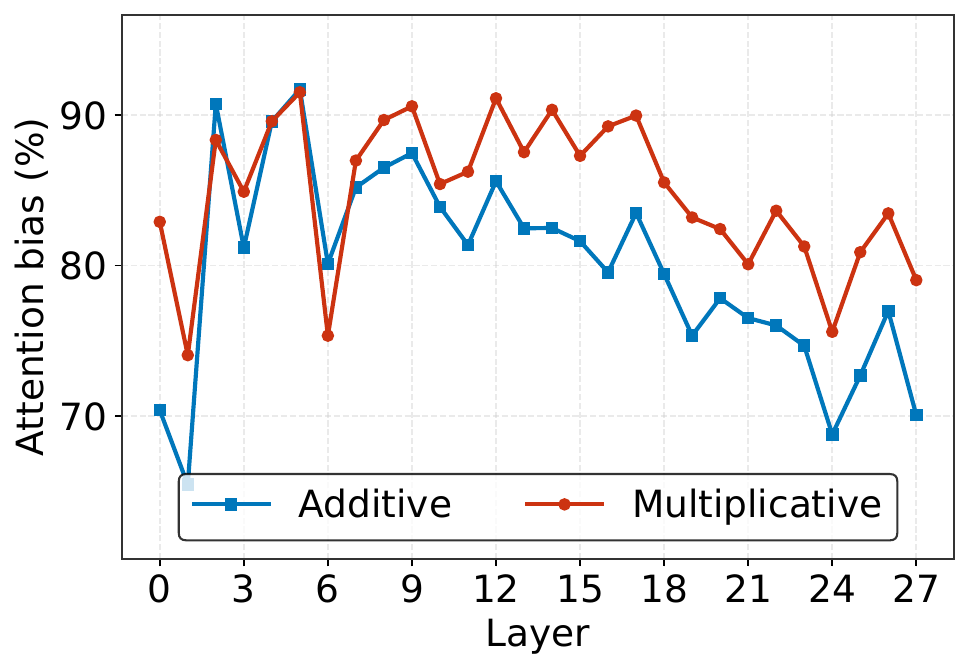}
    }
    \caption{
        (a)~Gains from three contrast operators.
        (b)~Attention decomposition results provide auxiliary evidence
        for shared cross-query attention components.
    }
    \label{fig:contrast_and_factorization}
\end{figure}

We use Eq.~\ref{eq:attention_decomposition} to compare additive and
multiplicative decompositions into intrinsic, position, and query-context
components.
The multiplicative variant applies the same three-factor grouping in
log-attention space, corresponding to a product-form counterpart of
Eq.~\ref{eq:attention_decomposition}.
Using Qwen2.5-7B-Instruct (28 layers $\times$ 28 attention heads), we evaluate
300 LongBench contexts from six datasets, with 50 contexts per dataset,
12 queries, and 10 sentence-order permutations per context.
Figure~\ref{fig:contrast_and_factorization}(b)
shows the layer-wise decomposition results.
The intrinsic and position components together explain about
80\% of the attention variation in both variants,
showing substantial query-agnostic attention variation, which need not all be harmful bias.

\begin{figure}[h]
    \centering
    \subcaptionbox{Sensitivity to prompt construction}{
        \includegraphics[width=0.26\textwidth]{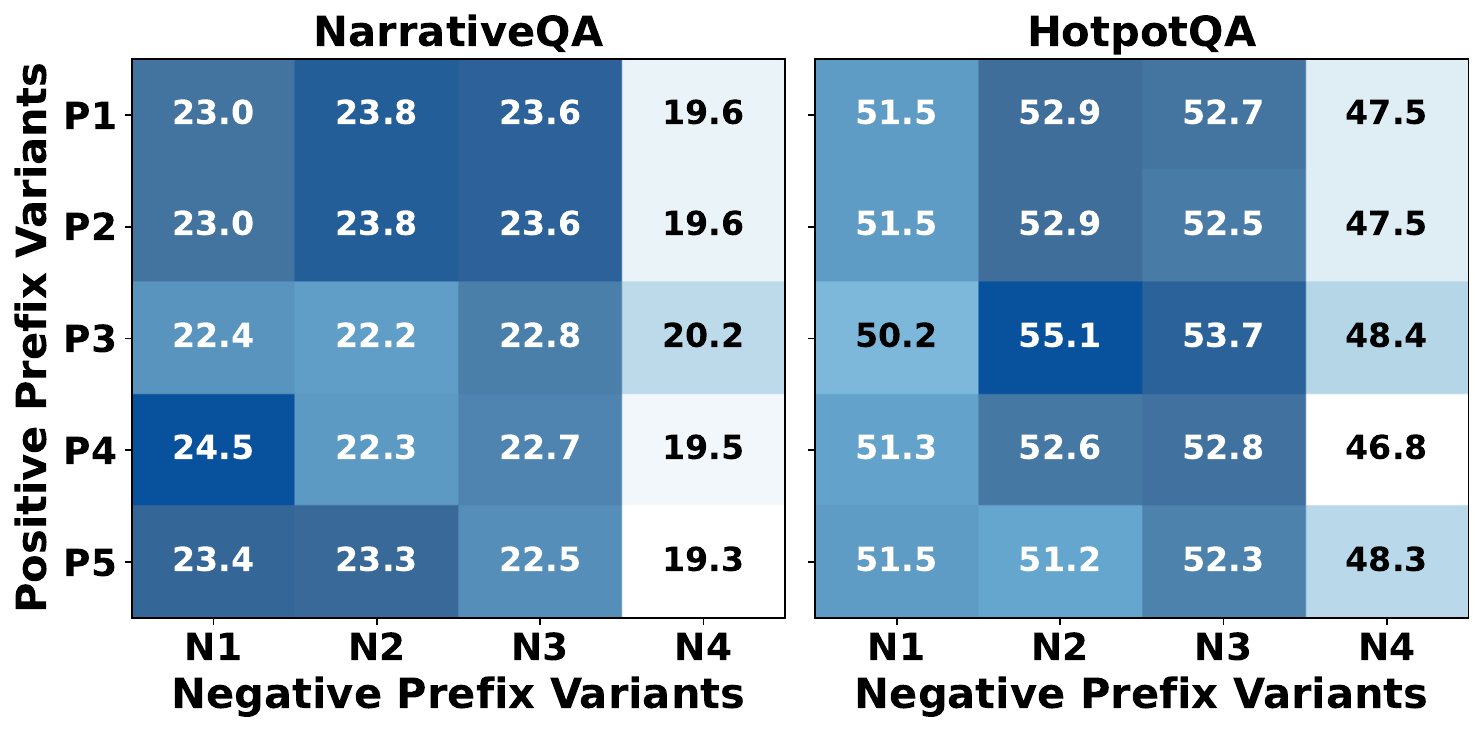}
    }
    \subcaptionbox{Negative query length}{ 
        \includegraphics[width=0.175\textwidth]{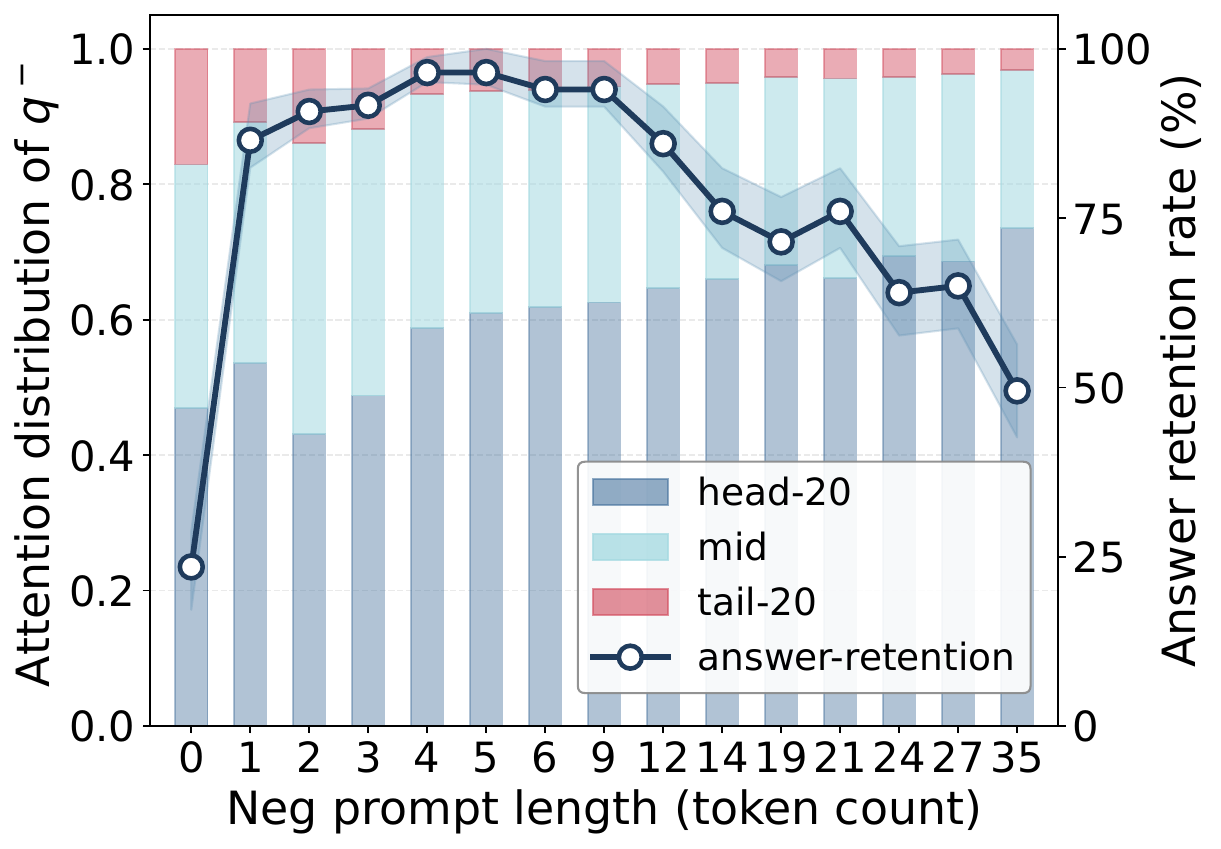} 
    } 
    \caption{ 
        (a)~Robustness of DAPC 
        under different positive and negative query constructions. 
        (b)~Effect of negative query length on DenseNeedle under compression. 
        }
    \label{fig:negq_validate}
\end{figure}

\paragraph{Negative Query Design.}
Figure~\ref{fig:negq_validate}(a) tests the downstream consequence over 
a $5\!\times\!4$ grid of positive and negative query variants of decreasing length. 
Together with the paraphrased negative query variants detailed in Appendix B.5,
the results show that CAD is robust to prompt wording and does not rely on a narrow hand-crafted template.
The key requirement is a negative query that induces a background attention profile; 
task-agnostic variants remain stable, 
whereas queries without a useful contrast signal are consistently weaker.

Figure~\ref{fig:negq_validate}(b) 
further isolates negative query length using short, paraphrased, and descriptive variants.
A compact and semantically weak negative query is sufficient to suppress
recency-heavy attention, so length matching with $q^{+}$ is unnecessary.
Overly long or descriptive negative queries gradually degrade performance by
reintroducing content-specific attention concentration.

\begin{figure}[h]
    \centering
    \subcaptionbox{Effect of chunk size}{
        \includegraphics[width=0.22\textwidth]{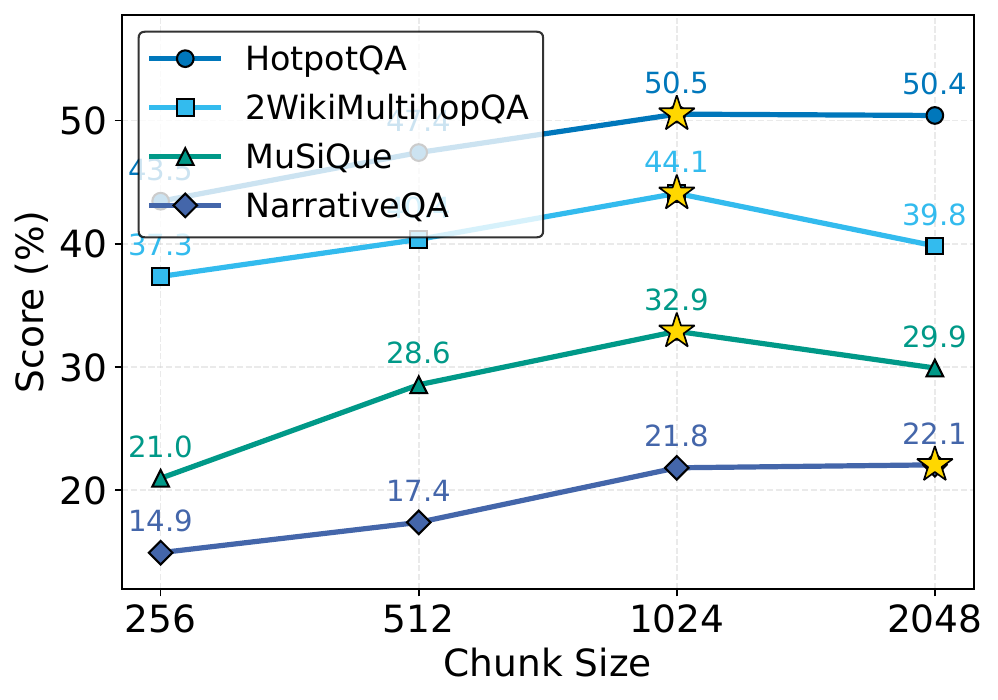}
    }
    \subcaptionbox{Effect of contrast coefficient}{
        \includegraphics[width=0.22\textwidth]{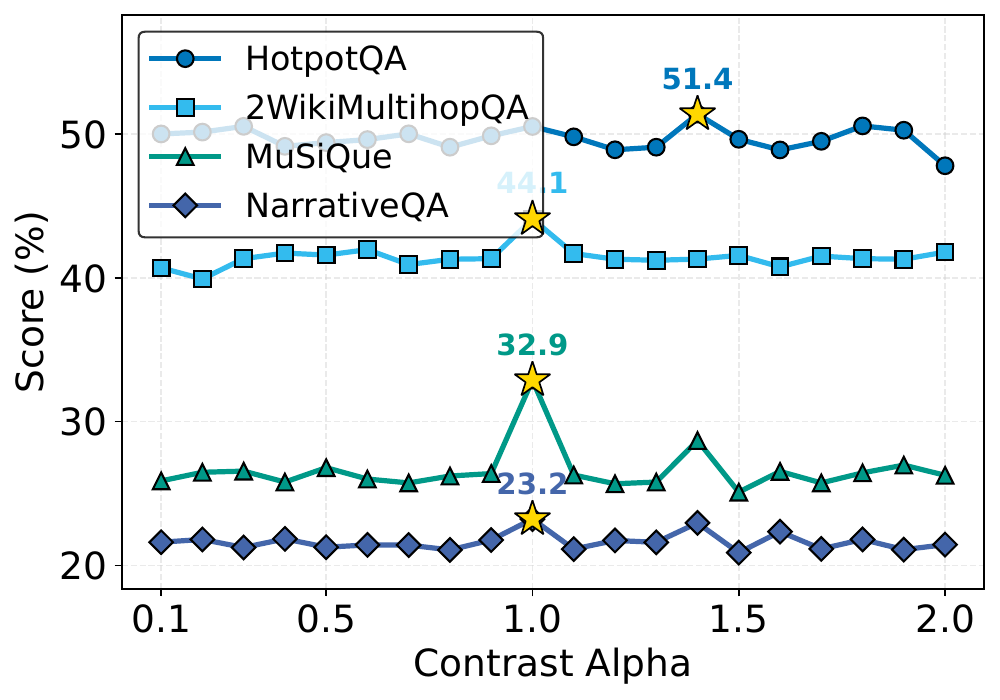}
    }
    \caption{
        Hyperparameter sensitivity on LongBench.
    }
    \label{fig:hp_analysis}
\end{figure}

\paragraph{Hyperparameter Sensitivity.}
As shown in Figure~\ref{fig:hp_analysis},
a larger $n_c$ better approximates global attention 
but raises the attention cost to $O(Nn_c)$, linear in $n_c$.
Performance saturates at $n_c{=}1024$, 
the knee of this cost-quality curve.
The contrast coefficient performs best near $\alpha{=}1.0$.
Both overly small and overly large $\alpha$ values lead to clear performance degradation.

\subsection{RQ3: Anchor2Span Analysis}
\label{subsec:rq3}

\begin{figure}[h]
    \centering
    \subcaptionbox{Anchor--phrase alignment}{
        \includegraphics[width=0.22\textwidth]{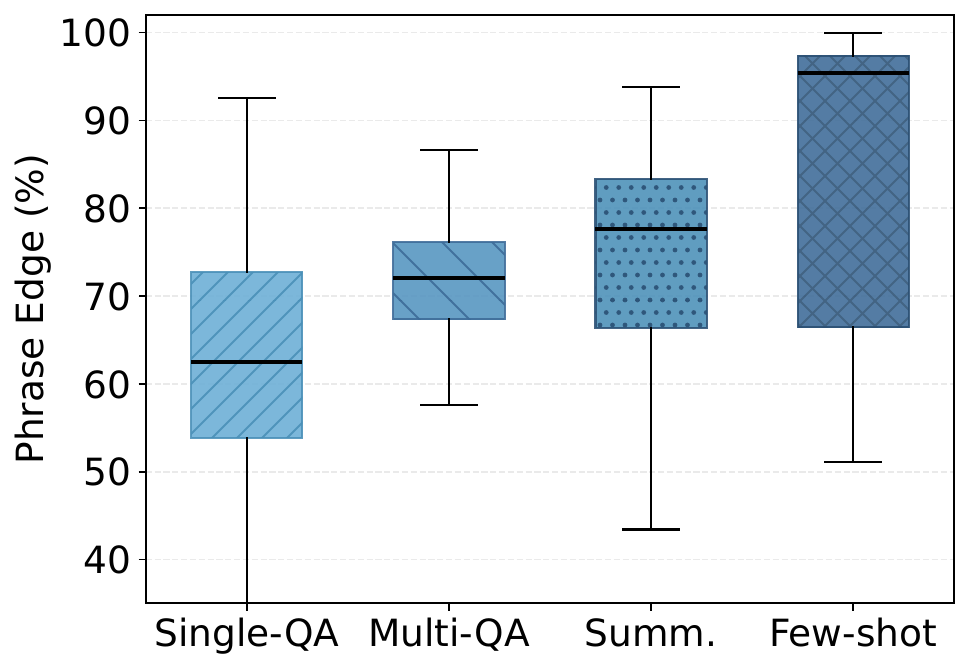}
    }
    \subcaptionbox{Span construction variants}{
        \includegraphics[width=0.22\textwidth]{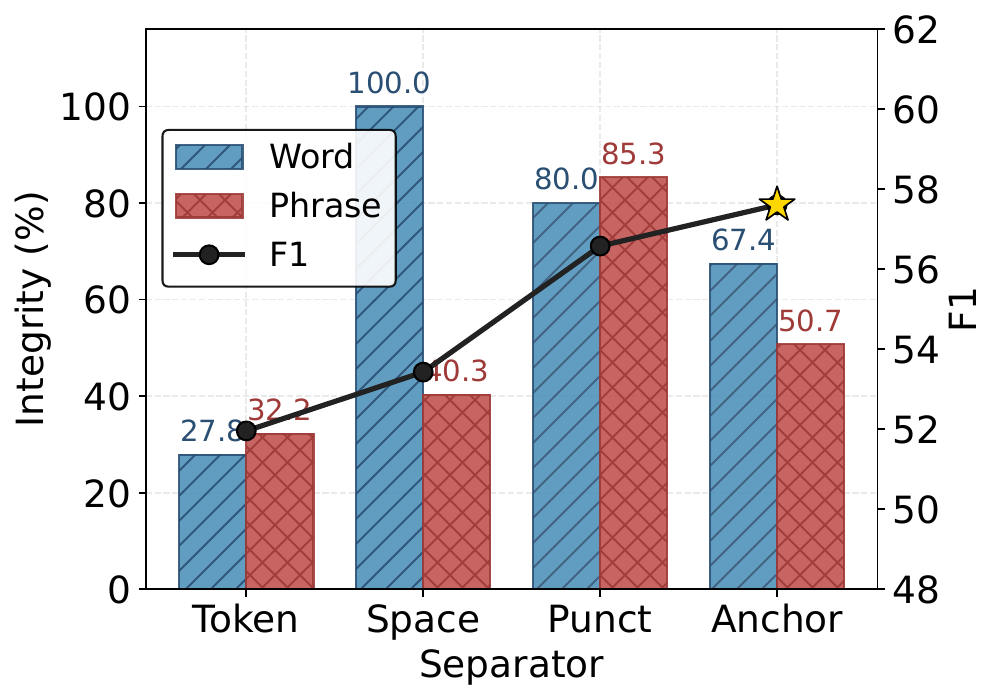}
    }
    \caption{
        Analysis of the Anchor2Span hypothesis and span-construction strategies.
    }
    \label{fig:span_construction}
\end{figure}

\paragraph{Validating the Anchor Hypothesis.}
We first examine whether high-attention anchors tend to coincide with 
the boundaries of locally coherent phrases, as assumed by Anchor2Span.
We use Attn-QA with a fixed compression budget of 2,000 tokens and select the top-$20\%$ scoring tokens as anchors.
To obtain reference phrase boundaries, 
we extract multi-word content units from the original text using spaCy, 
including named entities, compound-noun phrases, and numerical expressions.
An anchor is regarded as a phrase-boundary anchor 
if it corresponds to the final token of an extracted phrase.
Across 800 samples from all 16 LongBench tasks,
a substantial proportion of high-attention anchors coincide with phrase boundaries, 
as shown in Figure~\ref{fig:span_construction}(a).
This alignment is consistent with using attention peaks as approximate boundaries; it does not by itself establish enrichment over the boundary base rate.

\paragraph{Effect of Span Granularity.}
We further investigate how span granularity affects phrase integrity and downstream quality.
Phrase Integrity indicates the proportion of complete phrases 
that are retained among the phrases touched by the compressed context.
Experiments are conducted with the same Attn-QA scores and the 2,000-token budget.
We compare Token-level selection, Space2Span using word boundaries, 
Punct2Span using punctuation-based boundaries, and our score-driven Anchor2Span.
Figure~\ref{fig:span_construction}(b) 
shows that phrase integrity is not monotonically correlated with downstream performance.
Fine-grained token- or word-level selection tends to fragment multi-word semantic units.
In contrast, punctuation-based grouping preserves larger textual units 
but also retains more low-relevance tokens under the fixed compression budget.
Anchor2Span instead derives span boundaries from the score distribution and constructs compact, 
coherent spans around informative anchors.

\begin{figure}[h]
    \centering
    \subcaptionbox{Variants of span ranker}{
        \includegraphics[width=0.22\textwidth]{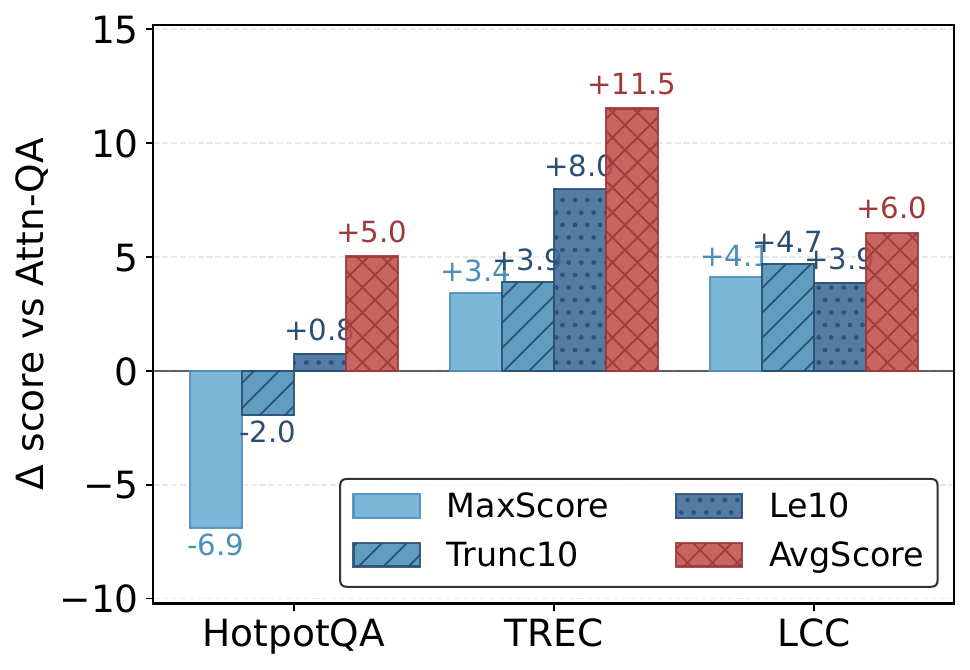}
    }
    \subcaptionbox{Sensitivity analysis of AR}{
        \includegraphics[width=0.22\textwidth]{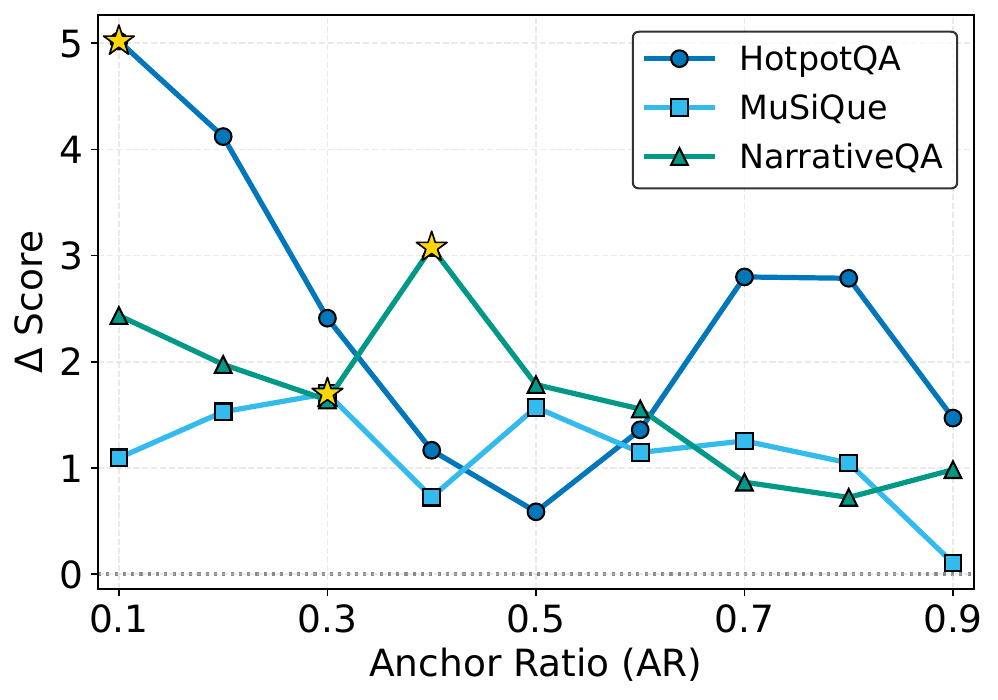}
    }
    \caption{
        Analysis of A2S variants and the anchor hypothesis.
    }
    \label{fig:ar_analysis}              
\end{figure}

\paragraph{Span Rank Score.}
The default span $(a_{j-1},a_j]$ may over-cover content irrelevant to the anchor.
We thus probe how span scoring and length interact with selection through four variants:
AvgScore ranks by mean salience $S(\mathrm{span}(a_j))$, 
MaxScore ranks by the endpoint anchor alone, 
isolating whether the mean adds anything beyond it;
Trunc10 truncates over-long spans into $10$-token sub-spans, 
and Le10 (length $\le 10$) discards spans longer than $10$ outright.
Figure~\ref{fig:ar_analysis} (a) shows that Anchor2Span (mean scoring) outperforms all three alternatives on HotpotQA, TREC, and LCC. 
MaxScore selection is susceptible to spans containing a few spuriously high-scoring tokens, 
while mean scoring identifies spans with sustained query relevance.

\paragraph{Anchor Ratio (AR).}
Figure~\ref{fig:ar_analysis} (b) shows that Anchor2Span consistently outperforms Attn-QA across the anchor-ratio sweep.
We select $\rho=0.2$ as a balanced default,
corresponding to an average span length of about five tokens.

\section{Conclusion}
We revisited the common assumption that raw attention scores can serve as a token-importance proxy for prompt compression. Our empirical analysis shows that attention bias and uneven attention allocation across tokens within a phrase can lead to pronounced failure modes. We further formulate and empirically validate two hypotheses: attention bias is largely query-agnostic, and high-scoring tokens are closely associated with phrase boundaries. Motivated by these findings, we develop a lightweight, training-free method from two complementary perspectives: debiasing attention scores and adapting the compression granularity. Experiments on LongBench, InfiniteBench, and other benchmarks demonstrate the effectiveness and robustness of our method.

\section*{Acknowledgments}
This work was supported by CCF-Taobao \& Tmall Group TECH Kangaroo Fund (NO.2026010), National Natural Science Foundation of China (U22B2038, 62422202).

\onecolumn
\setcounter{page}{1}
\setcounter{figure}{0}
\setcounter{table}{0}
\setcounter{equation}{0}
\thispagestyle{plain}
\pagestyle{plain}
\vspace*{1em}
\begin{center}
  {\LARGE\bfseries Supplementary Material for DAPC:\\
   Efficient Prompt Compression with Debiased Attention for\\
   Long-Context Transformer Inference\par}
  \vspace{1em}
  Xiaolong Meng, Junping Du, Zhe Xue, Yingxia Shao,\\
  Zeli Guan, Tong Zhao, Di Wang, Ming Weng
\end{center}
\vspace{2em}

\appendix

\setcounter{secnumdepth}{2}

\makeatletter

\newcommand{\@apptocline}[5]{
  \par\vskip\z@\@plus.2\p@
  \begingroup
    \leftskip=#1\relax
    \rightskip=\z@
    \hangindent=#2\relax \hangafter=1\relax
    \interlinepenalty\@M
    \noindent\makebox[#2][l]{#3\hspace{0.4em}}#4\nobreak\dotfill\nobreak\makebox[1.6em][r]{\pageref{#5}}\par
  \endgroup
}
\newcommand{\apptocsec}[3]{%
  \vskip 6\p@\@plus3\p@
  {\bfseries\@apptocline{0pt}{2.2em}{#1}{#2}{#3}}%
}
\newcommand{\apptocsub}[3]{%
  \@apptocline{2.6em}{2.2em}{#1}{#2}{#3}%
}
\makeatother

\begin{center}
  {\Large\bfseries Appendix Table of Contents}
\end{center}

\apptocsec{A}{Discussion}{app:discussion}
\apptocsub{A.1}{Query Dependence and Multi-Turn Dialogue}{app:toc-a1}
\apptocsub{A.2}{Prompt Compression vs.\ KV-Cache Compression}{app:toc-a2}
\apptocsub{A.3}{Black-Box Deployment and Local Preprocessing}{app:toc-a3}
\apptocsub{A.4}{Information Loss and Responsible Use}{app:toc-a4}

\apptocsec{B}{Extended Experiments}{app:extended_experiments}
\apptocsub{B.1}{Details of the Controlled Observations}{app:observation_details}
\apptocsub{B.2}{Factorial Variance Decomposition of Attention}{app:factorial_decomposition}
\apptocsub{B.3}{Compression Failure Mode Analysis}{app:failure_mode_analysis}
\apptocsub{B.4}{Anchor2Span Boundary and Phrase-Integrity Details}{app:anchor2span_details}
\apptocsub{B.5}{Negative Query and Prompt-Variant Details}{app:negative_query_details}
\apptocsub{B.6}{Additional Extended Results}{app:additional_extended_results}
\apptocsub{B.7}{End-to-End Efficiency Estimates}{app:e2e_efficiency}

\apptocsec{C}{What Prior Work Establishes About the Underlying Attention Patterns}{app:related-evidence}
\apptocsub{C.1}{Evidence Map}{app:h1}
\apptocsub{C.2}{Shared Bias Rather Than Exact Query Independence}{app:h2}
\apptocsub{C.3}{Discussion of Vertical Patterns and Fig.~23}{app:h3}
\apptocsub{C.4}{Implications for DAPC}{app:limits}

\apptocsec{D}{Datasets}{app:datasets}
\apptocsub{D.1}{LongBench Tasks}{app:toc-d2}
\apptocsub{D.2}{DenseNeedle Synthetic Benchmark}{app:denseneedle}

\apptocsec{E}{Baseline Details}{app:baselines}

\apptocsec{F}{Case study}{app:case_study}

\twocolumn 

\section{Discussion}
\label{app:discussion}

\subsection{Query Dependence and Multi-Turn Dialogue}\label{app:toc-a1}

DAPC is inherently query-aware: 
its contrastive scoring mechanism requires a task-specific query to distinguish query-relevant attention from query agnostic attention patterns.
Consequently, its advantage is expected to diminish in genuinely query-agnostic tasks, 
such as generic summarization, where no specific information need is available to guide compression.
This represents an important boundary of the proposed method rather than a setting that DAPC is designed to address.

Nevertheless, we argue that the query requirement is relatively mild in retrieval-centric LLM applications.
In RAG and tool-augmented agent pipelines, 
retrieval is typically initiated to accomplish an explicit task, 
such as answering a question, verifying a claim, or collecting evidence for a downstream action.
The retrieval query, 
the user instruction, or a rewritten task goal can therefore provide a natural positive query for DAPC.
In this sense, query-aware compression is particularly compatible with goal-directed retrieval, 
where the system already maintains an explicit description of the information being sought.
Consistent with this motivation, 
DAPC and other query-aware attention variants provide larger gains than their query-agnostic counterparts under tight compression budgets, 
as shown in Table~\ref{tab:main_table}.

A related limitation is that DAPC performs compression with respect to a fixed query, 
whereas the active information need may evolve throughout a multi-turn dialogue.
However, this does not necessarily require re-compression at every turn.
When successive turns refine the same task or preserve the same underlying goal, 
the previously compressed context can remain relevant and may be reused.
A dialogue-level query can also be constructed from the current user request together with a compact representation of the active task goal, 
rather than relying only on the latest utterance.

When the information need changes substantially, re-compression becomes necessary.
Importantly, such a shift often also changes what information should be retrieved in the first place.
For retrieval-based systems, 
it is therefore more appropriate to update the retrieval query 
and compress the newly relevant evidence than to preserve context selected for an obsolete goal.
Thus, the fixed-query assumption mainly limits reuse across genuine task shifts, 
rather than preventing DAPC from being applied to multi-turn interactions.

\subsection{Prompt Compression vs.\ KV-Cache Compression}\label{app:toc-a2}

Prompt compression and KV-cache compression reduce inference cost at different stages of the pipeline 
and should therefore be viewed as complementary rather than competing techniques.

Prompt compression removes tokens before they are processed by the target LLM.
It consequently reduces the amount of computation required during prefilling and shortens the context represented in the KV cache, 
which can further reduce attention computation during subsequent decoding.
In contrast, KV-cache compression reduces the amount of cached representation that must be retained during inference, 
primarily targeting memory consumption and decoding efficiency.

The two approaches also differ in their deployment requirements.
Most KV-cache compression methods require access to internal model states, attention mechanisms, or cache-management logic.
They are therefore difficult to apply when the target LLM is accessed only through a black-box API.
Prompt compression instead transforms the textual input before inference 
and does not require modifying the target model or accessing its internal KV cache.
This makes it applicable to both locally hosted models and proprietary API-based LLMs.

These properties are not mutually exclusive.
For models whose internals are accessible, prompt compression can first reduce the input context 
and KV-cache compression can subsequently reduce the remaining cache.
Combining the two therefore provides a natural direction 
for jointly reducing prefill computation, decoding overhead, and memory consumption.

\subsection{Black-Box Deployment and Local Preprocessing}\label{app:toc-a3}

The black-box API setting further highlights a practical advantage of prompt compression.
A lightweight compressor can be deployed locally to reduce retrieved documents 
before they are transmitted to a remote LLM service.
This reduces the number of input tokens processed by the remote model and can consequently lower API cost, 
communication overhead, and server-side prefill latency.

Local compression can also be integrated with privacy-preserving preprocessing.
For example, compression may be followed or accompanied by a dedicated redaction module 
that removes personally identifiable or otherwise sensitive information before the context leaves the local environment.
Such a pipeline is potentially useful in enterprise or privacy-sensitive applications 
in which documents must be processed by externally hosted LLMs.

We emphasize, however, that DAPC itself does not provide a formal privacy guarantee.
Its objective is to retain query-relevant information rather than to identify sensitive information.
Privacy protection should therefore be implemented through an explicit redaction or privacy-preserving mechanism 
rather than being assumed as a consequence of compression.

\subsection{Information Loss and Responsible Use}\label{app:toc-a4}

Finally, like all lossy prompt-compression methods, 
DAPC introduces an inherent risk of information loss.
Tokens or spans assigned low importance may still contain qualifications, 
supporting evidence, provenance, or contextual details that become relevant to the downstream model.
Aggressive compression may therefore produce incomplete or distorted evidence, 
particularly when the information need is underspecified or changes after compression.

This issue is especially important in high-stakes applications, 
where an omitted condition or minority piece of evidence may affect the resulting decision.
Compression should therefore be treated as an explicit preprocessing step whose output can be traced back to the original context.
Practical systems may additionally adopt conservative compression budgets, 
retain access to the uncompressed source, or trigger retrieval and re-compression when the active information need changes substantially.

Accordingly, DAPC is best viewed as a mechanism for improving the efficiency of goal-directed context processing 
rather than as a lossless substitute for the original document.
Its practical benefits are strongest when the information need is explicit 
and the system can recover or revisit the source context when necessary.

\section{Experiment Details}
\label{app:extended_experiments}

This section provides additional experiments and diagnostic analyses.
Firstly, we provide the complete experimental settings and metric definitions for
the controlled observations in Section~\ref{sec:observation}, 
including the positional failure pattern, target truncation, and attention decomposition.
Figure~\ref{fig:factorial_decomposition} provides the detailed attention-decomposition
evidence corresponding to the decomposition panel in the main paper.
Secondly, we evaluate whether the improvements of DAPC transfer across model
backbones and remain stable across different context-length regimes.

\subsection{Details of the Controlled Observations}
\label{app:observation_details}

\begin{figure}[t]
    \centering
    \subcaptionbox{U-shaped positional failure}{
        \includegraphics[width=0.47\columnwidth]{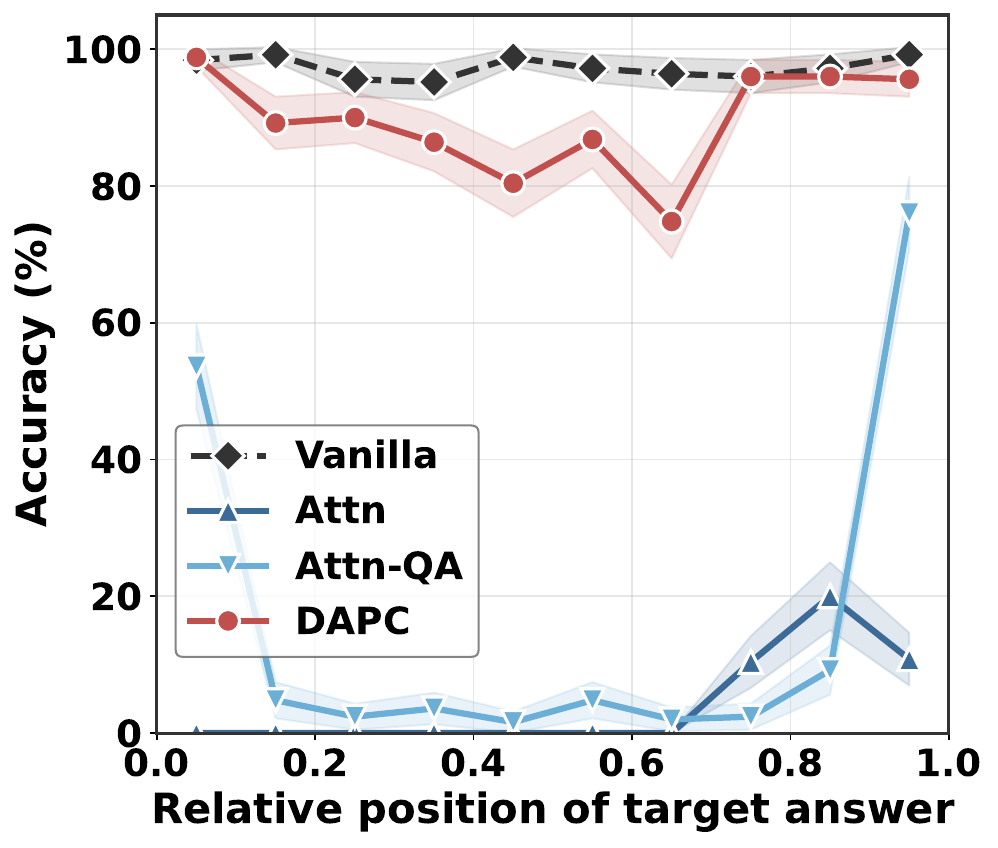}
    }
    \hfill
    \subcaptionbox{Target truncation}{
        \includegraphics[width=0.47\columnwidth]{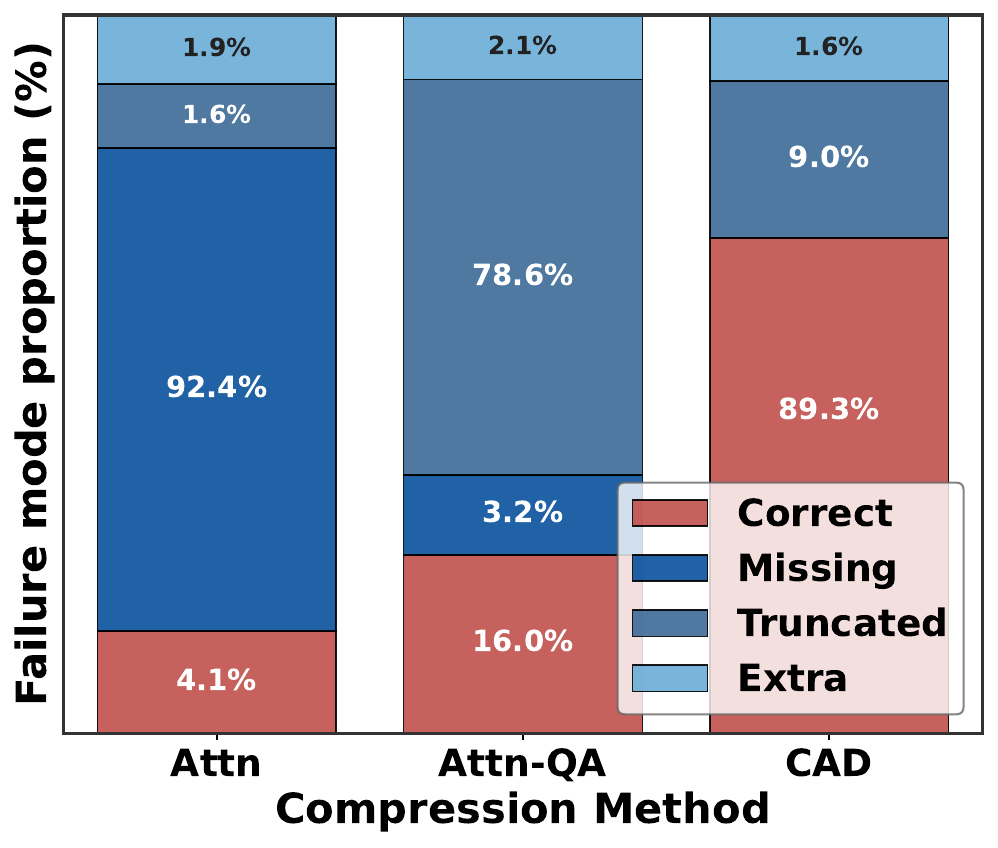}
    }
    \caption{
        Controlled observations underlying the design of DAPC:
        positional sensitivity induced by attention-based compression,
        compression-error decomposition.
    }
    \label{fig:observations}
\end{figure}

Figure~\ref{fig:observations} 
summarizes the two controlled observations that motivate the design of DAPC.
The first experiment isolates the positional failure 
induced by attention-based token selection.
The second decomposes compression errors according to whether the target is
missed, partially retained, or fully retained.
The following paragraphs provide the corresponding experimental settings,
metrics, and diagnostic criteria.

\paragraph{DenseNeedle construction.}
DenseNeedle follows a controlled associative-recall format.
We generate 50 independent contexts, each containing 50 key--value records,
and query each record once, yielding 2{,}500 evaluation instances.
Each record uses the template
\texttt{Entry i: key k maps\_to value v.}
Keys and values are unique six-character alphabetic strings, and each record is
augmented with five filler words sampled from a fixed neutral vocabulary.
The queried record position is represented by
\(\mathrm{pos}=i/(49)\), where \(i\) is the zero-indexed record position.
The average context length is approximately 1.2K tokens under the
Qwen2.5-7B-Instruct tokenizer.

\paragraph{Compression and evaluation settings.}
Unless otherwise stated, the compressor and reader are both
Qwen2.5-7B-Instruct.
The position diagnostic uses a single chunk by setting the chunk size to
8{,}192 tokens, so that chunk boundaries do not introduce additional position
effects.
The retention rate is \(r=0.3\), the contrast coefficient is
\(\alpha=1.0\), and query-conditioned attention is aggregated by mean over
query suffix tokens.
We report exact match (EM), where a prediction is correct if it contains the
gold value string.
For Figure~\ref{fig:observations}(a), EM is averaged over 10 equally spaced
relative-position bins.
We also summarize the curve using head, middle, and tail regions, corresponding
to the first, middle, and final thirds of the context.
The bias gap is defined as the difference between the better of the head/tail
regions and the middle region.

\paragraph{Compared methods.}
The diagnostic compares uncompressed inference, query-agnostic attention
(Attn), query-conditioned attention (Attn-QA), token-level contrastive scoring
(Contrast), and entry-aligned span selection using the same contrastive token
scores.
In the synthetic DenseNeedle format, each entry is an observed record boundary;
entry-aligned selection therefore tests the effect of preserving a complete
key--value record once any token inside the record receives a high score.
This controlled entry boundary should not be conflated with the natural-language
phrase boundaries studied in Appendix~\ref{app:anchor2span_details}.

\subsection{Factorial Variance Decomposition of Attention}
\label{app:factorial_decomposition}

We use a factorial analysis to quantify how suffix-to-context attention varies with token identity, context position, and query.
This provides the three-factor variance decomposition summarized in the main text.
Sentence-order permutation separates position-related variation from variation associated with individual tokens.

\paragraph{Experimental setup.}
We evaluate Qwen2.5-0.5B-Instruct and Qwen2.5-7B-Instruct on six LongBench datasets:
NarrativeQA, HotpotQA, MuSiQue, Qasper, GovReport, and PassageRetrieval-en.
We sample 50 contexts from each dataset, yielding 300 contexts per model.
Each context contains at least eight sentences and is truncated to at most 2{,}048 tokens.

For each context, we construct 12 queries and 10 sentence orders.
The query set contains the original query and 11 queries sampled from other examples.
The order set contains the original sentence order and nine random sentence permutations.
Sentence permutation changes the position of each sentence while preserving its content and internal token order.

For each layer and attention head, we record the attention from the final suffix token to every context token.
The suffix follows the same query-conditioned construction used in the main experiments.
Tokens are aligned across sentence permutations by their sentence identity and within-sentence offset.
Thus, the same content token can be compared across different queries and sentence positions.

\paragraph{Variance decomposition.}
Let $A[i,q,\pi]$ denote the attention assigned to token identity \(i\) 
under query \(q\) and sentence order \(\pi\).
We apply a three-factor ANOVA with token identity \(I\), query \(Q\), and sentence order \(P\).
The total sum of squares is partitioned into the corresponding main effects and interactions.
We group the ANOVA terms into three components:
$SS_{\mathrm{token}}=SS_I, SS_{\mathrm{position}}=SS_P + SS_{IP},$
and
\begin{equation}
    SS_{\mathrm{query}}
    =
    SS_Q + SS_{IQ} + SS_{QP} + SS_{IQP}.
\end{equation}
For each component \(X\), we report its fraction of the total variation,
\begin{equation}
    f_X
    =
    \frac{SS_X}{SS_{\mathrm{total}}}.
\end{equation}
These quantities measure shares of attention variance across tokens and experimental conditions.
They do not measure attention magnitude or downstream importance.
The first context position is excluded before decomposition.
This position receives disproportionately large attention and can otherwise dominate the variance estimate.
The decomposition is performed separately for each attention head.
We then average the resulting fractions over heads and contexts to obtain layer-level statistics.
In addition to ANOVA on the original attention values, 
we repeat the analysis on $ \log(A+\epsilon), \qquad \epsilon=10^{-12}.$
The log-space analysis tests whether the conclusions remain stable when relative, rather than absolute, differences in attention are emphasized.

\begin{figure}[t]
    \centering
    \subcaptionbox{Additive, 0.5B}{
        \includegraphics[width=0.47\columnwidth]{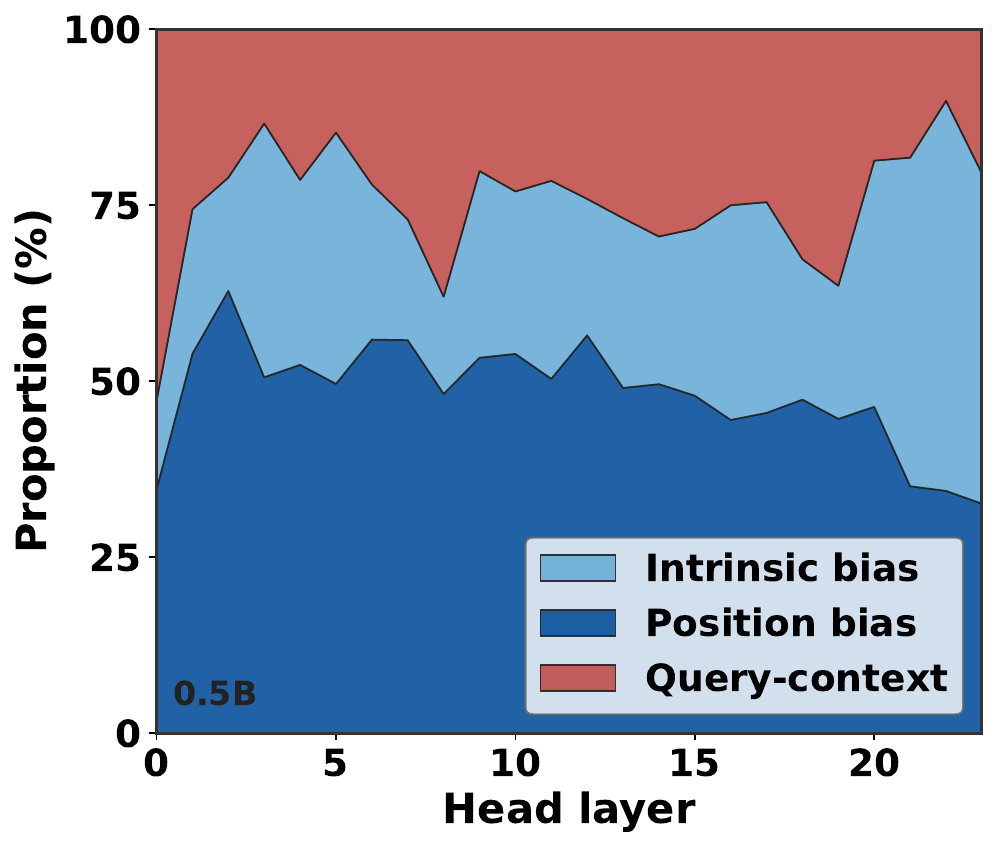}
    }
    \hfill
    \subcaptionbox{Additive, 7B}{
        \includegraphics[width=0.47\columnwidth]{asset/per_head_layer_stack_7B.pdf}
    }

    \subcaptionbox{Log-space, 0.5B}{
        \includegraphics[width=0.47\columnwidth]{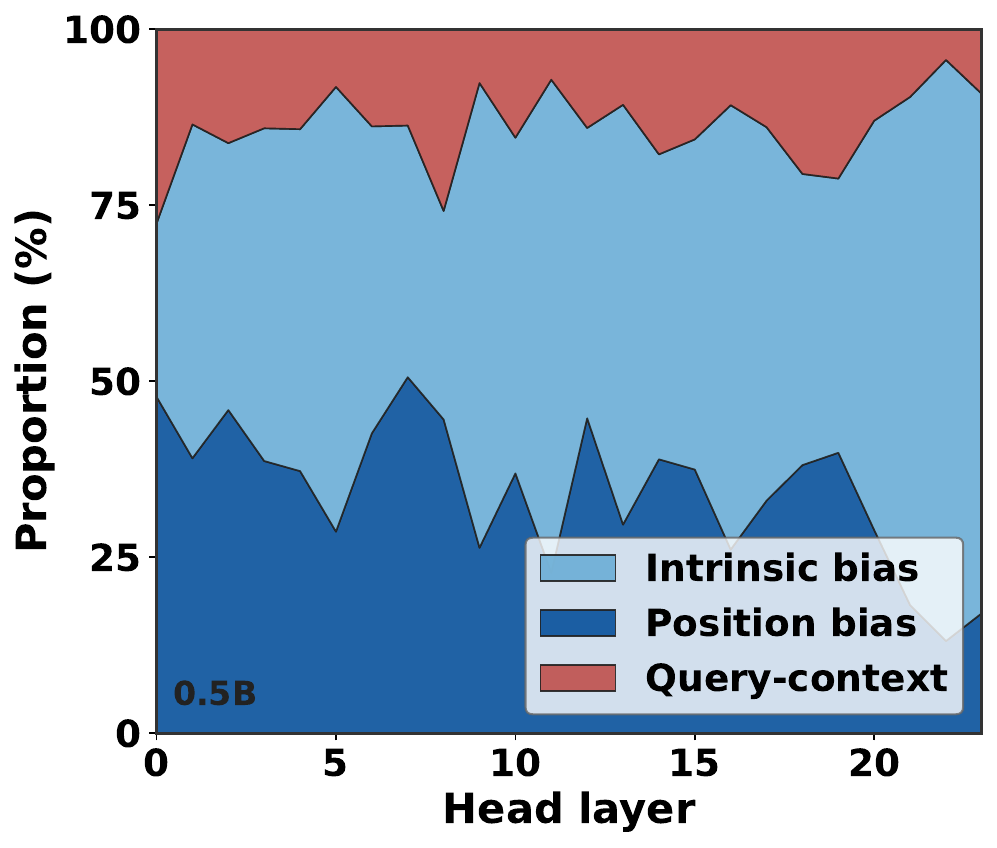}
    }
    \hfill
    \subcaptionbox{Log-space, 7B}{
        \includegraphics[width=0.47\columnwidth]{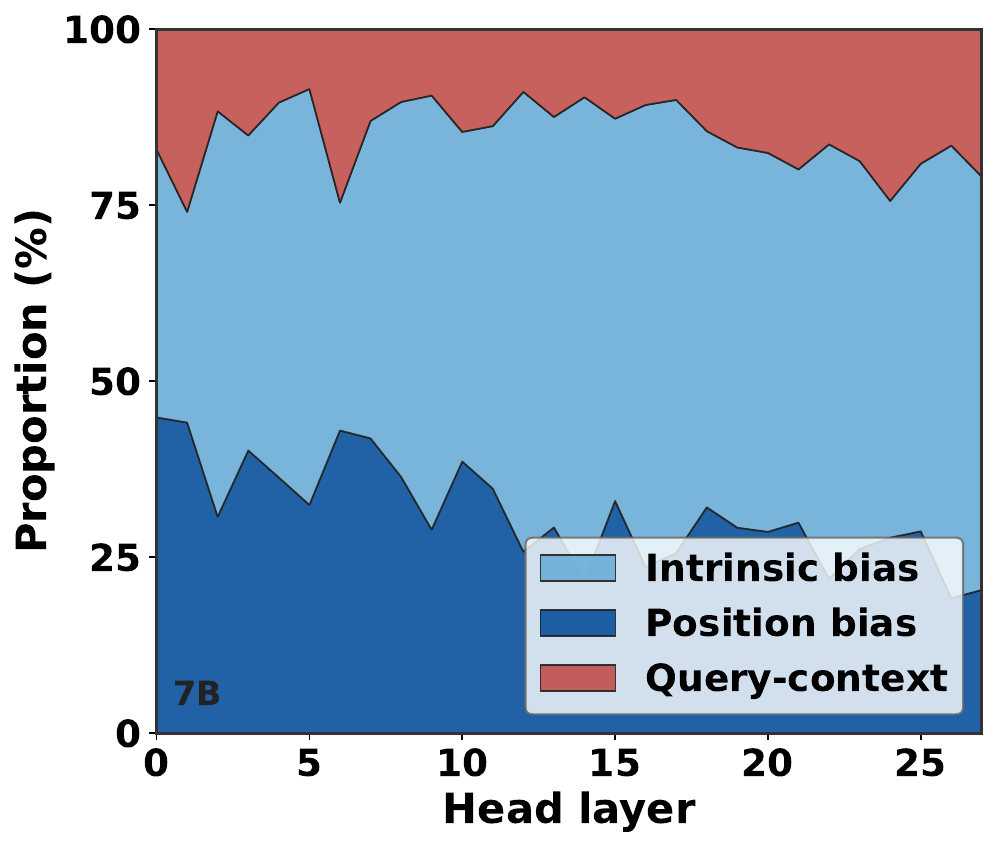}
    }
    \caption{
        Factorial decomposition of suffix-to-context attention.
        Results are computed independently for each attention head and averaged within each layer.
        The first context position is excluded.
        Position-related variation is largest under the additive decomposition, whereas token-identity variation is largest in log space.
        Query-dependent variation remains smaller than the other two components for both models.
    }
    \label{fig:factorial_decomposition}
\end{figure}

\paragraph{Results.}
Figure~\ref{fig:factorial_decomposition} reports the layer-wise decomposition after excluding the first context position.

Under the additive decomposition, 
position and sentence order account for the largest share of variation:
48.1\% for Qwen2.5-0.5B-Instruct and 57.7\% for Qwen2.5-7B-Instruct.
In log space, token identity becomes the largest component, accounting for 51.5\% and 53.6\%, respectively.
The query-dependent component remains between 14.1\% and 24.8\% across both models and analysis scales.

These results show that most variation in raw attention is associated with token identity or context position rather than the query alone.
This observation supports the use of a query-independent reference when calibrating query-conditioned attention.

\paragraph{Interpretation and limitations.}
The decomposition depends on the scale used to measure attention variation.
The additive analysis emphasizes absolute changes and is more sensitive to large attention values.
The log-space analysis emphasizes relative changes and produces a larger token-identity component.
We therefore use the two analyses as complementary views rather than treating either decomposition as a unique explanation of attention.

Sentence permutation controls sentence-level position but preserves the position of a token within its sentence.
Consequently, the token-identity component can also contain stable within-sentence positional effects.
It should therefore not be interpreted as a purely semantic component.

\paragraph{Position--context interaction and the negative query.}
Sentence reordering also changes the preceding context, so the position-related
ANOVA group combines position, content--position interaction, and changes in
contextual representations. A fixed-position context-replacement probe
summarized in our author response attributed approximately 20\% of the raw
position-associated variation to context sensitivity. Its underlying outputs
and complete protocol are not available in the present archive, however, so
this figure should be treated as preliminary rather than an independent
reproducible estimate.

The negative-query profile is an operational reference, not a direct
measurement of the ANOVA components. CAD subtracts this profile to reduce
attention shared with the positive query; it does not separately recover the
position and intrinsic components. Shared attention can also contain useful
evidence, and the negative query can induce content-specific attention. Thus,
neither the variance decomposition nor subtraction guarantees preservation of
all task-relevant information. The operator and prompt comparisons in RQ2
evaluate the practical ranking choice, rather than establishing causal factor
recovery.

Finally, the reported variance fractions are distinct from the query-invariance statistic used elsewhere in the paper.
Query invariance measures how attention changes when only the query is replaced.
The factorial analysis jointly considers token identity, sentence order, query, and their interactions.

\subsection{Compression Failure Mode Analysis}
\label{app:failure_mode_analysis}

We use the same 2{,}500 samples, retention rate \(r=0.3\), and model
configuration as in the positional diagnostic.
The analysis compares Attn, Attn-QA, and token-level Contrast and assigns every sample to one
of four mutually exclusive outcome categories.

Let \(v\) denote the gold value, \(\hat{y}\) the generated answer, and
\(\mathrm{mask}\in\{0,1\}^{|C|}\) the token-retention indicator for the
original context \(C\).
For the tokenized gold value, define
\begin{equation}
    s_v
    =
    \sum_{j\in\mathrm{tok}(v)}
    \mathrm{mask}_j,
\end{equation}
where \(|v|\) denotes the number of tokens occupied by the gold value.
We then define the four outcomes as
\begin{equation}
    \mathrm{Outcome}=
    \begin{cases}
    \mathrm{Correct},
        & v\subseteq\hat{y},\\
    \mathrm{Missing},
        & v\not\subseteq\hat{y}\ \mathrm{and}\ s_v=0,\\
    \mathrm{Truncated},
        & v\not\subseteq\hat{y}\ \mathrm{and}\ 0<s_v<|v|,\\
    \mathrm{Extra},
        & v\not\subseteq\hat{y}\ \mathrm{and}\ s_v=|v|.
    \end{cases}
\end{equation}

Missing therefore indicates 
that the target evidence is completely removed during compression, 
whereas Truncated indicates that the compressor identifies part of the target 
but fails to preserve the complete token sequence.
Extra contains cases in which the target survives compression intact but the
reader still produces an incorrect answer.
Percentages sum to 100\% up to rounding.
The Correct proportion agrees with the EM reported in the positional
diagnostic up to reporting precision.

The decomposition reveals two distinct failure mechanisms.
Query-independent attention fails primarily by removing the target altogether.
Query conditioning largely resolves this localization failure:
Missing decreases from 92.4\% under Attn to 3.2\% under Attn-QA.
However, the dominant residual error becomes Truncated, which reaches 78.6\%.
Thus, query-conditioned attention often identifies a highly relevant token
within the target entry without preserving the complete local evidence around it.
Contrast further reduces Missing errors to 0.0\% and Truncated errors to 9.0\%.
The remaining truncation motivates the span-level compensation used by DAPC.

\subsection{Anchor2Span Boundary and Phrase-Integrity Details}
\label{app:anchor2span_details}

The DenseNeedle entry-aligned diagnostic uses known record boundaries.
For natural-language LongBench inputs, no such boundaries are available.
We therefore use two complementary analyses: phrase-boundary alignment tests
whether high-scoring anchors coincide with independently extracted phrase
terminals, and phrase-integrity evaluation measures whether span-level
selection preserves complete local units under the same token scores and budget.

\paragraph{Phrase extraction with spaCy.}
We extract candidate phrases from the original text with spaCy.
The phrase set contains three types of multi-token units:
named entities with at least two spaCy tokens, compound-noun nuclei obtained
from connected components of \texttt{compound} dependencies that include a noun
or proper noun, and maximal numeric expressions containing at least two numeric
tokens.
Overlapping character spans are merged into disjoint phrases.
The resulting character spans are mapped to Qwen tokenizer positions using
the tokenizer offsets of the original context tokens.
This procedure gives reference phrase terminals for the anchor-alignment
analysis and phrase token spans for the integrity metrics.

\paragraph{Anchor-boundary alignment.}
For the anchor-hypothesis diagnostic in the main paper, we compute
query-conditioned attention scores and select the top 20\% scoring tokens as
candidate anchors under a 2{,}000-token budget.
An anchor is counted as phrase-boundary aligned if its token position matches
the final token of one extracted phrase.
The analysis covers 800 examples sampled from the 16 LongBench tasks.
This local metric measures alignment with phrase terminals; without a
matched base rate it does not establish enrichment or imply that every
selected anchor is a syntactic constituent boundary.

\paragraph{Additional anchor controls reported in the author response.}
The main-text alignment analysis uses Attn-QA scores and does not alone compare
against a boundary base rate. Our author response reported an additional
comparison at anchor ratio 0.2 for CAD, Attn-QA, and random anchors. The
reported percentages were:
\begin{center}
\begin{tabular}{lrrr}
\toprule
Anchor category & Attn-QA & CAD & Random \\
\midrule
Noun right boundary & 17.6 & 34.1 & 26.7 \\
Punctuation & 41.3 & 11.3 & 23.9 \\
\bottomrule
\end{tabular}
\end{center}
The response describes six LongBench QA tasks with Qwen2.5-7B and a
2,000-token budget. The original per-example outputs and full definitions of
the category denominators and random sampling are not available in the present
archive. These response-level summaries are therefore preliminary and should
not be interpreted as a reproducible estimate of the main-text phrase-boundary
metric. Punctuation and model special tokens are distinct categories; the
response does not report the proportion of special tokens.

\paragraph{Span-length and boundary-placement controls.}
The same response reported gains of 0.01, 1.24, 1.20, and 0.17 for fixed
widths of 2, 4, 8, and 16 tokens, respectively, and 4.17 for Anchor2Span.
For shifts of $-3,-2,-1,+1,+2,+3$ tokens from the original anchors, it reported
relative F1 changes of $-2.9,-2.5,+2.2,-7.1,-4.9,-11.9$\%, respectively.
These summaries were reported for the same six-task setting; the response
does not specify enough detail to reconstruct the fixed-width score baseline,
aggregation, or boundary-shift procedure, and the original predictions have
not been located. The numbers are therefore preliminary; the positive $-1$
shift also shows that the unshifted boundary is not uniformly optimal.

A separate archived diagnostic used 30 HotpotQA examples, a 40\% retention
budget, and fixed-width spans with shared contrastive scores. It measured
subword and number integrity, not downstream F1, and is not the experiment
summarized above. For width 32, shifting the fixed grid by 0, 4, 8, and 16
tokens gave subword integrity of 38.7, 38.6, 38.7, and 38.5\%, respectively.
This narrow fixed-grid test does not establish that shifting score-derived
anchors has no effect on downstream performance.

\paragraph{Phrase-integrity metrics.}
Phrase integrity is computed only over phrases that are touched by a retained
token.
For a phrase span \(u=(s,e)\) and retained-token set \(R\), the phrase is
touched if \(R\cap [s,e)\neq\emptyset\) and complete if
\([s,e)\subseteq R\).
The reported integrity is therefore
\begin{equation}
    \mathrm{PhraseInt}
    =
    \frac{
        \#\{u:\,[s_u,e_u)\subseteq R\}
    }{
        \#\{u:\,R\cap [s_u,e_u)\neq\emptyset\}
    }.
\end{equation}
The same touched-completion definition is used for word-level and numeric
units, reported as WordInt and NumInt.
These quantities measure local completeness after a method has touched a unit;
they should not be read as recall over all phrases in the document.

\paragraph{Span-construction variants.}
All span-construction variants reuse the same contrastive token scores.
Token-level selection keeps the top-scoring tokens independently.
Space2Span forms spans at whitespace-delimited word boundaries.
Punct2Span forms spans using punctuation and newline boundaries.
Anchor2Span instead takes high-scoring tokens as score-induced anchors,
constructs right-anchored candidate spans ending at those anchors, scores each
span from the scores inside the span, and selects complete spans under the same
budget with a token-level fallback for unused budget.
The region to the right of the last selected anchor is not treated as an
additional candidate span, since selected tokens serve as right boundaries.
The comparison therefore isolates extraction granularity from the scoring
function itself.

\subsection{Negative Query and Prompt-Variant Details}
\label{app:negative_query_details}

Contrast attention uses two suffixes over the same prefetched context.
The default positive suffix is
\texttt{Pay more attention to key information about: \{query\}},
where \(\{query\}\) is the task query.
The default negative suffix is
\texttt{Pay attention to redundant information.}
The negative suffix is deliberately short and semantically weak: it is intended
to induce the shared background attention profile while avoiding affinity to a
specific evidence region.

\paragraph{Positive--negative prompt grid.}
The prompt-grid experiment varies both suffixes while keeping the same scoring
operator, \(\alpha\), chunk size, budget, and reader model.
The grid compares several positive templates of decreasing explicitness with
negative templates ranging from informative redundant-information prompts to a
degenerate bare-period control.
The purpose is not to tune a task-specific prompt, but to test whether the
contrast mechanism depends on a narrow wording choice.
The results in Figure~\ref{fig:negq_validate}(a) show that non-degenerate
negative prompts occupy a relatively narrow performance band, whereas the
bare-period control is consistently weaker because it does not provide a useful
background attention signal.

\paragraph{Negative-prompt variant pool.}
We further construct 32 negative-prompt variants.
Twenty variants are paraphrases of the default redundant-information prompt,
for example prompts targeting unimportant, irrelevant, filler, or peripheral
content.
The remaining variants vary length, ranging from minimal prompts such as
\texttt{Filler.} or \texttt{Note filler.} to longer descriptive prompts of more
than 20 tokens.
On the DenseNeedle variant-sensitivity diagnostic with
Qwen2.5-0.5B-Instruct, 100 contexts, target length 600, and \(\alpha=1.0\),
all paraphrase and short variants retain at least one answer token in nearly
all cases, while complete answer-span retention is more sensitive to length.
Long descriptive negatives degrade because they introduce additional
content-specific concentration rather than a compact background profile.

\paragraph{Length sweep.}
The length-sensitivity experiment extends the variant pool with ultra-short
negative suffixes and a no-suffix self-attention control.
For each variant, we measure the negative attention mass assigned to the head,
middle, and tail of the context and evaluate whether the answer span remains
fully retained after applying the contrast score.
Figure~\ref{fig:negq_validate}(b) summarizes this sweep.
The main conclusion is that length matching between \(q^+\) and \(q^-\) is not
required; a short, weak negative suffix is sufficient, whereas overly long
negative prompts gradually reduce complete evidence retention.

\subsection{Additional Extended Results}
\label{app:additional_extended_results}

\paragraph{Cross-backbone generalization.}
\label{app:cross_backbone}

To examine whether the observed improvements depend on this specific backbone, 
we repeat the six LongBench QA evaluations with
Llama-3.1-8B-Instruct and Qwen3.5-35B-A3B under the same 2{,}000-token budget.
For each backbone, 
the table uses an incremental construction:
Attn-QA provides query-conditioned attention,
+Contrast introduces contrastive debiasing,
and +Anchor2Span adds span-level compensation.

\begin{table}[t]
    \centering
    \scriptsize
    \setlength{\tabcolsep}{3pt}
    \begin{tabular}{lccccccc}
    \toprule
    \multirow{2}{*}{Method}
        & \multicolumn{3}{c}{Single-Document QA}
        & \multicolumn{3}{c}{Multi-Document QA}
        & \multirow{2}{*}{Avg} \\
    \cmidrule(lr){2-4}
    \cmidrule(lr){5-7}
        & Nar.QA & Qasper & MF-en
        & Hot.QA & 2Wi.QA & Musi. & \\
    \midrule
    \multicolumn{8}{c}{Llama-3.1-8B-Instruct} \\
    \midrule
    Original Prompt
        & 26.01 & 45.02 & 58.01
        & 58.21 & 48.46 & 32.51 & 44.70 \\
    \midrule
    Attn-QA
        & 22.58 & 36.62 & 49.00
        & 54.35 & 44.36 & 27.74 & 39.10 \\
    \rowcolor{lighterblue}
    \quad +Contrast
        & 23.57 & 37.21 & 49.30
        & 55.74 & 44.85 & 29.42 & 40.02 \\
    \rowcolor{lightblue}
    \quad +Anchor2Span
        & \textbf{24.24} & \textbf{41.76} & \textbf{56.18}
        & \textbf{58.36} & \textbf{50.86} & \textbf{34.35} & \textbf{44.29} \\
    \midrule

    \multicolumn{8}{c}{Qwen3.5-35B-A3B} \\
    \midrule
    Original Prompt
        & 26.05 & 50.21 & 53.14
        & 65.48 & 65.35 & 44.63 & 50.81 \\
    \midrule
    Attn-QA
        & 23.47 & 43.10 & 48.48
        & 60.16 & 54.98 & 39.43 & 44.94 \\
    \rowcolor{lighterblue}
    \quad +Contrast
        & 24.14 & 44.47 & 50.34
        & 63.30 & 55.81 & 43.53 & 46.14 \\
    \rowcolor{lightblue}
    \quad +Anchor2Span
        & \textbf{27.26} & \textbf{46.27} & \textbf{53.11}
        & \textbf{60.55} & \textbf{55.96} & \textbf{41.10} & \textbf{46.48} \\
    \bottomrule
    \end{tabular}
    \caption{
        Extended LongBench QA results across model backbones under a 2{,}000-token budget.
        Original Prompt denotes evaluation without compression.
        The remaining rows form the incremental sequence
        Attn-QA \(\rightarrow\) +Contrast \(\rightarrow\) +Anchor2Span.
        The complete DAPC configuration obtains the highest compressed-context
        average for both additional backbones.
    }
    \label{tab:extended_models}
\end{table}

This incremental view maps to the leave-one-out ablation in Table~\ref{tab:main_table}: + Contrast corresponds to DAPC w/o A2S (CAD alone), and + Anchor2Span corresponds to the full DAPC (CAD with Anchor2Span); the DAPC w/o CAD variant (Anchor2Span alone) is omitted here.

Table~\ref{tab:extended_models} provides three main observations.

Firstly, the improvement from contrastive debiasing transfers across both additional backbones.
Relative to Attn-QA, introducing Contrast increases the average QA score from
39.10 to 40.02 on Llama-3.1-8B-Instruct and from 44.94 to 46.14 on Qwen3.5-35B-A3B.
The gains therefore do not appear to depend exclusively on the attention
distribution of Qwen2.5-7B-Instruct.

Secondly, Anchor2Span remains beneficial at the aggregate level.
It further increases the average score from 40.02 to 44.29 on
Llama-3.1-8B-Instruct and from 46.14 to 46.48 on
Qwen3.5-35B-A3B.
The effect is particularly consistent for Llama-3.1-8B-Instruct, where
Anchor2Span improves all six QA tasks.
For Qwen3.5-35B-A3B, the effect is task-dependent:
span-level selection improves NarrativeQA, Qasper, MultiFieldQA-en, and
2WikiMultihopQA, while token-level Contrast remains stronger on HotpotQA and
MuSiQue.
This variation indicates that Anchor2Span provides an overall structural
benefit without guaranteeing improvement on every individual task.

Thirdly, the compressed performance remains close to the uncompressed reference
for Llama-3.1-8B-Instruct.
The complete DAPC configuration obtains an average score of 44.29 compared
with 44.70 for the original prompt, retaining approximately 99.1\% of the
uncompressed score.
For Qwen3.5-35B-A3B, the corresponding scores are 46.48 and 50.81,
respectively.
Although the remaining gap is larger for this backbone, DAPC still provides
the strongest compressed-context average among the evaluated configurations.
Notably, compressed-context performance can occasionally exceed the
uncompressed reference on individual tasks, as observed on NarrativeQA for
Qwen3.5-35B-A3B; therefore, the original-prompt result is treated as an
uncompressed reference rather than a strict performance upper bound.

\paragraph{Performance on LongBench-E.}

To examine whether the effectiveness of DAPC depends on input length, 
we further report LongBench-E results.
LongBench-E groups evaluation examples into three context-length ranges,
\(0\)--\(4\mathrm{K}\), \(4\)--\(8\mathrm{K}\), and \(8\mathrm{K}+\),
allowing the effect of compression to be compared under progressively longer
contexts while retaining the same 2{,}000-token output budget.

\begin{table}[t]
    \centering
    \setlength{\tabcolsep}{3pt}
    \footnotesize
    \begin{tabular}{lcccccc}
    \toprule
    \multirow{1}[1]{*}{Method}
        & \multicolumn{3}{c}{Single-Document QA}
        & \multicolumn{3}{c}{Multi-Document QA} \\
    \cmidrule{2-7}
        & 0--4K & 4--8K & 8K+  & 0--4K & 4--8K & 8K+ \\
    \midrule
    Original Prompt
        & 52.72 & 41.38 & 41.33 & 56.40 & 52.38 & 44.20 \\
    Zero-Shot
        & 11.32 & 11.94 & 12.07 & 37.75 & 25.88 & 23.44 \\
    \midrule
    Attn
        & 38.42 & 28.66 & 21.76 & 46.25 & 35.48 & 32.92 \\
    PPL
        & 33.12 & 20.74 & 20.54 & 36.28 & 27.90 & 27.28 \\
    DAC
        & 36.40 & 28.58 & 23.52 & 42.96 & 36.68 & 27.56 \\
    EHPC
        & 35.01 & 21.39 & 21.58 & 40.65 & 27.86 & 26.24 \\
    KVzip-PC
        & 37.48 & 22.12 & 26.41 & 44.58 & 29.35 & 26.96 \\
    LLMLingua
        & 23.29 & 14.29 & 15.60 & 37.15 & 23.34 & 20.64 \\
    LLMLingua-2
        & 43.52 & 29.00 & 31.16 & 45.66 & 39.60 & 34.75 \\
    LongLLMLingua
        & 29.01 & 21.10 & 18.27 & 43.30 & 27.58 & 25.04 \\
    LRP-QA
        & 33.94 & 26.96 & 21.96 & 42.76 & 33.32 & 34.84 \\
    \rowcolor{lightblue}
    DAPC
        & \textbf{44.72} & \textbf{33.80} & \textbf{32.68}
        & \textbf{47.03} & \textbf{49.80} & \textbf{42.78} \\
    \bottomrule
    \end{tabular}
    \caption{
        LongBench-E results grouped by context length under a
        2{,}000-token budget using Qwen2.5-7B-Instruct.
        DAPC obtains the highest compressed-context score in every
        single-document and multi-document length bin.
    }
    \label{tab:longbench-e}
\end{table}

As shown in Table~\ref{tab:longbench-e}, 
DAPC ranks first among the evaluated compression methods in all six length--task combinations.
The improvement is particularly pronounced for multi-document QA in the
\(4\)--\(8\mathrm{K}\) and \(8\mathrm{K}+\) regimes, 
where DAPC achieves 49.80 and 42.78, respectively.
For single-document QA, the advantage is also consistent across all three length ranges, 
although the margin over the strongest baseline is smaller in the longest-context bin.

These results therefore support a more conservative conclusion than a
monotonic length-scaling claim:
DAPC remains robust as the context becomes longer and does not exhibit the
sharp degradation observed for several token-level baselines.
This behavior is consistent with the motivation in
Section~\ref{sec:observation}, where position-dependent attention and local
fragmentation become increasingly consequential when a fixed compression
budget must select evidence from a larger candidate context.

\subsection{End-to-End Efficiency Estimates}
\label{app:e2e_efficiency}

The relative compressor cost in the main paper does not include the reader's
prefill and decoding costs. We therefore consider an end-to-end estimate for
an A100-80GB GPU using vLLM, a 20\% context retention rate, and a compressor
chunk batch size of 32. The estimate includes compression, reader prefill,
and decoding, and compares DAPC with uncompressed full-context inference.
For 256K input tokens and 1K output tokens, estimated time to first token
(TTFT) is 103.3 s for full-context inference and 29.8 s with DAPC; estimated
end-to-end latency is 123.2 s and 42.7 s, respectively. The compressor's
measured peak allocated GPU memory is 20.3 GiB. This memory figure is for
the compressor only, not the peak memory of the complete pipeline.

\begin{table}[!h]
\centering
\begin{tabular}{lccc}
\toprule
Input tokens & \multicolumn{3}{c}{Output tokens} \\
 & 1K & 2K & 4K \\
\midrule
256K & $2.9\times$ & $2.6\times$ & $2.2\times$ \\
512K & $5.0\times$ & $4.5\times$ & $3.9\times$ \\
1M   & $8.3\times$ & $7.8\times$ & $7.0\times$ \\
\bottomrule
\end{tabular}
\caption{Estimated end-to-end speedup of DAPC relative to full-context
inference at a 20\% retention rate. Estimates include compression and depend on
input and output length.}
\label{tab:e2e_efficiency}
\end{table}

Table~\ref{tab:e2e_efficiency} summarizes the estimated speedups across input
and output lengths. These are model-based estimates rather than measurements
of each complete end-to-end run; separate compression and reader-prefill
measurements were not reported. The fitting coefficients, model pairing, and
measurement protocol require further verification before these estimates can
be independently reproduced. The results do not establish the amortized cost
of recompressing a context for multiple queries.

\section{Related Works and Theory Analysis}
\label{app:related-evidence}

This appendix organizes prior evidence for the attention patterns used in our
diagnosis.
The goal is not to prove a complete mechanism, but to state what the literature
supports, what remains uncertain, and how these observations motivate DAPC.

\subsection{Evidence Map}
\label{app:h1}

Tables~\ref{tab:position_related_work}--\ref{tab:granularity_related_work} survey prior evidence along three attention-pattern families that matter for DAPC---positional and shared components, structural and vertical patterns, and the link to compression granularity---with each entry stating a core finding and its role in our design.

\begin{table}[t]
    \centering
    \scriptsize
    \setlength{\tabcolsep}{3pt}
    \renewcommand{\arraystretch}{1.12}
    \begin{tabularx}{\columnwidth}{p{0.23\columnwidth}p{0.31\columnwidth}X}
    \toprule
    Topic & Core finding in prior work & Role in DAPC \\
    \midrule
    Attention sink
    & Initial tokens receive large attention mass independent of semantic content; a few initial KV pairs can stabilize streaming generation~\citep{supp:StreamingLLM,supp:AttentionSink}.
    & Supports treating part of raw attention as background score inflation rather than task evidence. \\
    Positional utilization
    & Long-context use is often U-shaped: early and late regions are favored over the middle even when relevance is controlled~\citep{supp:Found-in-the-middle}.
    & Matches the DenseNeedle positional failure curve and motivates debiasing before token selection. \\
    Distance and recency priors
    & Position encodings introduce distance-dependent attention structure; ALiBi adds explicit linear bias, while RoPE entangles relative position in query--key products~\citep{supp:ALiBi,supp:RoPE}.
    & Explains why raw query attention can remain position-sensitive even when the query is appended. \\
    Attention stability
    & Some attention mass reflects stable model and format preferences rather than the current query~\citep{supp:AttentionSink,supp:Found-in-the-middle}.
    & Justifies using a semantically weak negative suffix as an approximate background reference. \\
    \bottomrule
    \end{tabularx}
    \caption{
        Prior evidence for positional and shared attention components.
    }
    \label{tab:position_related_work}
\end{table}

\begin{table}[t]
    \centering
    \scriptsize
    \setlength{\tabcolsep}{3pt}
    \renewcommand{\arraystretch}{1.12}
    \begin{tabularx}{\columnwidth}{p{0.23\columnwidth}p{0.31\columnwidth}X}
    \toprule
    Topic & Core finding in prior work & Role in DAPC \\
    \midrule
    Head specialization
    & Attention heads specialize into local, delimiter, positional, syntactic, and rare-token functions; many heads are not interchangeable~\citep{supp:BertLookAt,supp:SpecializedHeads,supp:BertDarkSecrets}.
    & Raw head averaging can mix heterogeneous signals and amplify non-evidence anchors. \\
    Delimiter and punctuation heads
    & Several analyses report heads that attend to punctuation, separators, or boundary-like tokens~\citep{supp:BertLookAt,supp:AttentionStructureLM,supp:BertDarkSecrets}.
    & Supports the weaker claim that high-attention anchors are often near textual boundaries. \\
    Outlier and massive activations
    & Outlier dimensions and massive activations can induce vertical attention concentrated on a small number of tokens~\citep{supp:OutlierDimensions,supp:MassiveActivations,supp:SinkCompressionValley}.
    & Provides an alternative source of vertical stripes beyond semantic evidence aggregation. \\
    Syntax and hierarchy
    & Some heads align with specific syntactic relations, but no single head recovers a full parse tree and attention is not a complete explanation~\citep{supp:HeadsSyntax,supp:BertPipeline,supp:AttentionNotExplanation,supp:AttentionFlow}.
    & Prevents overclaiming: Anchor2Span uses anchors as approximate local cues, not as gold syntax. \\
    \bottomrule
    \end{tabularx}
    \caption{
        Prior evidence for structural and vertical attention patterns.
    }
    \label{tab:vertical_related_work}
\end{table}

\begin{table}[t]
    \centering
    \scriptsize
    \setlength{\tabcolsep}{3pt}
    \renewcommand{\arraystretch}{1.12}
    \begin{tabularx}{\columnwidth}{p{0.23\columnwidth}p{0.31\columnwidth}X}
    \toprule
    Topic & Core finding in prior work & Role in DAPC \\
    \midrule
    Extractive granularity
    & Sentence- and parse-aware compressors avoid some incoherence caused by independent token pruning~\citep{supp:PartPrompt,supp:CPC}.
    & Motivates moving from isolated tokens to local spans after scoring. \\
    Terminal representation
    & In causal models, later positions in a unit can encode more of the preceding unit; decoder-only embedding methods often use the final token representation~\citep{supp:LLMTextEmbeddings}.
    & Makes phrase terminals plausible, but not guaranteed, anchor locations. \\
    Punctuation as local summary
    & Punctuation can carry preceding-clause information in some models, but the effect is backbone-dependent~\citep{supp:PunctuationPredicates}.
    & Supports a probabilistic boundary cue, while arguing against hard-coded punctuation rules. \\
    Methodological caution
    & Attention weights can diverge from causal importance, and layer-wise attention flow is affected by residual mixing~\citep{supp:AttentionNotExplanation,supp:AttentionFlow}.
    & We validate the hypothesis empirically and use conservative claims. \\
    \bottomrule
    \end{tabularx}
    \caption{
        Prior evidence connecting attention patterns to compression granularity.
    }
    \label{tab:granularity_related_work}
\end{table}

\subsection{Shared Bias Rather Than Exact Query Independence}
\label{app:h2}

The literature supports a shared-component view, not a strict
query-independence theorem.
The sink and many delimiter patterns are largely format- or
architecture-driven, while recency and primacy are also affected by suffix
length and prompt format.
Moreover, under RoPE or absolute position embeddings, position and content are
entangled inside contextualized query--key compatibility; only in special
relative-bias architectures is a clean additive positional term exact.
Thus our working assumption is deliberately weaker:
a substantial part of positional and structural score inflation is shared across
structurally similar suffix queries.
Contrast attention uses \(q^{-}\) to estimate this shared component and reduces
tokens whose high attention persists even without task-specific information.

\subsection{Discussion of Vertical Patterns}
\label{app:h3}

\begin{figure}[t]
    \centering
    \includegraphics[width=1\columnwidth]{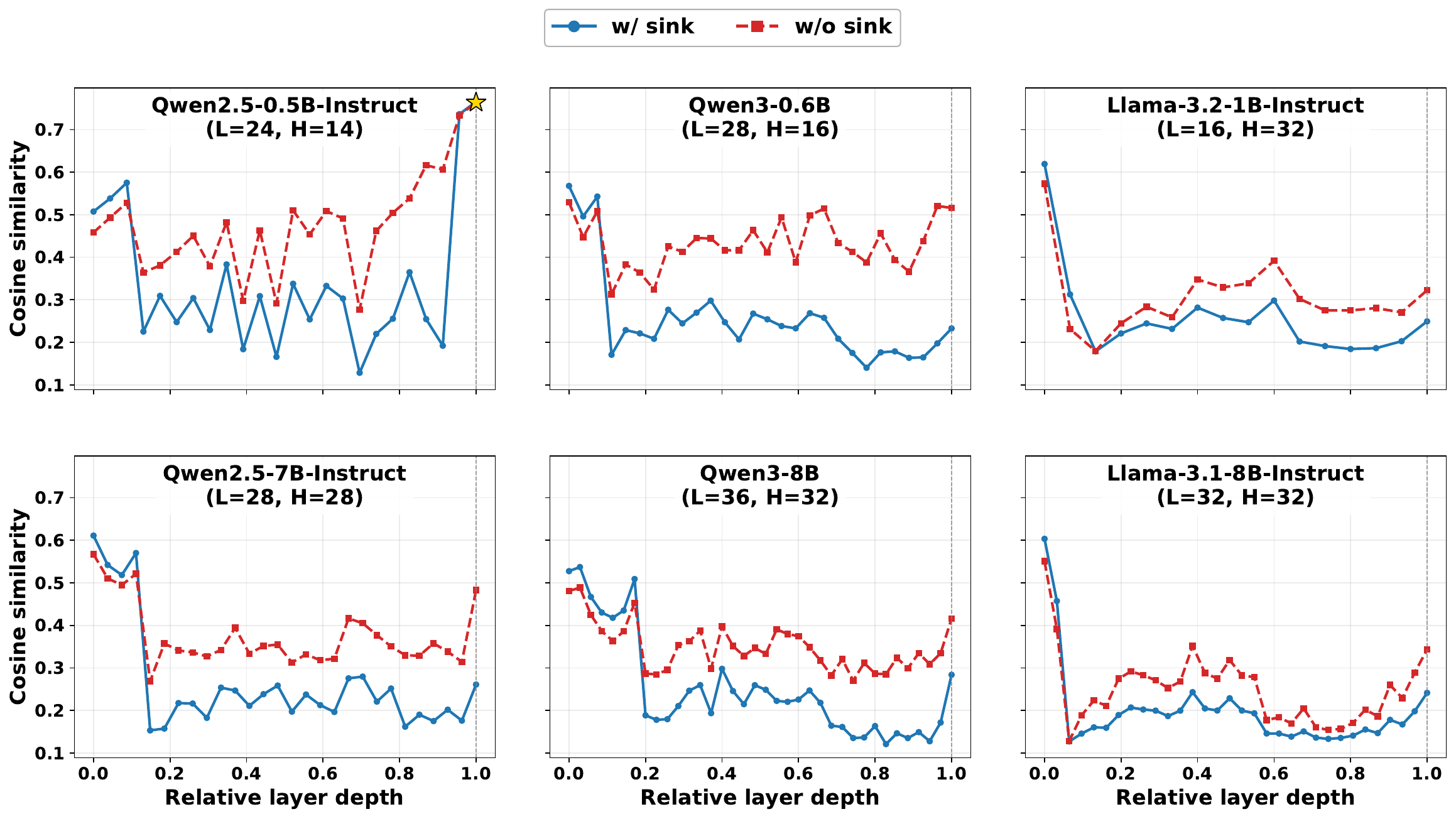}
    \caption{
        Location distribution of vertical-pattern-preferred heads.
        Most models show more vertical-pattern similarity near the shallow and
        final layers than in the middle layers; the final-layer rise is most
        pronounced for Qwen2.5-0.5B-Instruct.
    }
    \label{fig:vertical_location}
\end{figure}

\begin{figure*}[t]
    \centering
    \includegraphics[width=0.95\textwidth,height=0.72\textheight,keepaspectratio]{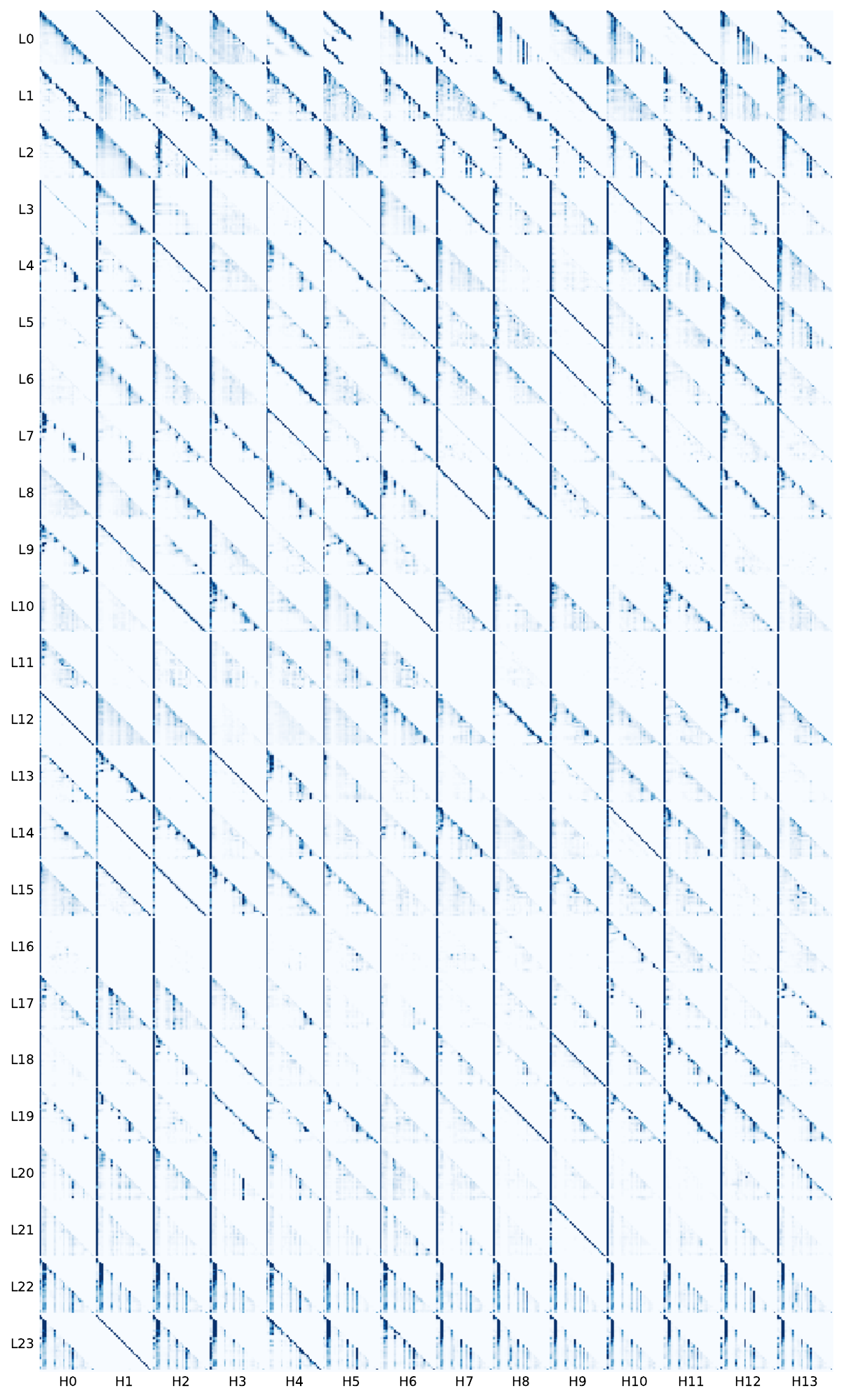}
    \caption{
        Overview of attention-head patterns in Qwen2.5-0.5B-Instruct.
        The full head map separates shallow local patterns, middle-layer mixed
        patterns, and late sparse vertical patterns.
    }
    \label{fig:attention_head_overview}
\end{figure*}

The fourth observation panel in Figure~\ref{fig:observation-analysis}(d)
illustrates a local-to-vertical relation: lower-layer local attention often
forms short triangular patterns around nearby tokens, while some heads show
vertical stripes where many positions attend to the same token.
Figures~\ref{fig:vertical_location} and~\ref{fig:attention_head_overview}
provide the broader head-level view used to interpret this phenomenon.

The complete head visualization suggests three broad groups: shallow local
heads, mixed middle-layer heads, and a small set of late sparse or vertical
heads.
The vertical-pattern similarity distribution is generally higher near both ends
of the network and lower in the middle, with only Qwen2.5-0.5B-Instruct showing
a strong final-layer increase.
This pattern cautions against a single causal story in which information
necessarily accumulates layer by layer into vertical stripes.
Because vertical patterns are already visible in early layers, they may also
reflect head-level preferences for boundary-like or high-frequency structural
tokens.

This interpretation is consistent with prior work on specialized delimiter
heads, punctuation heads, and outlier-driven vertical attention
(Table~\ref{tab:vertical_related_work}).
It also explains why our method does not require a hard mechanistic claim.
DAPC only relies on the operational observation that high contrastive scores can
concentrate on a few anchor-like tokens, and that token-level extraction can
then fragment the surrounding evidence phrase.
Anchor2Span therefore treats anchors as approximate locators of local units, not
as guaranteed phrase boundaries or proof of information convergence.

\subsection{Implications for DAPC}
\label{app:limits}

Appendix~C supports three design choices.
First, because positional and structural score inflation is partly shared across
suffix queries, Contrast Attention subtracts a weak negative-query profile
before ranking tokens.
Second, because vertical patterns can arise from head specialization or
structural-token preference rather than pure relevance, high-attention tokens
should not be selected in isolation.
Third, because the evidence for exact syntactic boundaries is partial,
Anchor2Span uses score-induced anchors and budgeted span selection instead of a
parser-dependent hard boundary rule.
These choices match the empirical observations in Section~\ref{sec:observation}:
debiasing addresses U-shaped positional failure, while span expansion addresses
phrase fragmentation around anchor-like tokens.

\section{Datasets}
\label{app:datasets}

\paragraph{Benchmark scope.}
Table~\ref{tab:datasets} summarizes the LongBench tasks used in our main evaluation. 
In addition to LongBench and InfiniteBench, 
we use DenseNeedle as a controlled synthetic benchmark 
for isolating the two attention-compression failure modes 
discussed in the Observation section.

\begin{table}[H]
    \centering
    \begin{tabular}{l l l l}
        \hline
        \textbf{Dataset} & \textbf{Avg. Tokens} & \textbf{Metric} & \textbf{Size} \\
        \hline
        \multicolumn{4}{l}{\textbf{Single-Document QA}} \\
            NarrativeQA      & 29,836 & F1        & 200 \\
            Qasper           & 5,025  & F1        & 200 \\
            MultiFieldQA-en  & 7,118  & F1        & 150 \\
        \hline
        \multicolumn{4}{l}{\textbf{Multi-Document QA}} \\
            HotpotQA         & 12,371 & F1        & 200 \\
            2WikiMultihopQA  & 7,474  & F1        & 200 \\
            MuSiQue          & 16,269 & F1        & 200 \\
        \hline
        \multicolumn{4}{l}{\textbf{Summarization}} \\
            GovReport       & 10,589  & Rouge-L  & 200 \\
            QMSum           & 13,885  & Rouge-L  & 200 \\
            MultiNews       & 2,653   & Rouge-L  & 200 \\
        \hline
        \multicolumn{4}{l}{\textbf{Few-shot Learning}} \\
            TREC            & 6,814   & Accuracy & 200 \\
            TriviaQA        & 11,441  & F1        & 200 \\
            SAMSum          & 9,029   & Rouge-L  & 200 \\
        \hline
        \multicolumn{4}{l}{\textbf{Code Completion}} \\
            LCC              & 1,235  & Edit Sim. & 500 \\
            RepoBench-P      & 4,206  & Edit Sim. & 500 \\
        \hline
        \multicolumn{4}{l}{\textbf{Synthetic Tasks}} \\
            PassageRetrieval-en & 9,289  & Accuracy & 200 \\
            PassageCount        & 11,141 & Accuracy & 200 \\
        \hline
    \end{tabular}
    \caption{
        Dataset statistics for LongBench tasks used in our evaluation.
        }
    \label{tab:datasets}
\end{table}

\subsection{LongBench Tasks}\label{app:toc-d2}

\paragraph{Single-Doc QA.} 
NarrativeQA~\cite{supp:narrativeqa} covers books and movie screenplays from Project Gutenberg. 
Qasper~\cite{supp:qasper} features abstractive, extractive, and yes/no questions over NLP publications. 
MultiFieldQA-en draws from legal documents, government reports, and academic publications.

\paragraph{Multi-Doc QA.} 
HotpotQA~\cite{supp:hotpotqa} contains 2-hop questions over Wikipedia paragraphs. 
2WikiMultihopQA~\cite{supp:2WikiMultihopQA} features up to 5-hop questions with manual templates. 
MuSiQue~\cite{supp:MuSiQue} has up to 4-hop questions with supplementary paragraphs outlining the reasoning path.
For LongBench, these datasets are adapted to the long-context setting by combining relevant evidence with additional distractor documents.

\paragraph{Summarization.} 
GovReport~\cite{supp:govreport} collects U.S. government reports with human-written summaries. 
QMSum~\cite{supp:qmsum} pairs annotated meeting summaries. 
MultiNews~\cite{supp:multinews} clusters 2--10 news articles with a human-written summary.

\paragraph{Few-Shot Learning.} 
LongBench converts several existing datasets into long-context few-shot tasks by prepending demonstrations sampled from their training data to each target instance.
TREC~\cite{supp:trec} is a fine-grained classification dataset. 
TriviaQA~\cite{supp:triviaqa} provides trivia QA pairs with reading-comprehension contexts. 
SAMSum~\cite{supp:samsum} is a messenger-style dialogue summarization dataset.

\paragraph{Code Completion.}
LCC~\cite{supp:longcoder} is adapted from the long-code completion benchmark introduced by LongCoder~\cite{supp:longcoder}.
Given the preceding content of a source file, the task requires predicting the next line of code and therefore tests whether a model can exploit dependencies appearing far earlier in the context.
RepoBench-P~\cite{supp:repobench} evaluates repository-level code completion, where information from other files is provided together with the local code context.
LongBench adopts the challenging cross-file setting, requiring the model to identify and use relevant repository-level dependencies for next-line prediction.

\paragraph{Synthetic Tasks.}
LongBench additionally introduces two synthetic tasks to isolate basic long-context retrieval and counting capabilities~\cite{supp:longbench}.
PassageRetrieval-en presents a collection of Wikipedia passages together with a summary of one target passage and asks the model to identify the passage corresponding to that summary.
PassageCount constructs long contexts by repeatedly sampling, duplicating, and shuffling Wikipedia passages, and requires the model to determine the number of distinct passages in the context.

\subsection{DenseNeedle Synthetic Benchmark}
\label{app:denseneedle}

DenseNeedle adapts the associative-recall structure of MQAR~\cite{supp:zoology} to a
prompt-compression setting. The original MQAR probe tests whether a model can
retrieve the value associated with a queried key from many key--value bindings.
DenseNeedle keeps this query--context structure, but replaces abstract integer
IDs with short text records. This makes the diagnostic closer to prompt
compression: methods must select from ordinary subword tokens while the
experimenter still controls the answer location and span boundary.

\paragraph{Construction and sample format.}
Each context contains a sequence of records with the same surface template,
\texttt{Entry i: key k maps\_to value v.}
For every sample, 
one key is queried and the corresponding value is the gold answer; 
all other records are dense distractors. 
Keys, values, and filler notes are randomly generated alphabetic or alphanumeric strings, which reduces
world-knowledge shortcuts while preserving realistic tokenization artifacts.
The format follows the MQAR-style separation between the query and the memory context:

\begin{quote}
\small
Query: What is the value for key \texttt{cbvh}?\\
Context: \\
    \texttt{Entry 001}: key \texttt{...} maps\_to value \texttt{...}. \\
    $\cdots$ \\
    \texttt{Entry 006}: key \texttt{cbvh} maps\_to value \texttt{wqam}. 
\end{quote}

We keep character offsets for both the full record and the value span. 
These offsets are not provided to compression methods. 
They are used only for controlled analysis, 
allowing us to distinguish whether a method locates the target record 
and whether it preserves the complete answer value after compression.

\paragraph{Metrics and failure modes.}
All DenseNeedle evaluations use exact match on the gold value. 
For the position analysis, we report accuracy by relative-position bins. 
For the structural-bias analysis, 
we additionally classify compressed outputs as Missing if the target value is absent, 
Truncated if only part of the target value is retained, 
and Correct if the complete target value is retained. 
This taxonomy separates two effects that would otherwise be conflated: 
locating the right record and preserving the full answer span. 
The same controlled setting is used in Figure~\ref{fig:negq_validate}(b) 
to study how negative-query length affects compression quality.

\section{Baseline Details}
\label{app:baselines}

\paragraph{Task prompts used as positive queries.}
For query-aware compression, the positive suffix is
\texttt{Pay more attention to key information about: \{query\}}.
Table~\ref{tab:task_query_prompts} lists the complete context-free task prompt
used as \(\{query\}\) for each LongBench dataset grouping.  The original
context is excluded during compression scoring; after compression, the
compressed context is combined with the original task prompt for reader
evaluation.

\begin{table*}[t]
    \centering
    \scriptsize
    \setlength{\tabcolsep}{4pt}
    \renewcommand{\arraystretch}{1.15}
    \begin{tabularx}{\textwidth}{p{0.18\textwidth}X}
    \toprule
    Dataset(s) & Complete task prompt inserted as \(\{query\}\) \\
    \midrule
    \multicolumn{2}{l}{\textbf{Single-Document QA}} \\
    NarrativeQA &
    You are given a story, which can be either a novel or a movie script, and a question.
    Answer the question as concisely as you can, using a single phrase if possible.
    Do not provide any explanation.
    Now, answer the question based on the story as concisely as you can, using a single phrase if possible.
    Do not provide any explanation.
    Question: \{input\} Answer: \\
    Qasper &
    You are given a scientific article and a question.
    Answer the question as concisely as you can, using a single phrase or sentence if possible.
    If the question cannot be answered based on the information in the article, write ``unanswerable''.
    If the question is a yes/no question, answer ``yes'', ``no'', or ``unanswerable''.
    Do not provide any explanation.
    Answer the question based on the above article as concisely as you can, using a single phrase or sentence if possible.
    If the question cannot be answered based on the information in the article, write ``unanswerable''.
    If the question is a yes/no question, answer ``yes'', ``no'', or ``unanswerable''.
    Do not provide any explanation.
    Question: \{input\} Answer: \\
    MultiFieldQA-en &
    Read the following text and answer briefly.
    Now, answer the following question based on the above text, only give me the answer and do not output any other words.
    Question: \{input\} Answer: \\
    \midrule
    \multicolumn{2}{l}{\textbf{Multi-Document QA}} \\
    HotpotQA, 2WikiMultihopQA &
    Answer the question based on the given passages.
    Only give me the answer and do not output any other words.
    Answer the question based on the given passages.
    Only give me the answer and do not output any other words.
    Question: \{input\} Answer: \\
    MuSiQue &
    Answer the question based on the given passages.
    Only give me the answer and do not output any other words.
    The following are given passages.
    Answer the question based on the given passages.
    Only give me the answer and do not output any other words.
    Question: \{input\} Answer: \\
    \midrule
    \multicolumn{2}{l}{\textbf{Summarization}} \\
    GovReport &
    You are given a report by a government agency.
    Write a one-page summary of the report.
    Now, write a one-page summary of the report.
    Summary: \\
    QMSum &
    You are given a meeting transcript and a query containing a question or instruction.
    Answer the query in one or more sentences.
    Now, answer the query based on the above meeting transcript in one or more sentences.
    Query: \{input\} Answer: \\
    MultiNews &
    You are given several news passages.
    Write a one-page summary of all news.
    Now, write a one-page summary of all the news.
    Summary: \\
    \midrule
    \multicolumn{2}{l}{\textbf{Few-Shot Learning}} \\
    TREC &
    Please determine the type of the question below.
    Here are some examples of questions.
    \{input\} \\
    TriviaQA &
    Answer the question based on the given passage.
    Only give me the answer and do not output any other words.
    The following are some examples.
    \{input\} \\
    SAMSum &
    Summarize the dialogue into a few short sentences.
    The following are some examples.
    \{input\} \\
    \midrule
    \multicolumn{2}{l}{\textbf{Synthetic Tasks}} \\
    PassageCount &
    How many non-repeating paragraphs are there in total?
    The output format should only contain the number, such as 1, 2, 3, and so on.
    The final answer is: \\
    PassageRetrieval-en &
    Here are 30 paragraphs from Wikipedia, along with an abstract.
    Please determine which paragraph the abstract is from.
    The following is an abstract.
    \{input\}
    Please enter the number of the paragraph that the abstract is from.
    The answer format must be like ``Paragraph 1'', ``Paragraph 2'', etc.
    The answer is: \\
    \midrule
    \multicolumn{2}{l}{\textbf{Code Completion}} \\
    LCC &
    Please complete the code given below.
    Next line of code: \\
    RepoBench-P &
    Please complete the code given below.
    \{input\} Next line of code: \\
    \bottomrule
    \end{tabularx}
    \caption{
        Context-free task prompts used as the positive-query content for
        query-aware compression on LongBench.
    }
    \label{tab:task_query_prompts}
\end{table*}

\paragraph{LLMLingua~\cite{supp:LLMLingua}.} 
Partitions the prompt into segments and assigns segment-wise compression budgets
according to perplexity distribution. In our implementation, the task query is
appended back to the reader prompt after compression, but it is not used for
context-token scoring; we therefore categorize LLMLingua as query-agnostic.

\paragraph{LongLLMLingua~\cite{supp:LongLLMLingua}.} 
Incorporates task signals via a question-aware strategy, using
task-conditioned perplexity to guide context ranking and budget allocation.
We categorize it as query-aware.

\paragraph{LLMLingua-2~\cite{supp:LLMLingua-2}.}
Replaces large LLMs with smaller fine-tuned BERT-style models trained on a
ChatGPT-annotated extractive compression dataset. Since token scoring is
performed by the compression model without conditioning on the downstream
query, we categorize it as query-agnostic.

\paragraph{PartPrompt~\cite{supp:PartPrompt}.}
Parse-tree-guided, query-agnostic compressor. It builds a dependency parse tree
per sentence, scores each word by its local information entropy (approximated
via the compressor LLM's token perplexity), propagates the scores over a global
sentence$\to$paragraph$\to$document hierarchy with rootward/leafward passes,
and selects tokens by tree-DP pruning under the token budget. We use the
authors' public implementation with spaCy dependency parsing in place of
Stanford CoreNLP and the default propagation coefficients; following the other
prompt baselines, compression uses Qwen2.5-7B-Instruct and a 2{,}000-token
budget.

\paragraph{DAC, PPL, Attn~\cite{supp:DAC}.} 
DAC integrates entropy- and attention-based signals; 
PPL and Attn are token-scoring variants using perplexity and raw attention
respectively. All three are query-agnostic in our main comparison.

\paragraph{EHPC~\cite{supp:EHPC} and EHPC-QA.}
EHPC first identifies a small set of ``evaluator'' attention heads that
separate needle tokens from distractors on a Needle-in-a-Haystack probe, and
then scores each context token by aggregating attention from these heads.
Both head selection and scoring use only the context, so EHPC is
query-agnostic. To isolate the effect of the query signal from head
selection, we build EHPC-QA as a query-aware ablation of EHPC: it reuses
EHPC's evaluator heads exactly but replaces the unsupervised attention score
with a query-conditioned one. Specifically, the task query is appended as a
suffix after the context, and each context token is scored by the attention it
receives from the query tokens, aggregated over the evaluator heads (we use
the mean over query-token positions; last/max over query tokens are
alternative aggregations). The EHPC-vs-EHPC-QA gap
is attributable solely to the query suffix.

\paragraph{KVzip~\cite{supp:KVzip} and KVzip-PC.}
KVzip is a training-free KV-cache compressor: after prefilling the context
together with an observed query, it scores each KV pair by how much it
contributes to reconstructing the resulting attention pattern and evicts the
pairs with low reconstruction relevance, so the compressed cache preserves a
near-dense attention profile. It is query-aware by construction, because the
reconstruction target is conditioned on the query used at prefill. Since our
main comparison targets prompt compression rather than KV-cache compression,
we additionally build KVzip-PC, a prompt-compression adaptation that runs the
same reconstruction-relevance scoring over prompt tokens and keeps the top-$k$
tokens under the budget. In our prompt-compression setup this scoring does not
condition on the task query, so we categorize KVzip-PC as query-agnostic in
the main table, whereas the original KVzip remains a query-aware KV-cache
baseline in the budget-sweep experiment.

\paragraph{LRP-QA~\cite{supp:AttnLRP}.}
Layer-wise Relevance Propagation (LRP) explains a model output by
back-propagating relevance through the network down to individual input
tokens, yielding a per-token attribution consistent with the model's actual
computation graph. We design LRP-QA to turn this explanatory signal into a
query-aware prompt-compression scorer. For each context chunk we form a
query-relevance discrimination prompt---the chunk followed by the task query
and an instruction asking the model to judge whether the chunk is necessary
to answer the query (Yes/No)---run a forward pass, initialize the relevance
from the ``Yes'' logit, and back-propagate to obtain a per-token relevance
computed as the element-wise product of the input embeddings and their
gradients, $\mathrm{rel}_t = \langle \partial \ell / \partial x_t,\, x_t
\rangle$. Context tokens with larger positive relevance are preferred under
the budget. The whole scoring procedure is conditioned on the task query, so
LRP-QA is query-aware and training-free.

\paragraph{Compact~\cite{supp:CompACT}.}
Compact is a generative query-aware compressor. It incrementally summarizes
source documents with the task query in the compression prompt, and uses a
self-evaluation signal to decide whether the compressed summary is sufficient
for the downstream task.

\paragraph{Compactor~\cite{supp:Compactor}.} 
Training-free, query-agnostic KV-cache compression using approximate leverage
scores to estimate KV pair importance.

\paragraph{Expected Attention~\cite{supp:ExpectedAttention}.} 
Compresses the KV cache by estimating how future queries will attend to cached keys; 
released with the KVPress library used in our experiments.

\paragraph{PyramidKV~\cite{supp:PyramidKV}.} 
Dynamically allocates larger KV budgets to lower layers and smaller budgets to upper layers, 
reflecting the pyramidal information funneling pattern across Transformer depth.

\section{Case study}
\label{app:case_study}
\begin{figure*}[ht]
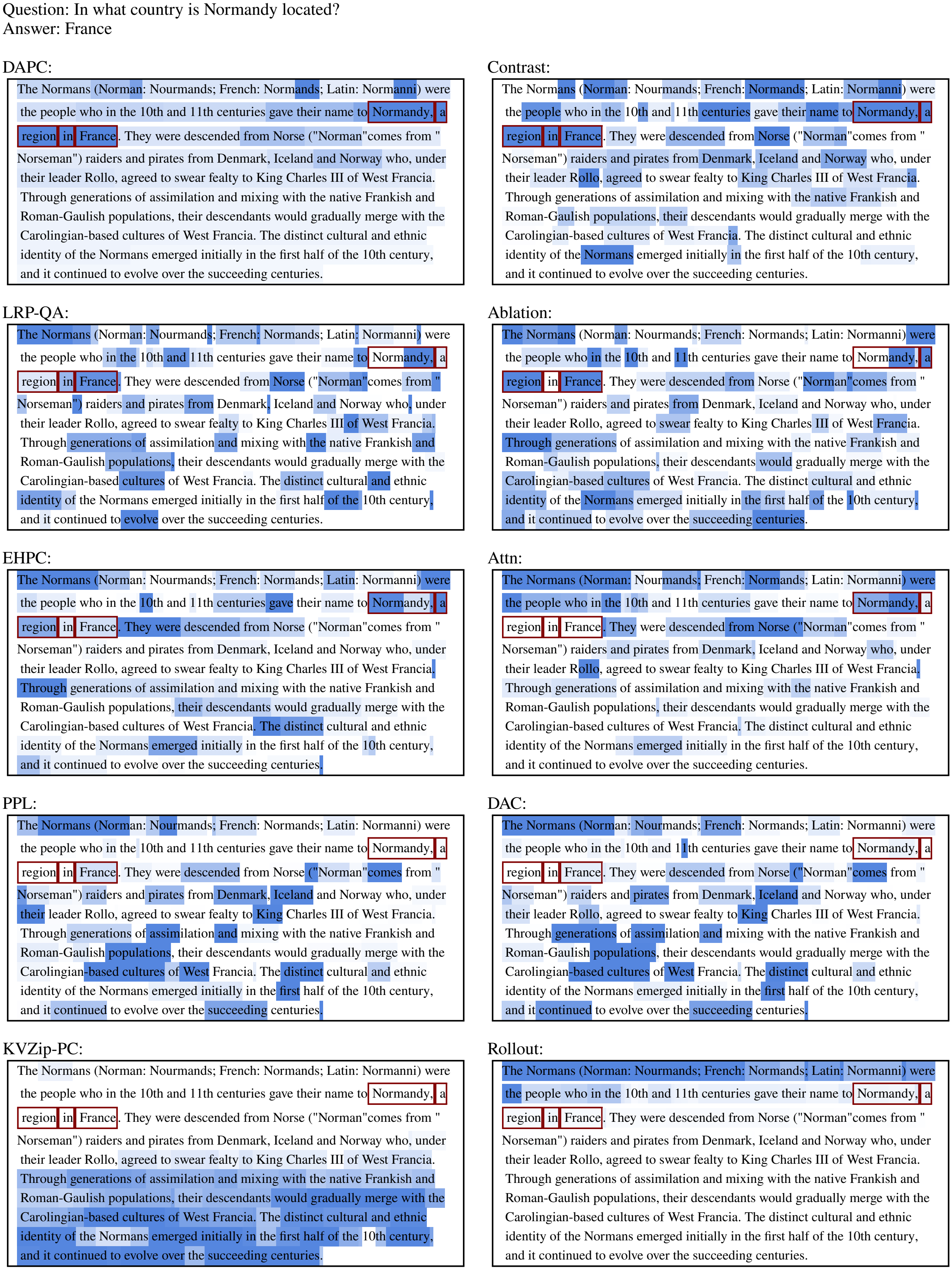

\small
\centering
\begin{tabular}{cc}
\multicolumn{2}{l}{Question: In what country is Normandy located?} \\
\multicolumn{2}{l}{Answer: France} \\
      \multicolumn{2}{l}{}\\
      \multicolumn{1}{l}{DAPC:} & 
      \multicolumn{1}{l}{Contrast:}\\
\end{tabular}
\caption{
    Visualization of attention/importance scores for different methods on a SQuAD v2 example (Qwen2.5-7B-Instruct).
    \textbf{Contrast} (DAPC w/o A2S) already attenuates the shared score inflation on punctuation and the positional score inflation that concentrates at the two ends of the context. Full \textbf{DAPC} (w/ Anchor2Span) further smooths the score map, so that the key span
    ``Normandy, a region in France''
    is highlighted as a coherent unit.
}
\label{fig:demo2}
\end{figure*}

\begin{figure*}[h]
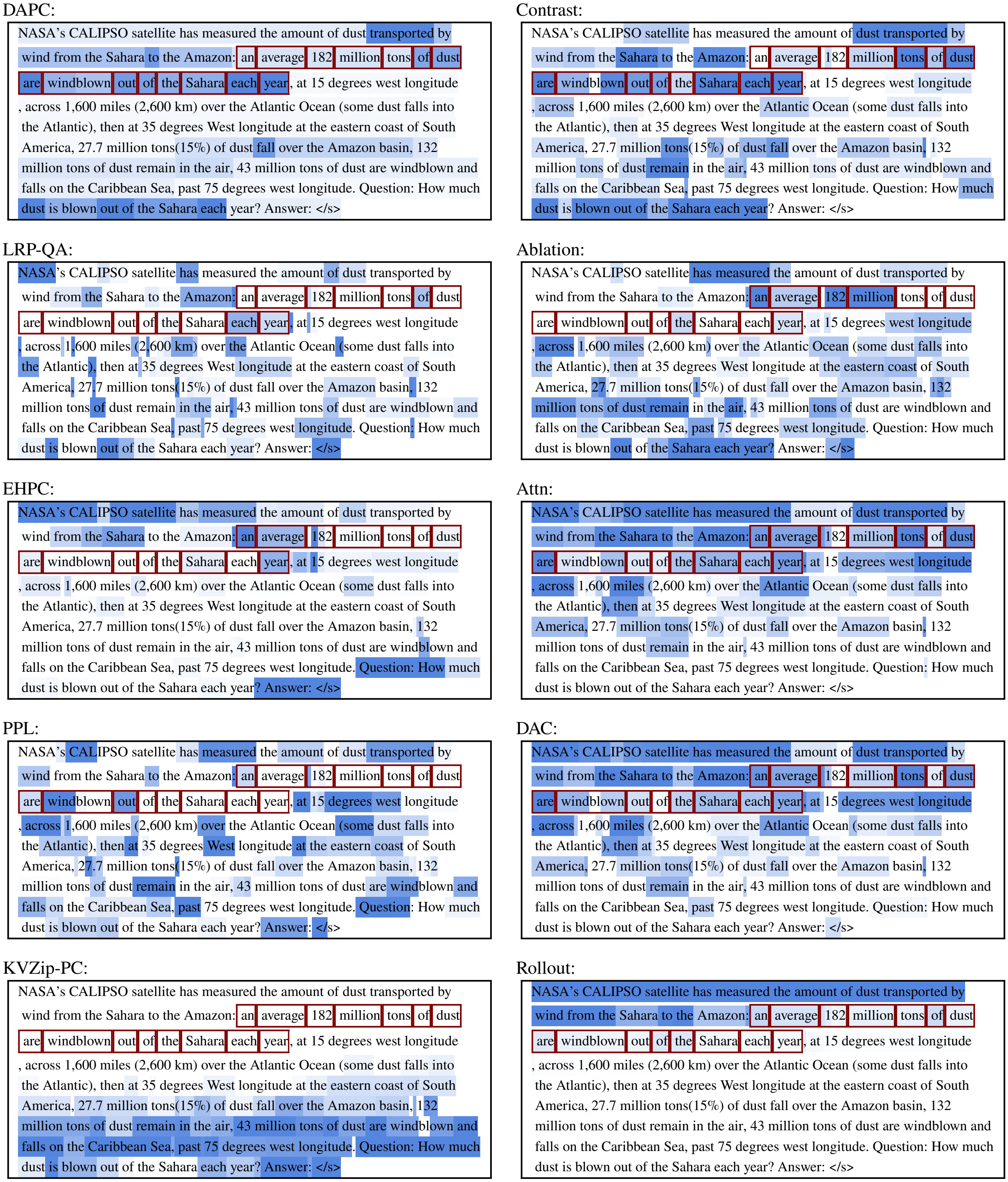

\small
\centering
\begin{tabular}{cc}
\multicolumn{2}{l}{Question: How many tons of dust are blown out of the Sahara each year?} \\
\multicolumn{2}{l}{Answer: 182 million} \\
     \multicolumn{2}{l}{}\\
      \multicolumn{1}{l}{DAPC:} & 
      \multicolumn{1}{l}{Contrast:}\\
\end{tabular}
\caption{
    Visualization of attention/importance scores for different methods on a SQuAD v2 example (Qwen2.5-7B-Instruct).
    As in Figure~\ref{fig:demo2}, \textbf{Contrast} reduces the attention bias at both ends, but its token-level peaks still split the answer into fragments---the digits and the unit are scored in isolation. With \textbf{Anchor2Span}, DAPC recovers the complete expression
    ``an average 182 million tons of dust are windblown out of the Sahara each year'';
    for example, the multi-token quantity ``182 million'' is kept intact.
}
\label{fig:demo1}
\end{figure*}

\begin{figure*}[ht]
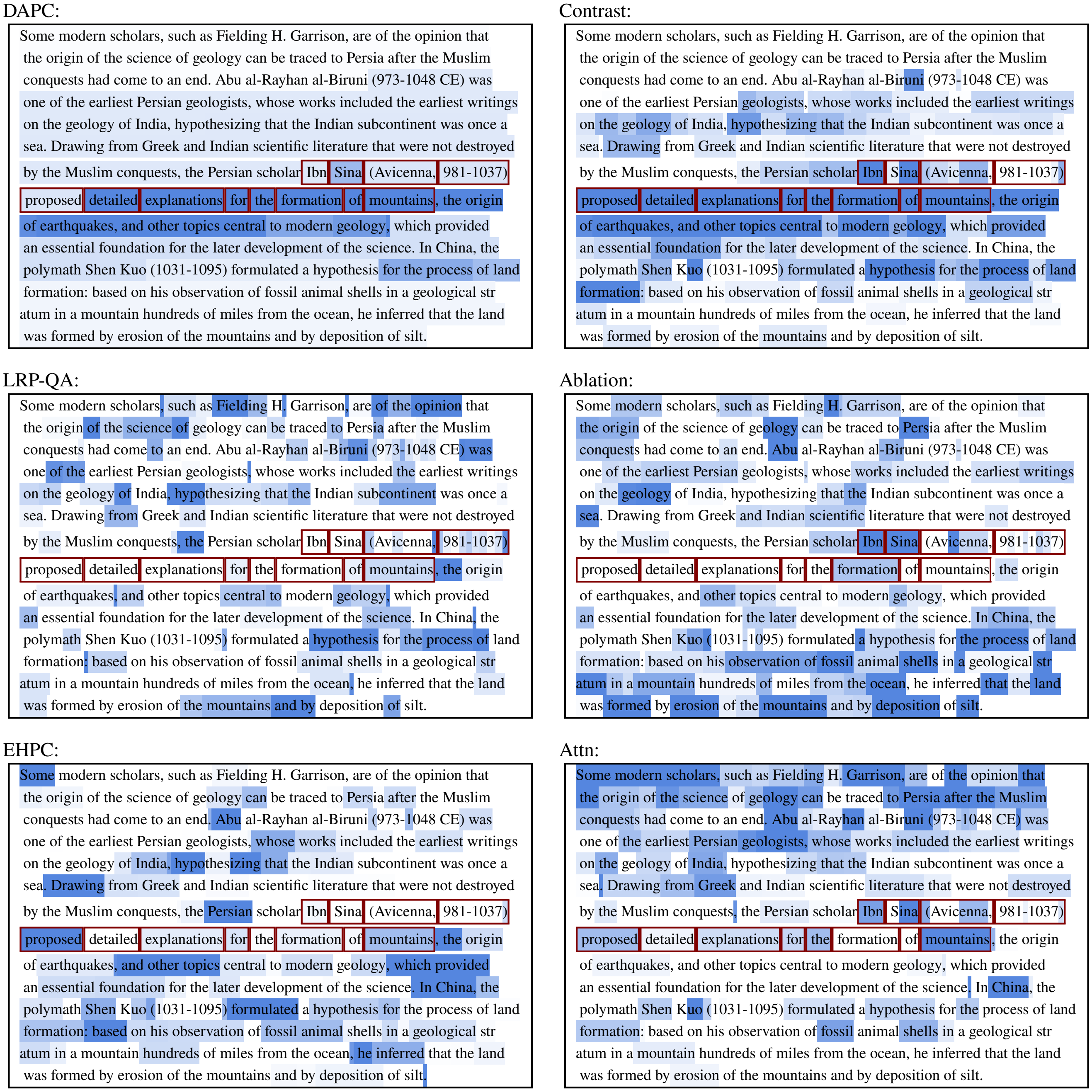

\small
\centering
\begin{tabular}{cc}
\multicolumn{2}{l}{Question: This person proposed explanations for the origins of earthquakes and the formation of mountains, what was his name?} \\
\multicolumn{2}{l}{Answer: Ibn Sina} \\

     \multicolumn{2}{l}{}\\

      \multicolumn{1}{l}{DAPC:} & 
      \multicolumn{1}{l}{Contrast:}\\
\end{tabular}
\caption{
    Visualization of attention/importance scores for different methods on a SQuAD v2 example (Qwen2.5-7B-Instruct).
    \textbf{Contrast} again mitigates the positional bias at both ends and concentrates mass on the query-relevant tokens, yet still fragments multi-token proper nouns. \textbf{Anchor2Span} repairs this granularity mismatch; the key span
    ``Ibn Sina (Avicenna, 981-1037) proposed detailed explanations for the formation of mountains''
    is preserved---for example, the name ``Avicenna'' and the date range ``981-1037'' are retained as whole spans.
}
\label{fig:demo3}
\end{figure*}

In Figures~\ref{fig:demo1}, \ref{fig:demo2}, and~\ref{fig:demo3}, we visualize token importance scores for different prompt compression methods on a SQuAD v2 example. The figures show that our methods, DAPC and DAPC w/o A2S (Contrast), accurately attend to the key content. LRP-QA is based on reverse relevance propagation; since information converges to separators across layers, it wrongly attributes importance to separators. PPL and DAC allocate importance to high-entropy content, while raw attention (Attn) and its variant EHPC exhibit strong positional bias (colored blocks cluster along one direction).

\definecolor{lightblue}{rgb}{0.2,0.43,0.85}
\definecolor{darkred}{rgb}{0.50,0.0,0.0}
\setlength{\fboxrule}{0.8pt}

\begin{thebibliography}{35}
\providecommand{\natexlab}[1]{#1}

\bibitem[{Achtibat et~al.(2024)Achtibat, Hatefi, Dreyer, Jain, Wiegand,
  Lapuschkin, and Samek}]{AttnLRP}
Achtibat, R.; Hatefi, S. M.~V.; Dreyer, M.; Jain, A.; Wiegand, T.; Lapuschkin,
  S.; and Samek, W. 2024.
\newblock {A}ttn{LRP}: Attention-Aware Layer-Wise Relevance Propagation for
  Transformers.
\newblock In Salakhutdinov, R.; Kolter, Z.; Heller, K.; Weller, A.; Oliver, N.;
  Scarlett, J.; and Berkenkamp, F., eds., \emph{Proceedings of the 41st
  International Conference on Machine Learning}, volume 235 of
  \emph{Proceedings of Machine Learning Research}, 135--168. PMLR.

\bibitem[{Bai et~al.(2024)Bai, Lv, Zhang, Lyu, Tang, Huang, Du, Liu, Zeng, Hou,
  Dong, Tang, and Li}]{longbench}
Bai, Y.; Lv, X.; Zhang, J.; Lyu, H.; Tang, J.; Huang, Z.; Du, Z.; Liu, X.;
  Zeng, A.; Hou, L.; Dong, Y.; Tang, J.; and Li, J. 2024.
\newblock {L}ong{B}ench: A Bilingual, Multitask Benchmark for Long Context
  Understanding.
\newblock In \emph{Proceedings of the 62nd Annual Meeting of the Association
  for Computational Linguistics (Volume 1: Long Papers)}, 3119--3137. Bangkok,
  Thailand: Association for Computational Linguistics.

\bibitem[{Cai et~al.(2025)Cai, Zhang, Gao, Liu, Li, Liu, Lu, Xiong, Dong, Hu,
  and Xiao}]{PyramidKV}
Cai, Z.; Zhang, Y.; Gao, B.; Liu, Y.; Li, Y.; Liu, T.; Lu, K.; Xiong, W.; Dong,
  Y.; Hu, J.; and Xiao, W. 2025.
\newblock PyramidKV: Dynamic KV Cache Compression based on Pyramidal
  Information Funneling.
\newblock In \emph{Second Conference on Language Modeling (COLM)}.

\bibitem[{Chari and Van~Durme(2025)}]{Compactor}
Chari, V.; and Van~Durme, B. 2025.
\newblock Compactor: Calibrated Query-Agnostic KV Cache Compression with
  Approximate Leverage Scores.
\newblock \emph{arXiv preprint arXiv:2507.08143}.

\bibitem[{Chauhan et~al.(2026)Chauhan, Chaudhary, Choy, Nellessen, and
  Schoots}]{PunctuationPredicates}
Chauhan, S.; Chaudhary, M.; Choy, K.~K.; Nellessen, S.; and Schoots, N. 2026.
\newblock Punctuations and Predicates in Language Models.
\newblock In \emph{Findings of the Association for Computational Linguistics:
  EACL 2026}, 5622--5636.

\bibitem[{Chen et~al.(2025)Chen, Yang, Li, Zhang, Li, Du, and Shi}]{GraphLAMA}
Chen, J.; Yang, C.; Li, S.; Zhang, Z.; Li, Y.; Du, J.; and Shi, C. 2025.
\newblock {GraphLAMA}: Enabling Efficient Adaptation of Graph Language Models
  with Limited Annotations.
\newblock In \emph{Proceedings of the 31st ACM SIGKDD Conference on Knowledge
  Discovery and Data Mining}, 191--202.

\bibitem[{Chuang et~al.(2024)Chuang, Xing, Chang, Liu, Chen, and
  Hu}]{Nano-Capsulator}
Chuang, Y.-N.; Xing, T.; Chang, C.-Y.; Liu, Z.; Chen, X.; and Hu, X. 2024.
\newblock Learning to Compress Prompt in Natural Language Formats.
\newblock In Duh, K.; Gomez, H.; and Bethard, S., eds., \emph{Proceedings of
  the 2024 Conference of the North American Chapter of the Association for
  Computational Linguistics: Human Language Technologies (Volume 1: Long
  Papers)}, 7756--7767. Mexico City, Mexico: Association for Computational
  Linguistics.

\bibitem[{Clark et~al.(2019)Clark, Khandelwal, Levy, and Manning}]{BertLookAt}
Clark, K.; Khandelwal, U.; Levy, O.; and Manning, C.~D. 2019.
\newblock What Does {BERT} Look At? An Analysis of {BERT}'s Attention.
\newblock In \emph{Proceedings of the 2019 ACL Workshop BlackboxNLP: Analyzing
  and Interpreting Neural Networks for NLP}, 276--286.

\bibitem[{DeepSeek-AI(2025)}]{deepseek-sparse-attention}
DeepSeek-AI. 2025.
\newblock DeepSeek-V3.2-Exp: Boosting Long-Context Efficiency with DeepSeek
  Sparse Attention.

\bibitem[{Devoto, Jeblick, and J{\'e}gou(2025)}]{ExpectedAttention}
Devoto, A.; Jeblick, M.; and J{\'e}gou, S. 2025.
\newblock Expected Attention: KV Cache Compression by Estimating Attention from
  Future Queries Distribution.
\newblock \emph{arXiv preprint arXiv:2510.00636}.

\bibitem[{Fei et~al.(2025)Fei, Niu, GUOQING, Liu, Bai, and Han}]{EHPC}
Fei, W.; Niu, X.; GUOQING, X.; Liu, Y.; Bai, B.; and Han, W. 2025.
\newblock Efficient Prompt Compression with Evaluator Heads for Long-Context
  Transformer Inference.
\newblock In \emph{The Thirty-ninth Annual Conference on Neural Information
  Processing Systems}.

\bibitem[{Gu et~al.(2025)Gu, Pang, Du, Liu, Zhang, Du, Wang, and
  Lin}]{AttentionSink}
Gu, X.; Pang, T.; Du, C.; Liu, Q.; Zhang, F.; Du, C.; Wang, Y.; and Lin, M.
  2025.
\newblock When Attention Sink Emerges in Language Models: An Empirical View.
\newblock In \emph{International Conference on Learning Representations
  (ICLR)}.

\bibitem[{Hooper et~al.(2024)Hooper, Kim, Mohammadzadeh, Mahoney, Shao,
  Keutzer, and Gholami}]{KVQuant}
Hooper, C.; Kim, S.; Mohammadzadeh, H.; Mahoney, M.~W.; Shao, Y.~S.; Keutzer,
  K.; and Gholami, A. 2024.
\newblock KVQuant: towards 10 million context length LLM inference with KV
  cache quantization.
\newblock In \emph{Proceedings of the 38th International Conference on Neural
  Information Processing Systems}, NIPS '24. Red Hook, NY, USA: Curran
  Associates Inc.
\newblock ISBN 9798331314385.

\bibitem[{Hsieh et~al.(2024)Hsieh, Chuang, Li, Wang, Le, Kumar, Glass, Ratner,
  Lee, Krishna, and Pfister}]{Found-in-the-middle}
Hsieh, C.-Y.; Chuang, Y.-S.; Li, C.-L.; Wang, Z.; Le, L.; Kumar, A.; Glass, J.;
  Ratner, A.; Lee, C.-Y.; Krishna, R.; and Pfister, T. 2024.
\newblock Found in the middle: Calibrating Positional Attention Bias Improves
  Long Context Utilization.
\newblock In \emph{Findings of the Association for Computational Linguistics:
  ACL 2024}, 14982--14995. Bangkok, Thailand: Association for Computational
  Linguistics.

\bibitem[{Jha et~al.(2024)Jha, Erdogan, Kim, Keutzer, and
  Gholami}]{CharacterizingPC}
Jha, S.; Erdogan, L.~E.; Kim, S.; Keutzer, K.; and Gholami, A. 2024.
\newblock Characterizing Prompt Compression Methods for Long Context Inference.
\newblock In \emph{Proceedings of the 2nd Workshop on Efficient Systems for
  Foundation Models (ES-FoMo II), ICML 2024}.

\bibitem[{Jiang et~al.(2024)Jiang, Wu, , Luo, Li, Lin, Yang, and
  Qiu}]{LongLLMLingua}
Jiang, H.; Wu, Q.; ; Luo, X.; Li, D.; Lin, C.-Y.; Yang, Y.; and Qiu, L. 2024.
\newblock {L}ong{LLML}ingua: Accelerating and Enhancing {LLM}s in Long Context
  Scenarios via Prompt Compression.
\newblock In Ku, L.-W.; Martins, A.; and Srikumar, V., eds., \emph{Proceedings
  of the 62nd Annual Meeting of the Association for Computational Linguistics
  (Volume 1: Long Papers)}, 1658--1677. Bangkok, Thailand: Association for
  Computational Linguistics.

\bibitem[{Jiang et~al.(2023)Jiang, Wu, Lin, Yang, and Qiu}]{LLMLingua}
Jiang, H.; Wu, Q.; Lin, C.-Y.; Yang, Y.; and Qiu, L. 2023.
\newblock {LLML}ingua: Compressing Prompts for Accelerated Inference of Large
  Language Models.
\newblock In Bouamor, H.; Pino, J.; and Bali, K., eds., \emph{Proceedings of
  the 2023 Conference on Empirical Methods in Natural Language Processing},
  13358--13376. Singapore: Association for Computational Linguistics.

\bibitem[{Kim et~al.(2025)Kim, Kim, Kwon, Lee, Yun, and Song}]{KVzip}
Kim, J.-H.; Kim, J.; Kwon, S.; Lee, J.~W.; Yun, S.; and Song, H.~O. 2025.
\newblock KVzip: Query-Agnostic KV Cache Compression with Context
  Reconstruction.
\newblock In \emph{Advances in Neural Information Processing Systems 38
  (NeurIPS)}.
\newblock Oral; arXiv:2505.23416.

\bibitem[{Li et~al.(2023)Li, Dong, Guerin, and Lin}]{Selective-Context}
Li, Y.; Dong, B.; Guerin, F.; and Lin, C. 2023.
\newblock Compressing Context to Enhance Inference Efficiency of Large Language
  Models.
\newblock In Bouamor, H.; Pino, J.; and Bali, K., eds., \emph{Proceedings of
  the 2023 Conference on Empirical Methods in Natural Language Processing},
  6342--6353. Singapore: Association for Computational Linguistics.

\bibitem[{Lin et~al.(2026)Lin, Du, Xue, Liang, and Tang}]{HyperEdit}
Lin, T.; Du, J.; Xue, Z.; Liang, M.; and Tang, R. 2026.
\newblock {HyperEdit}: Mitigating Hallucinations of Large Language Models via
  Hyperbolic Representation Editing.
\newblock In \emph{Proceedings of the 32nd ACM SIGKDD Conference on Knowledge
  Discovery and Data Mining}, 3095--3105.

\bibitem[{Liskavets et~al.(2025)Liskavets, Ushakov, Roy, Klibanov, Etemad, and
  Luke}]{CPC}
Liskavets, B.; Ushakov, M.; Roy, S.; Klibanov, M.; Etemad, A.; and Luke, S.~K.
  2025.
\newblock Prompt compression with context-aware sentence encoding for fast and
  improved llm inference.
\newblock In \emph{Proceedings of the AAAI Conference on Artificial
  Intelligence}, volume~39, 24595--24604.

\bibitem[{Mao et~al.(2025)Mao, Hou, Zhang, Lin, Tang, and Lv}]{PartPrompt}
Mao, W.; Hou, C.; Zhang, T.; Lin, X.; Tang, K.; and Lv, H. 2025.
\newblock Parse Trees Guided {LLM} Prompt Compression.
\newblock \emph{IEEE Transactions on Pattern Analysis and Machine
  Intelligence}, 48(1): 421--435.

\bibitem[{Pan et~al.(2024)Pan, Wu, Jiang, Xia, Luo, Zhang, Lin, Ruhle, Yang,
  Lin, Zhao, Qiu, and Zhang}]{LLMLingua-2}
Pan, Z.; Wu, Q.; Jiang, H.; Xia, M.; Luo, X.; Zhang, J.; Lin, Q.; Ruhle, V.;
  Yang, Y.; Lin, C.-Y.; Zhao, H.~V.; Qiu, L.; and Zhang, D. 2024.
\newblock {LLML}ingua-2: Data Distillation for Efficient and Faithful
  Task-Agnostic Prompt Compression.
\newblock In Ku, L.-W.; Martins, A.; and Srikumar, V., eds., \emph{Findings of
  the Association for Computational Linguistics ACL 2024}, 963--981. Bangkok,
  Thailand: Association for Computational Linguistics.

\bibitem[{Queipo-de Llano et~al.(2026)Queipo-de Llano, Arroyo, Barbero, Dong,
  Bronstein, LeCun, and Shwartz-Ziv}]{SinkCompressionValley}
Queipo-de Llano, E.; Arroyo, {\'A}.; Barbero, F.; Dong, X.; Bronstein, M.;
  LeCun, Y.; and Shwartz-Ziv, R. 2026.
\newblock Attention Sinks and Compression Valleys in {LLM}s are Two Sides of
  the Same Coin.
\newblock In \emph{International Conference on Learning Representations
  (ICLR)}.

\bibitem[{Sun et~al.(2024)Sun, Chen, Kolter, and Liu}]{MassiveActivations}
Sun, M.; Chen, X.; Kolter, J.~Z.; and Liu, Z. 2024.
\newblock Massive Activations in Large Language Models.
\newblock In \emph{First Conference on Language Modeling (COLM)}.

\bibitem[{Tang et~al.(2026)Tang, Peng, Chen, Shi, Su, Liu, Zhao, Li, and
  Xue}]{AgentHarnessSurvey}
Tang, X.; Peng, H.; Chen, G.; Shi, Y.; Su, Z.; Liu, P.; Zhao, W.~X.; Li, Y.;
  and Xue, Z. 2026.
\newblock Agent Systems with Harness Engineering: A Systematic Survey.
\newblock \emph{Frontiers of Computer Science}.

\bibitem[{Voita et~al.(2019)Voita, Talbot, Moiseev, Sennrich, and
  Titov}]{SpecializedHeads}
Voita, E.; Talbot, D.; Moiseev, F.; Sennrich, R.; and Titov, I. 2019.
\newblock Analyzing Multi-Head Self-Attention: Specialized Heads Do the Heavy
  Lifting, the Rest Can Be Pruned.
\newblock In \emph{Proceedings of the 57th Annual Meeting of the Association
  for Computational Linguistics}, 5797--5808.

\bibitem[{Wang et~al.(2026)Wang, Du, Xue, Liang, Ye, Shao, and Li}]{HFRMKGC}
Wang, D.; Du, J.; Xue, Z.; Liang, M.; Ye, G.; Shao, Y.; and Li, H. 2026.
\newblock {HFR-MKGC}: Hierarchical Fusion Reasoning with {MLLMs} for
  Multi-modal Knowledge Graph Completion.
\newblock In \emph{Proceedings of the AAAI Conference on Artificial
  Intelligence}, volume~40, 15815--15823.

\bibitem[{Xiao et~al.(2024)Xiao, Tian, Chen, Han, and Lewis}]{StreamingLLM}
Xiao, G.; Tian, Y.; Chen, B.; Han, S.; and Lewis, M. 2024.
\newblock Efficient Streaming Language Models with Attention Sinks.
\newblock In \emph{International Conference on Learning Representations
  (ICLR)}.

\bibitem[{Yoon et~al.(2024)Yoon, Lee, Hwang, Jeong, and Kang}]{CompACT}
Yoon, C.; Lee, T.; Hwang, H.; Jeong, M.; and Kang, J. 2024.
\newblock {C}omp{A}ct: Compressing Retrieved Documents Actively for Question
  Answering.
\newblock In Al-Onaizan, Y.; Bansal, M.; and Chen, Y.-N., eds.,
  \emph{Proceedings of the 2024 Conference on Empirical Methods in Natural
  Language Processing}, 21424--21439. Miami, Florida, USA: Association for
  Computational Linguistics.

\bibitem[{Yu et~al.(2026)Yu, Wu, Wang, Guo, Liu, Li, Ye, Du, and Chen}]{TAIRA}
Yu, H.; Wu, Y.; Wang, H.; Guo, W.; Liu, Y.; Li, Y.; Ye, Y.; Du, J.; and Chen,
  E. 2026.
\newblock Thought-Augmented Planning for {LLM}-Powered Interactive Recommender
  Agent.
\newblock In \emph{Proceedings of the 32nd ACM SIGKDD Conference on Knowledge
  Discovery and Data Mining}, 1821--1832.

\bibitem[{Zhang et~al.(2024{\natexlab{a}})Zhang, Zhang, Pang, Zheng, and
  Zheng}]{AdaComp}
Zhang, Q.; Zhang, H.; Pang, L.; Zheng, H.; and Zheng, Z. 2024{\natexlab{a}}.
\newblock {AdaComp}: Extractive Context Compression with Adaptive Predictor for
  Retrieval-Augmented Large Language Models.
\newblock \emph{arXiv preprint arXiv:2409.01579}.

\bibitem[{Zhang et~al.(2024{\natexlab{b}})Zhang, Chen, Hu, Xu, Chen, Hao, Han,
  Thai, Wang, Liu, and Sun}]{InfiniteBench}
Zhang, X.; Chen, Y.; Hu, S.; Xu, Z.; Chen, J.; Hao, M.; Han, X.; Thai, Z.;
  Wang, S.; Liu, Z.; and Sun, M. 2024{\natexlab{b}}.
\newblock $\infty${B}ench: Extending Long Context Evaluation Beyond 100{K}
  Tokens.
\newblock In Ku, L.-W.; Martins, A.; and Srikumar, V., eds., \emph{Proceedings
  of the 62nd Annual Meeting of the Association for Computational Linguistics
  (Volume 1: Long Papers)}, 15262--15277. Bangkok, Thailand: Association for
  Computational Linguistics.

\bibitem[{Zhao et~al.(2026)Zhao, Du, Xue, Liang, Li, Meng, and Liu}]{STVLM}
Zhao, T.; Du, J.; Xue, Z.; Liang, M.; Li, A.; Meng, X.; and Liu, D. 2026.
\newblock {ST-VLM}: A Spatial-to-Image Multimodal Spatial-Temporal Prediction
  Framework with Vision-Language Model.
\newblock In \emph{Proceedings of the AAAI Conference on Artificial
  Intelligence}, volume~40, 16441--16449.

\bibitem[{Zhao et~al.(2025)Zhao, Li, Zhao, Qi, and Guoming}]{DAC}
Zhao, Y.; Li, Z.; Zhao, H.; Qi, B.; and Guoming, L. 2025.
\newblock {DAC}: A Dynamic Attention-aware Approach for Task-Agnostic Prompt
  Compression.
\newblock In \emph{Proceedings of the 63rd Annual Meeting of the Association
  for Computational Linguistics (Volume 1: Long Papers)}, 19395--19407. Vienna,
  Austria: Association for Computational Linguistics.

\end{thebibliography}

\clearpage
\begin{thebibliography}{46}
\providecommand{\natexlab}[1]{#1}

\bibitem[{Abnar and Zuidema(2020)}]{supp:AttentionFlow}
Abnar, S.; and Zuidema, W. 2020.
\newblock Quantifying Attention Flow in Transformers.
\newblock In \emph{Proceedings of the 58th Annual Meeting of the Association
  for Computational Linguistics}, 4190--4197.

\bibitem[{Achtibat et~al.(2024)Achtibat, Hatefi, Dreyer, Jain, Wiegand,
  Lapuschkin, and Samek}]{supp:AttnLRP}
Achtibat, R.; Hatefi, S. M.~V.; Dreyer, M.; Jain, A.; Wiegand, T.; Lapuschkin,
  S.; and Samek, W. 2024.
\newblock {A}ttn{LRP}: Attention-Aware Layer-Wise Relevance Propagation for
  Transformers.
\newblock In Salakhutdinov, R.; Kolter, Z.; Heller, K.; Weller, A.; Oliver, N.;
  Scarlett, J.; and Berkenkamp, F., eds., \emph{Proceedings of the 41st
  International Conference on Machine Learning}, volume 235 of
  \emph{Proceedings of Machine Learning Research}, 135--168. PMLR.

\bibitem[{Arora et~al.(2024)Arora, Eyuboglu, Zhang, Timalsina, Alberti,
  Zinsley, Zou, Rudra, and R{\'e}}]{supp:zoology}
Arora, S.; Eyuboglu, S.; Zhang, M.; Timalsina, A.; Alberti, S.; Zinsley, D.;
  Zou, J.; Rudra, A.; and R{\'e}, C. 2024.
\newblock Zoology: Measuring and Improving Recall in Efficient Language Models.
\newblock In \emph{International Conference on Learning Representations
  (ICLR)}.

\bibitem[{Bai et~al.(2024)Bai, Lv, Zhang, Lyu, Tang, Huang, Du, Liu, Zeng, Hou,
  Dong, Tang, and Li}]{supp:longbench}
Bai, Y.; Lv, X.; Zhang, J.; Lyu, H.; Tang, J.; Huang, Z.; Du, Z.; Liu, X.;
  Zeng, A.; Hou, L.; Dong, Y.; Tang, J.; and Li, J. 2024.
\newblock {L}ong{B}ench: A Bilingual, Multitask Benchmark for Long Context
  Understanding.
\newblock In \emph{Proceedings of the 62nd Annual Meeting of the Association
  for Computational Linguistics (Volume 1: Long Papers)}, 3119--3137. Bangkok,
  Thailand: Association for Computational Linguistics.

\bibitem[{Cai et~al.(2025)Cai, Zhang, Gao, Liu, Li, Liu, Lu, Xiong, Dong, Hu,
  and Xiao}]{supp:PyramidKV}
Cai, Z.; Zhang, Y.; Gao, B.; Liu, Y.; Li, Y.; Liu, T.; Lu, K.; Xiong, W.; Dong,
  Y.; Hu, J.; and Xiao, W. 2025.
\newblock PyramidKV: Dynamic KV Cache Compression based on Pyramidal
  Information Funneling.
\newblock In \emph{Second Conference on Language Modeling (COLM)}.

\bibitem[{Chari and Van~Durme(2025)}]{supp:Compactor}
Chari, V.; and Van~Durme, B. 2025.
\newblock Compactor: Calibrated Query-Agnostic KV Cache Compression with
  Approximate Leverage Scores.
\newblock \emph{arXiv preprint arXiv:2507.08143}.

\bibitem[{Chauhan et~al.(2026)Chauhan, Chaudhary, Choy, Nellessen, and
  Schoots}]{supp:PunctuationPredicates}
Chauhan, S.; Chaudhary, M.; Choy, K.~K.; Nellessen, S.; and Schoots, N. 2026.
\newblock Punctuations and Predicates in Language Models.
\newblock In \emph{Findings of the Association for Computational Linguistics:
  EACL 2026}, 5622--5636.

\bibitem[{Clark et~al.(2019)Clark, Khandelwal, Levy, and Manning}]{supp:BertLookAt}
Clark, K.; Khandelwal, U.; Levy, O.; and Manning, C.~D. 2019.
\newblock What Does {BERT} Look At? An Analysis of {BERT}'s Attention.
\newblock In \emph{Proceedings of the 2019 ACL Workshop BlackboxNLP: Analyzing
  and Interpreting Neural Networks for NLP}, 276--286.

\bibitem[{Dasigi et~al.(2021)Dasigi, Lo, Beltagy, Cohan, Smith, and
  Gardner}]{supp:qasper}
Dasigi, P.; Lo, K.; Beltagy, I.; Cohan, A.; Smith, N.~A.; and Gardner, M. 2021.
\newblock A Dataset of Information-Seeking Questions and Answers Anchored in
  Research Papers.
\newblock In Toutanova, K.; Rumshisky, A.; Zettlemoyer, L.; Hakkani-Tur, D.;
  Beltagy, I.; Bethard, S.; Cotterell, R.; Chakraborty, T.; and Zhou, Y., eds.,
  \emph{Proceedings of the 2021 Conference of the North American Chapter of the
  Association for Computational Linguistics: Human Language Technologies},
  4599--4610. Online: Association for Computational Linguistics.

\bibitem[{Devoto, Jeblick, and J{\'e}gou(2025)}]{supp:ExpectedAttention}
Devoto, A.; Jeblick, M.; and J{\'e}gou, S. 2025.
\newblock Expected Attention: KV Cache Compression by Estimating Attention from
  Future Queries Distribution.
\newblock \emph{arXiv preprint arXiv:2510.00636}.

\bibitem[{Fabbri et~al.(2019)Fabbri, Li, She, Li, and Radev}]{supp:multinews}
Fabbri, A.; Li, I.; She, T.; Li, S.; and Radev, D. 2019.
\newblock Multi-News: A Large-Scale Multi-Document Summarization Dataset and
  Abstractive Hierarchical Model.
\newblock In Korhonen, A.; Traum, D.; and M{\`a}rquez, L., eds.,
  \emph{Proceedings of the 57th Annual Meeting of the Association for
  Computational Linguistics}, 1074--1084. Florence, Italy: Association for
  Computational Linguistics.

\bibitem[{Fei et~al.(2025)Fei, Niu, GUOQING, Liu, Bai, and Han}]{supp:EHPC}
Fei, W.; Niu, X.; GUOQING, X.; Liu, Y.; Bai, B.; and Han, W. 2025.
\newblock Efficient Prompt Compression with Evaluator Heads for Long-Context
  Transformer Inference.
\newblock In \emph{The Thirty-ninth Annual Conference on Neural Information
  Processing Systems}.

\bibitem[{Gliwa et~al.(2019)Gliwa, Mochol, Biesek, and Wawer}]{supp:samsum}
Gliwa, B.; Mochol, I.; Biesek, M.; and Wawer, A. 2019.
\newblock {SAMS}um Corpus: A Human-annotated Dialogue Dataset for Abstractive
  Summarization.
\newblock In Wang, L.; Cheung, J. C.~K.; Carenini, G.; and Liu, F., eds.,
  \emph{Proceedings of the 2nd Workshop on New Frontiers in Summarization},
  70--79. Hong Kong, China: Association for Computational Linguistics.

\bibitem[{Gu et~al.(2025)Gu, Pang, Du, Liu, Zhang, Du, Wang, and
  Lin}]{supp:AttentionSink}
Gu, X.; Pang, T.; Du, C.; Liu, Q.; Zhang, F.; Du, C.; Wang, Y.; and Lin, M.
  2025.
\newblock When Attention Sink Emerges in Language Models: An Empirical View.
\newblock In \emph{International Conference on Learning Representations
  (ICLR)}.

\bibitem[{Guo et~al.(2023)Guo, Xu, Duan, Yin, and McAuley}]{supp:longcoder}
Guo, D.; Xu, C.; Duan, N.; Yin, J.; and McAuley, J. 2023.
\newblock LongCoder: A Long-Range Pre-trained Language Model for Code
  Completion.
\newblock In \emph{Proceedings of the 40th International Conference on Machine
  Learning}, 12098--12107.

\bibitem[{Ho et~al.(2020)Ho, Duong~Nguyen, Sugawara, and
  Aizawa}]{supp:2WikiMultihopQA}
Ho, X.; Duong~Nguyen, A.-K.; Sugawara, S.; and Aizawa, A. 2020.
\newblock Constructing A Multi-hop {QA} Dataset for Comprehensive Evaluation of
  Reasoning Steps.
\newblock In Scott, D.; Bel, N.; and Zong, C., eds., \emph{Proceedings of the
  28th International Conference on Computational Linguistics}, 6609--6625.
  Barcelona, Spain (Online): International Committee on Computational
  Linguistics.

\bibitem[{Hsieh et~al.(2024)Hsieh, Chuang, Li, Wang, Le, Kumar, Glass, Ratner,
  Lee, Krishna, and Pfister}]{supp:Found-in-the-middle}
Hsieh, C.-Y.; Chuang, Y.-S.; Li, C.-L.; Wang, Z.; Le, L.; Kumar, A.; Glass, J.;
  Ratner, A.; Lee, C.-Y.; Krishna, R.; and Pfister, T. 2024.
\newblock Found in the middle: Calibrating Positional Attention Bias Improves
  Long Context Utilization.
\newblock In \emph{Findings of the Association for Computational Linguistics:
  ACL 2024}, 14982--14995. Bangkok, Thailand: Association for Computational
  Linguistics.

\bibitem[{Htut et~al.(2019)Htut, Phang, Bordia, and Bowman}]{supp:HeadsSyntax}
Htut, P.~M.; Phang, J.; Bordia, S.; and Bowman, S.~R. 2019.
\newblock Do Attention Heads in {BERT} Track Syntactic Dependencies?
\newblock \emph{arXiv preprint arXiv:1911.12246}.

\bibitem[{Huang et~al.(2021)Huang, Cao, Parulian, Ji, and Wang}]{supp:govreport}
Huang, L.; Cao, S.; Parulian, N.; Ji, H.; and Wang, L. 2021.
\newblock Efficient Attentions for Long Document Summarization.
\newblock In Toutanova, K.; Rumshisky, A.; Zettlemoyer, L.; Hakkani-Tur, D.;
  Beltagy, I.; Bethard, S.; Cotterell, R.; Chakraborty, T.; and Zhou, Y., eds.,
  \emph{Proceedings of the 2021 Conference of the North American Chapter of the
  Association for Computational Linguistics: Human Language Technologies},
  1419--1436. Online: Association for Computational Linguistics.

\bibitem[{Jain and Wallace(2019)}]{supp:AttentionNotExplanation}
Jain, S.; and Wallace, B.~C. 2019.
\newblock Attention is not Explanation.
\newblock In \emph{Proceedings of the 2019 Conference of the North American
  Chapter of the Association for Computational Linguistics: Human Language
  Technologies (NAACL-HLT)}, 3543--3556.

\bibitem[{Jiang et~al.(2024)Jiang, Wu, , Luo, Li, Lin, Yang, and
  Qiu}]{supp:LongLLMLingua}
Jiang, H.; Wu, Q.; ; Luo, X.; Li, D.; Lin, C.-Y.; Yang, Y.; and Qiu, L. 2024.
\newblock {L}ong{LLML}ingua: Accelerating and Enhancing {LLM}s in Long Context
  Scenarios via Prompt Compression.
\newblock In Ku, L.-W.; Martins, A.; and Srikumar, V., eds., \emph{Proceedings
  of the 62nd Annual Meeting of the Association for Computational Linguistics
  (Volume 1: Long Papers)}, 1658--1677. Bangkok, Thailand: Association for
  Computational Linguistics.

\bibitem[{Jiang et~al.(2023)Jiang, Wu, Lin, Yang, and Qiu}]{supp:LLMLingua}
Jiang, H.; Wu, Q.; Lin, C.-Y.; Yang, Y.; and Qiu, L. 2023.
\newblock {LLML}ingua: Compressing Prompts for Accelerated Inference of Large
  Language Models.
\newblock In Bouamor, H.; Pino, J.; and Bali, K., eds., \emph{Proceedings of
  the 2023 Conference on Empirical Methods in Natural Language Processing},
  13358--13376. Singapore: Association for Computational Linguistics.

\bibitem[{Joshi et~al.(2017)Joshi, Choi, Weld, and Zettlemoyer}]{supp:triviaqa}
Joshi, M.; Choi, E.; Weld, D.; and Zettlemoyer, L. 2017.
\newblock {T}rivia{QA}: A Large Scale Distantly Supervised Challenge Dataset
  for Reading Comprehension.
\newblock In Barzilay, R.; and Kan, M.-Y., eds., \emph{Proceedings of the 55th
  Annual Meeting of the Association for Computational Linguistics (Volume 1:
  Long Papers)}, 1601--1611. Vancouver, Canada: Association for Computational
  Linguistics.

\bibitem[{Kim et~al.(2025)Kim, Kim, Kwon, Lee, Yun, and Song}]{supp:KVzip}
Kim, J.-H.; Kim, J.; Kwon, S.; Lee, J.~W.; Yun, S.; and Song, H.~O. 2025.
\newblock KVzip: Query-Agnostic KV Cache Compression with Context
  Reconstruction.
\newblock In \emph{Advances in Neural Information Processing Systems 38
  (NeurIPS)}.
\newblock Oral; arXiv:2505.23416.

\bibitem[{Ko{\v{c}}isk{\'y} et~al.(2018)Ko{\v{c}}isk{\'y}, Schwarz, Blunsom,
  Dyer, Hermann, Melis, and Grefenstette}]{supp:narrativeqa}
Ko{\v{c}}isk{\'y}, T.; Schwarz, J.; Blunsom, P.; Dyer, C.; Hermann, K.~M.;
  Melis, G.; and Grefenstette, E. 2018.
\newblock The {N}arrative{QA} Reading Comprehension Challenge.
\newblock \emph{Transactions of the Association for Computational Linguistics},
  6: 317--328.

\bibitem[{Kovaleva et~al.(2019)Kovaleva, Romanov, Rogers, and
  Rumshisky}]{supp:BertDarkSecrets}
Kovaleva, O.; Romanov, A.; Rogers, A.; and Rumshisky, A. 2019.
\newblock Revealing the Dark Secrets of {BERT}.
\newblock In \emph{Proceedings of the 2019 Conference on Empirical Methods in
  Natural Language Processing and the 9th International Joint Conference on
  Natural Language Processing (EMNLP-IJCNLP)}, 4365--4374.

\bibitem[{Li and Roth(2002)}]{supp:trec}
Li, X.; and Roth, D. 2002.
\newblock Learning Question Classifiers.
\newblock In \emph{{COLING} 2002: The 19th International Conference on
  Computational Linguistics}.

\bibitem[{Liskavets et~al.(2025)Liskavets, Ushakov, Roy, Klibanov, Etemad, and
  Luke}]{supp:CPC}
Liskavets, B.; Ushakov, M.; Roy, S.; Klibanov, M.; Etemad, A.; and Luke, S.~K.
  2025.
\newblock Prompt compression with context-aware sentence encoding for fast and
  improved llm inference.
\newblock In \emph{Proceedings of the AAAI Conference on Artificial
  Intelligence}, volume~39, 24595--24604.

\bibitem[{Liu, Xu, and McAuley(2024)}]{supp:repobench}
Liu, T.; Xu, C.; and McAuley, J. 2024.
\newblock RepoBench: Benchmarking Repository-Level Code Auto-Completion
  Systems.
\newblock In \emph{The Twelfth International Conference on Learning
  Representations}.

\bibitem[{Mao et~al.(2025)Mao, Hou, Zhang, Lin, Tang, and Lv}]{supp:PartPrompt}
Mao, W.; Hou, C.; Zhang, T.; Lin, X.; Tang, K.; and Lv, H. 2025.
\newblock Parse Trees Guided {LLM} Prompt Compression.
\newblock \emph{IEEE Transactions on Pattern Analysis and Machine
  Intelligence}, 48(1): 421--435.

\bibitem[{Pan et~al.(2024)Pan, Wu, Jiang, Xia, Luo, Zhang, Lin, Ruhle, Yang,
  Lin, Zhao, Qiu, and Zhang}]{supp:LLMLingua-2}
Pan, Z.; Wu, Q.; Jiang, H.; Xia, M.; Luo, X.; Zhang, J.; Lin, Q.; Ruhle, V.;
  Yang, Y.; Lin, C.-Y.; Zhao, H.~V.; Qiu, L.; and Zhang, D. 2024.
\newblock {LLML}ingua-2: Data Distillation for Efficient and Faithful
  Task-Agnostic Prompt Compression.
\newblock In Ku, L.-W.; Martins, A.; and Srikumar, V., eds., \emph{Findings of
  the Association for Computational Linguistics ACL 2024}, 963--981. Bangkok,
  Thailand: Association for Computational Linguistics.

\bibitem[{Press, Smith, and Lewis(2022)}]{supp:ALiBi}
Press, O.; Smith, N.~A.; and Lewis, M. 2022.
\newblock Train Short, Test Long: Attention with Linear Biases Enables Input
  Length Extrapolation.
\newblock In \emph{International Conference on Learning Representations
  (ICLR)}.

\bibitem[{Puccetti et~al.(2022)Puccetti, Rogers, Drozd, and
  Dell'Orletta}]{supp:OutlierDimensions}
Puccetti, G.; Rogers, A.; Drozd, A.; and Dell'Orletta, F. 2022.
\newblock Outlier Dimensions that Disrupt Transformers Are Driven by Frequency.
\newblock In \emph{Findings of the Association for Computational Linguistics:
  EMNLP 2022}, 1286--1304.

\bibitem[{Queipo-de Llano et~al.(2026)Queipo-de Llano, Arroyo, Barbero, Dong,
  Bronstein, LeCun, and Shwartz-Ziv}]{supp:SinkCompressionValley}
Queipo-de Llano, E.; Arroyo, {\'A}.; Barbero, F.; Dong, X.; Bronstein, M.;
  LeCun, Y.; and Shwartz-Ziv, R. 2026.
\newblock Attention Sinks and Compression Valleys in {LLM}s are Two Sides of
  the Same Coin.
\newblock In \emph{International Conference on Learning Representations
  (ICLR)}.

\bibitem[{Su et~al.(2024)Su, Ahmed, Lu, Pan, Bo, and Liu}]{supp:RoPE}
Su, J.; Ahmed, M.; Lu, Y.; Pan, S.; Bo, W.; and Liu, Y. 2024.
\newblock {RoFormer}: Enhanced Transformer with Rotary Position Embedding.
\newblock \emph{Neurocomputing}, 568: 127063.

\bibitem[{Sun et~al.(2024)Sun, Chen, Kolter, and Liu}]{supp:MassiveActivations}
Sun, M.; Chen, X.; Kolter, J.~Z.; and Liu, Z. 2024.
\newblock Massive Activations in Large Language Models.
\newblock In \emph{First Conference on Language Modeling (COLM)}.

\bibitem[{Tenney, Das, and Pavlick(2019)}]{supp:BertPipeline}
Tenney, I.; Das, D.; and Pavlick, E. 2019.
\newblock {BERT} Rediscovers the Classical {NLP} Pipeline.
\newblock In \emph{Proceedings of the 57th Annual Meeting of the Association
  for Computational Linguistics}, 4593--4601.

\bibitem[{Trivedi et~al.(2022)Trivedi, Balasubramanian, Khot, and
  Sabharwal}]{supp:MuSiQue}
Trivedi, H.; Balasubramanian, N.; Khot, T.; and Sabharwal, A. 2022.
\newblock MuSiQue: Multihop Questions via Single-hop Question Composition.
\newblock \emph{Transactions of the Association for Computational Linguistics},
  10: 539--554.

\bibitem[{Vig and Belinkov(2019)}]{supp:AttentionStructureLM}
Vig, J.; and Belinkov, Y. 2019.
\newblock Analyzing the Structure of Attention in a Transformer Language Model.
\newblock In \emph{Proceedings of the 2019 ACL Workshop BlackboxNLP: Analyzing
  and Interpreting Neural Networks for NLP}, 63--76.

\bibitem[{Voita et~al.(2019)Voita, Talbot, Moiseev, Sennrich, and
  Titov}]{supp:SpecializedHeads}
Voita, E.; Talbot, D.; Moiseev, F.; Sennrich, R.; and Titov, I. 2019.
\newblock Analyzing Multi-Head Self-Attention: Specialized Heads Do the Heavy
  Lifting, the Rest Can Be Pruned.
\newblock In \emph{Proceedings of the 57th Annual Meeting of the Association
  for Computational Linguistics}, 5797--5808.

\bibitem[{Wang et~al.(2024)Wang, Yang, Huang, Yang, Majumder, and
  Wei}]{supp:LLMTextEmbeddings}
Wang, L.; Yang, N.; Huang, X.; Yang, L.; Majumder, R.; and Wei, F. 2024.
\newblock Improving Text Embeddings with Large Language Models.
\newblock In \emph{Proceedings of the 62nd Annual Meeting of the Association
  for Computational Linguistics (Volume 1: Long Papers)}.

\bibitem[{Xiao et~al.(2024)Xiao, Tian, Chen, Han, and Lewis}]{supp:StreamingLLM}
Xiao, G.; Tian, Y.; Chen, B.; Han, S.; and Lewis, M. 2024.
\newblock Efficient Streaming Language Models with Attention Sinks.
\newblock In \emph{International Conference on Learning Representations
  (ICLR)}.

\bibitem[{Yang et~al.(2018)Yang, Qi, Zhang, Bengio, Cohen, Salakhutdinov, and
  Manning}]{supp:hotpotqa}
Yang, Z.; Qi, P.; Zhang, S.; Bengio, Y.; Cohen, W.; Salakhutdinov, R.; and
  Manning, C.~D. 2018.
\newblock {H}otpot{QA}: A Dataset for Diverse, Explainable Multi-hop Question
  Answering.
\newblock In Riloff, E.; Chiang, D.; Hockenmaier, J.; and Tsujii, J., eds.,
  \emph{Proceedings of the 2018 Conference on Empirical Methods in Natural
  Language Processing}, 2369--2380. Brussels, Belgium: Association for
  Computational Linguistics.

\bibitem[{Yoon et~al.(2024)Yoon, Lee, Hwang, Jeong, and Kang}]{supp:CompACT}
Yoon, C.; Lee, T.; Hwang, H.; Jeong, M.; and Kang, J. 2024.
\newblock {C}omp{A}ct: Compressing Retrieved Documents Actively for Question
  Answering.
\newblock In Al-Onaizan, Y.; Bansal, M.; and Chen, Y.-N., eds.,
  \emph{Proceedings of the 2024 Conference on Empirical Methods in Natural
  Language Processing}, 21424--21439. Miami, Florida, USA: Association for
  Computational Linguistics.

\bibitem[{Zhao et~al.(2025)Zhao, Li, Zhao, Qi, and Guoming}]{supp:DAC}
Zhao, Y.; Li, Z.; Zhao, H.; Qi, B.; and Guoming, L. 2025.
\newblock {DAC}: A Dynamic Attention-aware Approach for Task-Agnostic Prompt
  Compression.
\newblock In \emph{Proceedings of the 63rd Annual Meeting of the Association
  for Computational Linguistics (Volume 1: Long Papers)}, 19395--19407. Vienna,
  Austria: Association for Computational Linguistics.

\bibitem[{Zhong et~al.(2021)Zhong, Yin, Yu, Zaidi, Mutuma, Jha,
  Hassan~Awadallah, Celikyilmaz, Liu, Qiu, and Radev}]{supp:qmsum}
Zhong, M.; Yin, D.; Yu, T.; Zaidi, A.; Mutuma, M.; Jha, R.; Hassan~Awadallah,
  A.; Celikyilmaz, A.; Liu, Y.; Qiu, X.; and Radev, D. 2021.
\newblock {QMS}um: {A} {N}ew {B}enchmark for {Q}uery-based {M}ulti-domain
  {M}eeting {S}ummarization.
\newblock In \emph{North American Association for Computational Linguistics
  (NAACL)}.

\end{thebibliography}
\end{document}